%% file: main.tex
\pdfoutput=1
\documentclass{article} %
\usepackage{utils/preprint}

\usepackage{floatrow}
\input{utils/math_commands}

\input{utils/commands_js}

\title{N-of-1 Surrogacy: Evaluating and Learning Surrogate Maps for Individual-level Treatment Decisions}

\author[1,$\ast$]{Julia Kostin}
\author[2]{Christina Heinze-Deml}
\author[1,$\ast$]{Felix Schur}
\author[2]{\authorcr Guillermo Sapiro}   %
\author[2]{Andrew C. Miller}
\author[2]{Sorawit Saengkyongam}
\makeatletter\renewcommand\AB@affilsepx{\qquad\protect\Affilfont}\makeatother
\affil[1]{ETH Zurich}
\affil[2]{Apple}

\begin{document}

\maketitle
\begingroup\renewcommand\thefootnote{$\ast$}\footnotetext{Work done during an internship at Apple.}\endgroup

\begin{abstract}
The N-of-1 study design, i.e., experimentation on a single individual, is the gold standard for fully personalized treatment decisions. In practice, however, the primary outcome of interest can be too delayed or costly to measure, and is often observed only once, making an individual's counterfactual outcomes under different treatments unavailable.
Treatment decisions must therefore rely on intermediate measurements, known as surrogate outcomes. 
Existing surrogate frameworks establish validity with respect to
population-average treatment effects. 
However, population-level surrogacy need not imply correct \emph{individual-level} decisions. We formalize individual-level surrogacy through the regret of
the treatment policy induced by a surrogate map, a function of intermediate measurements. 
Because individual-level regret depends on unobservable subject-level counterfactual
outcomes, we propose an evaluation framework based
on outcome imputation and establish identifiability of the individual-level regret under
suitable assumptions. We propose an estimator that targets the individual-level regret of surrogate maps using observed data, and further discuss when and how surrogate maps can be learned from data.  In controlled experiments, we validate the finite-sample behavior of our evaluation procedure and its behavior under assumption violations.  
Finally, we apply the framework to longitudinal data from a large-scale wearable health study, and evaluate fixed biomarkers and learned surrogate maps as individual-level surrogates for the effect of changes in physical activity on the onset of cardiometabolic disease.
\end{abstract}

\section{Introduction}
\label{sec:intro}
\input{sections/introduction}

\section{Setting}
\label{sec:setting}
\input{sections/setting}
\section{Evaluation of individual-level surrogate maps}
\label{sec:eval}
\input{sections/evaluating_surrogates}

\section{Learning surrogate maps}\label{sec:learning-surrogate-maps}
\input{appendix/learning_surrogate_maps}
\section{Synthetic experiments}
\label{sec:syn_exp}
\input{sections/syn-experiments}

\section{Case study: The Apple Heart \& Movement Study}
\label{sec:ahms}
\input{sections/real-experiments}

\section{Related work}
\label{sec:related-work}
\input{sections/related_work}

\section{Discussion}
\label{sec:discussion}
\input{sections/discussion}

\section*{Acknowledgments}
\label{sec:acknowledgements}
We thank Maria Cervera and Achille Nazaret for helpful discussions. 
\bibliography{utils/clean_references}
\bibliographystyle{unsrtnat}

\clearpage
\appendix
\section*{Appendix}
The following sections provide deferred discussions, proofs and experimental details.
\DoToC
\clearpage
\let\subsubsection\subsection

\newpage
\section{Choice of the definition of individual-level regret}\label{sec:details-regret}
\input{appendix/details_on_regret}
\newpage
\section{Empirical estimation of individual-level regret }\label{sec:consistency-regret}
Throughout \Cref{sec:algorithm,sec:consistency-proof}, we consider noiseless surrogates. If the surrogate responses are noisy, the pseudo-outcome \eqref{eq:pseudo-outcomes} and the surrogate value $\EX^j[f(S^j(a), X^j)]$ are expectations over the subject's surrogate response distribution, and have to be estimated from repeated exposures of one subject to the same treatment. Given responses $S^j_{a,1}, \dots, S^j_{a,K}$ of subject $j$ to treatment $a$, \Cref{alg:evaluation-pipeline} is then applied with the averages
\begin{equation*}
    \widehat\mu^j(a) = \frac1K \sum_{k=1}^K \widehat m\big(a, X^j, S^j_{a,k}\big), \qquad \widehat v^j_f(a) = \frac1K \sum_{k=1}^K f\big(S^j_{a,k}, X^j\big).
\end{equation*}
The results of \Cref{sec:map-comparisons-under-violation} do not rely on noiseless surrogates.
\input{appendix/consistency_of_regret}
\newpage
\section{Extension to within-subject varying covariates}\label{sec:extension-to-x-random}
\input{appendix/extension_to_x_random}

\newpage
\newpage
\section{Additional details on the synthetic experiments}\label{sec:details-synthetic}
\input{appendix/synthetic_details}
\newpage
\section{Additional details on the AHMS case study in \Cref{sec:ahms}}\label{sec:details-ahms}
\input{appendix/ahms_details}
\newpage
\newpage
\section{Deferred proofs}\label{sec:deferred-proofs}
\input{appendix/proofs}

\end{document}

%% file: utils/math_commands.tex
\usepackage{amsmath,amsfonts,bm}

\def\1{\bm{1}}

\def\eps{{\epsilon}}

\DeclareMathAlphabet{\mathsfit}{\encodingdefault}{\sfdefault}{m}{sl}
\SetMathAlphabet{\mathsfit}{bold}{\encodingdefault}{\sfdefault}{bx}{n}

\newcommand{\Eobs}{\EX^{\pop}}
\newcommand{\Pobs}{\P^{\pop}}
\newcommand{\fC}{f_{\mathrm{causal}}}
\newcommand{\fSI}{f_{\mathrm{SI}}}
\newcommand{\Xjfix}{X^j_{\mathrm{fix}}}
\newcommand{\Xjrand}{X^j_{\mathrm{rand}}}
\newcommand{\Xfix}{X_{\mathrm{fix}}}
\newcommand{\Xrand}{X_{\mathrm{rand}}}

\newcommand{\R}{\mathbb{R}}

\newcommand{\Var}{\mathrm{Var}}

%% file: utils/commands_js.tex
\usepackage{amsmath, mathtools}
\usepackage{centernot}
\usepackage{amssymb}
\usepackage{statmath}
\usepackage{graphicx}
\usepackage{amsthm}
\usepackage{bbm}
\usepackage{tabu}
\usepackage{dsfont}
\usepackage{paralist}
\usepackage[inline]{enumitem}
\usepackage{minitoc}
\usepackage[title,toc,titletoc,page]{appendix}
\usepackage{tikz}
\usetikzlibrary{arrows.meta,fit,backgrounds,calc}
\usepackage{tkz-graph}
\usetikzlibrary{shapes.geometric}
\usetikzlibrary{decorations.pathreplacing}

\makeatletter

\newcommand{\inlineitem}[1][]{%
\ifnum\enit@type=\tw@
    {\descriptionlabel{#1}}
  \hspace{\labelsep}%
\else
  \ifnum\enit@type=\z@
       \refstepcounter{\@listctr}\fi
    \quad\@itemlabel\hspace{\labelsep}%
\fi}

\usepackage{physics}
\usepackage{caption}
\usepackage{accents}
\usepackage[english]{babel}
\usepackage{aligned-overset}
\usepackage[ruled,vlined]{algorithm2e}
\SetKw{Break}{break}
\usepackage{amsfonts}
\usepackage{booktabs}
\usepackage{tabu}
\usepackage[T1]{fontenc}
\usepackage{mathrsfs}
\usepackage{multirow}
\usepackage{stmaryrd}
\usepackage{tikz}
\usepackage{subcaption}

\newtheorem{theorem}{Theorem}
\newtheorem{remark}{Remark}

\newtheorem{lemma}{Lemma}
\newtheorem{corollary}{Corollary}
\newtheorem{example}{Example}

\newtheorem{proposition}{Proposition}

\newtheorem{definition}{Definition}

\newtheorem{assumption}{Assumption}

\theoremstyle{definition}

\usepackage{cleveref}
\Crefname{equation}{Equation}{Equations}
\Crefname{assumption}{Assumption}{Assumptions}

\newcommand\Item[1][]{%
  \ifx\relax#1\relax  \item \else \item[#1] \fi
  \abovedisplayskip=0pt\abovedisplayshortskip=0pt~\vspace*{-\baselineskip}}
\let\emptyset\varnothing

\newcommand{\ind}{\mathbbm{1}} %

\newcommand{\tst}{\operatorname{tst}}
\newcommand{\pop}{\mathrm{obs}}
\newcommand{\evall}{\operatorname{eval}}

\newcommand{\supp}{\operatorname{supp}}

\let\argmax\relax
\let\argmin\relax
\DeclareMathOperator*{\argmax}{argmax}
\DeclareMathOperator*{\argmin}{argmin}

\DeclareMathOperator{\EX}{\mathbb{E}}%

\renewcommand{\P}{\mathbb{P}}
\newcommand{\Q}{\mathbb{Q}}

\DeclareMathOperator{\doo}{do}

 \def \calA {\mathcal A}
 \def \calB {\mathcal B}
 \def \calC {\mathcal C}

 \def \calJ {\mathcal J}
 
 \def \calL {\mathcal L}
 
 \def \calN {\mathcal N}
 
 \def \calP {\mathcal P}

 \def \calS {\mathcal S}
 
 \def \calU {\mathcal U}

 \def \calX {\mathcal X}

%% file: sections/introduction.tex
Learning optimal treatment decisions at the level of a single individual is the central goal of personalized decision-making. The N-of-1 trial \citep{guyatt1990n, lillie2011n} is the canonical experimental design for this goal. Rather than estimating an average effect over a population, an N-of-1 trial randomly exposes a single subject to different treatments to identify the strategy best tailored to that individual. This design spans various domains, from  experimental physiology to individualized  recommendations in digital advertising.
A central challenge is that the true outcome of interest can typically be observed only once per subject, and only after a long delay, e.g., life expectancy, onset of a chronic disease, or lifetime spending. Because an individual decision has to be made before the true outcome is observed, one has to replace the true outcome by a surrogate derived from intermediate measurements.

Formal criteria for surrogacy have been developed almost exclusively at the population level.
The earliest are statistical surrogacy criteria \citep{prentice1989surrogate,freedman1992statistical}, which have been shown to be prone to the \emph{surrogate paradox}. 
Meta-analytic approaches \citep{buyse2000validation} evaluate a surrogate across multiple randomized trials by correlating trial-level average treatment effects on the surrogate and the primary outcome, and are the recommended standard for surrogate validation \citep{bujkiewicz2026methods}.
Causal frameworks aim to define surrogacy in terms of criteria on underlying potential outcomes or causal graphs; examples include principal surrogacy \citep{frangakis2002principal,gilbert2008evaluating}, strong surrogacy \citep{lauritzen2004discussion}, and transportability-based definitions \citep{pearl2011transportabilityext}. Notably, all of these criteria define surrogate validity with respect to population-level treatment effects. Such criteria need not transfer to the N-of-1 design due to individual-level hidden confounding which cannot be ignored on the subject level. In aggregated analyses, subject-level confounding can be marginalized over the population, and a surrogate can remain valid on a population level if such confounding is present. In an N-of-1 design, individual-level hidden confounding cannot be removed by aggregation. Consequently, a surrogate that is valid on average can fail at the individual level, and vice versa, as we illustrate in \Cref{sec:pop-vs-ind}. This gap calls for a notion of surrogacy with respect to individual-level treatment decisions, which we term \emph{individual-level surrogacy}. We formulate the following desiderata for individual-level surrogacy: (i) an individual-level surrogate should correctly \emph{rank} a set of treatments $\calA^j$ performed by a single subject $j$, but need not accurately estimate the magnitude of corresponding effects, (ii) an individual-level surrogate should generalize to new N-of-1 subjects, (iii) it should generalize to new \emph{treatments} for which no population-level data is available.

In many applications, no single scalar surrogate endpoint can be pre-specified. Instead, one has access to a high-dimensional vector of short-term measurements, from which a scalar surrogate must be derived. Such a vector could be a collection of biomarkers in health applications, or short-term engagement metrics in advertising.
A growing literature aims to construct such scalar surrogates from data via learning the best predictor of the outcome given the intermediate measurements, termed the \emph{surrogate index} \citep{athey2025index,  chen2023semiparametric}. These works impose Prentice-style surrogacy conditions and, similarly to the meta-analytic approach, evaluate how well the learned surrogate approximates average treatment effect across studies. Instead, we study the evaluation and learning of \emph{surrogate maps} for the purpose of individual-level treatment ranking, and do not impose Prentice surrogacy conditions. Our setting also differs from individualized treatment rules based on conditional average treatment effects (CATE), which assign one of a fixed set of treatments from pre-treatment covariates, before any response is observed. In the N-of-1 setting, the decision is made after the subject's own surrogate responses to several treatments have been observed. These responses carry information about the individual beyond covariates, and the surrogate map must apply to new treatments without any outcome data.
We defer a more detailed comparison to prior surrogacy frameworks and N-of-1 literature to \Cref{sec:related-work}.

Evaluation of a surrogate map on an individual level is a hard problem for multiple reasons: for an N-of-1 subject exposed to multiple treatments, the true potential long-term outcomes are often unobservable, and need not be well-defined. A surrogate can therefore never be validated against a subject's own outcomes, and must instead be assessed by combining the subject's intermediate responses with data from other individuals. In this work, we develop concrete conditions under which validity of a surrogate on an individual level can be tested from such data. 

We make the following contributions: In \Cref{sec:setting}, we formalize the problem of individual-level surrogacy and propose the notion of \emph{individual-level regret} of a surrogate map. In \Cref{sec:pseudo-regret}, we establish identifiability of individual-level regret from N-of-1 and population data under explicit assumptions, and propose a concrete evaluation pipeline via imputation of outcome labels. In \Cref{sec:generalization}, we establish conditions under which our evaluation guarantees that a surrogate map correctly ranks \emph{new} treatments performed on unseen subjects. In \Cref{sec:learning-surrogate-maps}, we discuss how surrogate maps can be learned, show suboptimality of the surrogate index as an individual-level surrogate, and establish an optimal surrogate map under additional assumptions. We validate our framework on synthetic data and study the finite-sample behavior of our estimator in \Cref{sec:syn_exp}. Finally, in \Cref{sec:ahms}, we apply our framework to longitudinal health data from the Apple Heart and Movement Study, and produce an evaluation of wearable markers as well as learned surrogate maps as individual-level surrogates for a time-to-event cardiometabolic outcome.

%% file: sections/setting.tex
\subsection{Data-generating process}

We consider access to two study structures: a population-level observational study, and a set of subject-level $N$-of-1 experimentation studies. We leverage the population study to characterize relationships between covariates $X$, treatments $A$, surrogates $S$, and the long-term outcome $Y$. In turn, we aim to leverage the subject-level $N$-of-1  study to provide individualized treatment recommendations. 
Formally, we assume both study structures are governed by a structural causal model (SCM) describing the relationships between observed covariates $X \in \calX \subseteq \mathbb{R}^m$, treatments $A \in \mathcal{A}$, surrogate variables $S \in \calS \subseteq \mathbb{R}^d$, and the long-term outcome $Y \in \mathbb{R}$: the population study by the SCM $\mathcal{C}^{\mathrm{obs}}$ (\Cref{fig:dgp-pop}), and each subject $j \in \mathcal{J}$ by a \emph{subject-specific} SCM $\mathcal{C}^j$ (\Cref{fig:dgp-ind}).
 \tikzset{
  roundnode/.style  ={circle, draw, inner sep=3pt, minimum size=8mm},
  dashednode/.style ={circle, dashed, draw, inner sep=3pt, minimum size=8mm},
  sampled/.style    ={draw=black!55, rounded corners=4pt, line width=0.5pt, inner sep=8pt},
}
\newenvironment{scmcases}{\left\{\def\arraystretch{1.2}\array{@{}l@{}}}{\endarray\right.}
\begin{figure}[t]
\centering
\begin{subfigure}[t]{0.48\textwidth}
\centering
\begin{tikzpicture}[scale=1.5, node distance=1.5cm]
  \node[roundnode]  (A) at (-0.5, 0)    {$A$};
  \node[roundnode]  (S) at ( 0.5, 0)    {$S$};
  \node[roundnode]  (Y) at ( 1.75, 0)   {$Y$};
  \node[roundnode]  (X) at (-0.5, 0.85) {$X$};
  \node[dashednode] (U) at ( 0.5, 0.85) {$U$};
  \coordinate (arclow) at (0.625,-0.40);
  \begin{scope}[on background layer]
    \node[sampled, fit=(X)(U)(A)(S)(Y)(arclow)] {};
  \end{scope}
  \tikzstyle{EdgeStyle}=[line width=0.75, -Latex]
  \Edge(A)(S)
  \Edge(S)(Y)
  \Edge(X)(A)
  \Edge(X)(S)
  \Edge(X)(Y)
  \Edge(U)(S)
  \Edge(U)(Y)
  \tikzstyle{EdgeStyle}=[bend right=35, line width=0.75, -Latex]
  \Edge(A)(Y)
\end{tikzpicture}
\\[0.25cm]
$\calC^{\pop}:\;
\begin{scmcases}
X \sim \P^{\pop}_X,\  U \sim \P^{\pop}_{U}; \\
A \coloneqq \pi_0(X, \epsilon_A),\ S \coloneqq g_0(A, X, U, \epsilon_S);\\
Y \coloneqq f_0(A, S, X, U, \epsilon_Y).
\end{scmcases}$
\caption{Population study $\calC^{\pop}$}
\label{fig:dgp-pop}
\end{subfigure}
\hfill
\begin{subfigure}[t]{0.51\textwidth}
\centering
\begin{tikzpicture}[scale=1.5, node distance=1.5cm]
  \node[roundnode]  (Aj) at (-0.5, 0)    {$A^j$};
  \node[roundnode]  (Sj) at ( 0.5, 0)    {$S^j$};
  \node[dashednode] (Yj) at ( 1.75, 0)   {$Y^j$};
  \node[roundnode]  (Xj) at (-0.5, 0.85) {$X^j$};
  \node[dashednode] (Uj) at ( 0.5, 0.85) {$U^j$};
  \begin{scope}[on background layer]
    \node[sampled, fit=(Xj)(Uj)(Aj)(Sj), xshift=6pt, yshift=6pt] {};
    \node[sampled, fit=(Xj)(Uj)(Aj)(Sj), xshift=3pt, yshift=3pt, fill=white] {};
    \node[sampled, fit=(Xj)(Uj)(Aj)(Sj), fill=white] (plate) {};
  \end{scope}
  \tikzstyle{EdgeStyle}=[line width=0.75, -Latex]
  \Edge(Aj)(Sj)
  \Edge(Sj)(Yj)
  \Edge(Xj)(Aj)
  \Edge(Xj)(Sj)
  \Edge(Xj)(Yj)
  \Edge(Uj)(Sj)
  \Edge(Uj)(Yj)
  \tikzstyle{EdgeStyle}=[bend right=35, line width=0.75, -Latex]
  \Edge(Aj)(Yj)
\end{tikzpicture}
\\[0.25cm]
$\calC^{j}:\;
\begin{scmcases}
X^j \sim \P^j_X,\ U^j \sim \P^j_{U};\\
A^j \coloneqq \pi_0(X^j, \epsilon_A),\ S^j \coloneqq g_0(A^j, X^j, U^j, \epsilon_S) \\
Y^j \coloneqq f_0(A^j, S^j, X^j, U^j, \epsilon_Y).
\end{scmcases}$
\caption{N-of-1 experiment on subject $j$}
\label{fig:dgp-ind}
\end{subfigure}
\caption{Data-generating process of a population observational study (a) and within-individual experimentation (b). Dashed nodes are unobserved. Rounded boxes illustrate the number of samples per subject: in the population study (a), each subject is treated once. In (b), $(X^j, A^j, S^j)$ is drawn repeatedly within subject, but the long-term outcome $Y^j$ is not observed. }
\label{fig:dgp}
\end{figure}

We assume the causal mechanisms $g_0, f_0$, as well as the distribution of the independent noise variables $\epsilon_A, \epsilon_S, \epsilon_Y \sim \P_{\epsilon}$, are shared across subjects, while the distribution of observed covariates $X^j$, and, importantly, the distribution of the unobserved confounding $U^j \in \R^l$ may be subject-specific. 
We denote by $\P^{\pop}$ the joint distribution of the observed variables $(X,A,S,Y)$ in the population study. For each N-of-1 subject $j \in \calJ$, we denote by $\P^j$ the joint distribution of the variables $(X^j,A^j,S^j,Y^j)$ induced by the subject-specific causal model $\calC^j$, and by $\EX^j$ and $\Var^j$ the corresponding expectation and variance. Further, for any $B^j \in \{A^j, X^j, S^j, Y^j\}$, we denote by $\supp(B^j)$ the support of $B^j$ in $\P^j$. Let $\calA^j \coloneqq \supp(A^j)$ be the set of treatments to which the N-of-1 subject $j$ was exposed. For any treatment $a \in \calA^j$, we define the subject-level potential outcomes $S^j(a) \coloneqq g_0(a, X^j, U^j,\epsilon_S)$ and $Y^j(a) \coloneqq f_0(a, S^j(a), X^j, U^j,\epsilon_Y)$ of the surrogate vector and the primary outcome, respectively. Note that under our data-generating process, subject-level potential outcomes are generally random variables. For the rest of the manuscript, we assume integrability of all potential outcomes both under $\P^{\pop}$ and $\P^j$.

The following example provides concrete intuition for our data-generating process: 
\begin{example}[N-of-1 setting in online experimentation]\label{ex:e-commerce-experimentation}
    We are given a collection $\calJ$ of users of an e-commerce platform. Each subject $j$ is exposed to a collection $\calA^j$ of advertising campaigns for short time periods one by one. This collection can be fully randomized or influenced by $X^j$, comprised of the user's demographics (age, sex, socioeconomic level etc.) and some varying context (season, holidays, inflation). After each short time period of exposure, an intermediate response $S^j(a)$ (such as number of clicks, items in the basket and more) to each campaign $a \in \calA^j$ is collected. This intermediate response is heterogeneous across users and is influenced by the user's latent type $U^j$ (e.g., holiday shopper, price conscious, trend follower etc.). This type is unobserved and cannot be determined from $X^j$, but can be crucial in determining the long-term effectiveness of a campaign on a particular subject. Our objective is to find a campaign $a$ which maximizes \emph{this particular} subject's lifetime spending $Y^j(a)$. However, for the N-of-1 subject, on which experimentation is performed, no data on lifetime spending is available by definition. Our goal is thus to rely on the collection $\{S^j(a)\}_{a\in \calA^j}$ of the subject's short-term responses, as well as an independent longitudinal customer study $\P^{\pop}$, to determine the individual-level best campaign.
\end{example}

\subsection{Identifying individual-level best treatments via surrogate maps}\label{sec:regret-definition}

We now formalize the individual-level quantity our framework targets. For a subject $j$ and a treatment
$a \in \calA^{j}$, write $\mu^j(a) \coloneqq \EX^{j}[Y^j(a)]$ for subject $j$'s expected primary potential outcome under $a$. These induce a total
ground-truth \emph{ranking} of the treatments subject $j$ attempted,
\begin{equation}\label{eq:idealized-goal-ranking}
    a \succeq^j a'
    \quad :\Longleftrightarrow \quad
    \mu^j(a) \geq \mu^j(a'),
    \qquad a, a' \in \calA^{j},
\end{equation}
where the maximal elements $\calA^*_j \coloneqq \argmax_{a \in \calA^{j}} \mu^j(a)$
are the \emph{individual-level best treatments}. 
Our goal is to recover the treatment ranking 
 \eqref{eq:idealized-goal-ranking}: for every pair of treatments the subject has tried, we want to correctly decide  which yields the better long-term outcome \emph{for that individual}. Recovering the ranking also identifies the set $\mathcal{A}^*_j$ of best treatments. Throughout, \emph{individual-level} refers to the expected potential outcomes of a subject. We do not aim to identify realized individual effects $Y^j(a) - Y^j(a')$.

As previously stated, many primary outcomes of interest can be observed at most once per subject, and cannot be observed within the short time scale of a within-subject experiment $\calC^j$.
Recovering \eqref{eq:idealized-goal-ranking} directly is therefore infeasible, and our approach is instead to rely on the subject's covariates, as well as 
intermediate measurements $\{S^j(a)\}_{a \in \calA^{j}}$ collected after each
exposure $a \in \calA^j$. Since these measurements are vector-valued, we require an appropriate scalarization to define an individual-level treatment ranking. We call such a scalarization a \emph{surrogate map}:

\begin{definition}[Surrogate map]
A \emph{valid surrogate map} is a measurable function $f \colon \calS \times \calX \to \R$
such that $\EX^j\big[\,|f(S^j(a),X^j)|\,\big] < \infty$ for every $j \in \calJ$ and every
$a \in \calA^j$.
\end{definition}

A surrogate map assigns to each subject $j$ and each attempted treatment $a \in \calA^j$ the
\emph{surrogate value} $\EX^j\big[f(S^j(a), X^j)\big]$,  
and thereby induces its own ranking of the individual's treatments $\calA^j$:
\[
    a \succeq^j_f a' \quad :\Longleftrightarrow \quad \EX^j\big[f(S^j(a), X^j)\big] \geq \EX^j\big[f(S^j(a'), X^j)\big] .
\]
Equivalently, $f$ induces a treatment-assigning \emph{policy} on every subset of treatments $\calB \subseteq \calA^j$ the subject may be asked to choose from via $\pi_f(j; \calB) \coloneqq \argmax_{a \in \calB} \EX^j\big[f(S^j(a), X^j)\big]$. 
We propose measuring the value of a surrogate map $f$ as an \emph{individual-level surrogate} through the
long-term cost of the decisions that it makes for subject $j$. More concretely, we introduce the notion of individual-level regret, which measures the average cost of picking the best treatment according to the surrogate-induced policy as compared to the true best treatment, out of every \emph{pair} of the subject's attempted treatments:

\begin{definition}[Individual-level  regret]\label{def:individual-regret} 
For a surrogate map $f$, a subject $j \in \calJ$ and any subset of attempted treatments $\calB \subseteq \calA^j$, the
individual-level regret of the surrogate  policy $\pi_f$ on $\calB$ is
\begin{equation}\label{eq:individual-regret-B}
    r^j(f; \calB) \coloneqq \max_{a \in \calB} \mu^j(a)
        \;-\; \min_{a' \in \pi_f(j; \calB)} \mu^j(a') \;\;\geq\; 0 .
\end{equation}
The \emph{total individual-level regret} of $f$ for subject $j$ is the average of
\eqref{eq:individual-regret-B} over all pairs of treatments attempted by $j$,
\begin{equation}\label{eq:individual-regret}
    r^j(f) \coloneqq \binom{|\calA^j|}{2}^{-1}
        \sum_{\{a,a'\} \subseteq \calA^j,\; a \neq a'} r^j\big(f; \{a,a'\}\big).
\end{equation}
\end{definition}

Each summand of \eqref{eq:individual-regret} has the interpretation of a
regret: a single term $r^j(f;\{a,a'\})$ is the long-term cost to
subject $j$ of following the surrogate-based recommendation rather than the truly best of the
two treatments. This regret could be, for instance, the missed years of life expectancy or the missed lifetime
spending incurred on that comparison. We discuss the pairwise choice for \eqref{eq:individual-regret} in \Cref{sec:details-regret}. If $S^j(a)$ is constant, $r^j(f)$ is invariant under strictly increasing transformations of $f$ such as a constant offset. In particular, our notion of regret does not require that a surrogate map is calibrated to the scale of $Y$ or accurately estimates the average treatment effect. Next, for a group of N-of-1 subjects $j \in \calJ$, we can define the \emph{average individual-level regret} of a surrogate map as
\begin{equation}\label{eq:average-regret}
    R_{\calJ}(f) \coloneqq \frac{1}{|\calJ|} \sum_{j \in \calJ} r^j(f).
\end{equation}
We call $f$ a \emph{perfect individual-level surrogate map} on $\calJ$ if 
$R_{\calJ}(f) = 0$. In \Cref{sec:details-regret}, we show that a perfect individual-level surrogate map recovers the true treatment ranking for every subject $j \in \calJ$, and correctly identifies the individual-level best treatment(s).

\subsection{Population-level vs.\ individual-level surrogacy}\label{sec:pop-vs-ind}
The necessity of our formulation of individual-level surrogacy in \Cref{sec:regret-definition} is underlined by the fact that population-level surrogacy neither implies nor is implied by individual-level surrogacy. We illustrate this for the meta-analytic framework \citep{buyse2000validation}, which measures surrogacy by the coefficient of determination $R^2_{\mathrm{trial}}$ between trial-level effects on the surrogate and on the outcome:
\begin{example}[Population-level vs.\ individual-level surrogacy]\label{ex:pop-vs-ind}
Consider a population of subjects with latent types $U \in \{-1,+1\}$ with $P(U = 1) = \tfrac12$, and treatments $a = (a_1,a_2)$ described by an intensity $a_1 \in [-\tfrac12,\tfrac12]$ and a class $a_2 \in \{-1,+1\}$. Consider the following surrogate vector and outcome equations:
\[
S_1 := A_1, \qquad S_2 := A_2\, U, \qquad Y := \theta_1 S_1 + \theta_2 S_2 + \gamma\, U + \epsilon_Y, \qquad 0 < \theta_1 < 2\theta_2 .
\]
All subjects' surrogate $S_1$ responds equally to the intensity of the treatment, whereas the response of $S_2$ to the treatment class depends on the latent type. Consider a family of randomized trials which compare two classes of treatments $a = (a_1,+1)$ and $a' = (a_1',-1)$ at two intensities $a_1$ and $a_1'$. Writing $\Delta := a_1 - a_1' \in [-1,1]$, we have
\[
\mu^j(a) - \mu^j(a') = \theta_1 \Delta + 2\theta_2 U^j, \qquad \EX[Y(a) - Y(a')] = \theta_1 \Delta.
\]
Thus, the individually better treatment is determined by the latent type $U^j$, whereas the trial-level effect is fully determined by the intensity difference. Consider any linear surrogate map $f(s) = w_1 s_1 + w_2 s_2$. We have $\EX[f(S(a)) - f(S(a'))] = w_1 \Delta$, but $f(S^j(a)) - f(S^j(a')) = w_1 \Delta + 2 w_2 U^j$. The meta-analytic surrogacy of $f$ therefore only depends on $w_1$, whereas the individual-level ranking is governed by $w_2$. 

\textbf{(i) Population-level surrogacy $\not \Rightarrow$ individual-level surrogacy.} Consider the map $f_{\mathrm{pop}}(s) := \theta_1 (s_1 - s_2)$. Its trial-level effect is $\EX[f_{\mathrm{pop}}(S(a)) - f_{\mathrm{pop}}(S(a'))] = \theta_1 \Delta$ in every trial, so that $R^2_{\mathrm{trial}}(f_{\mathrm{pop}}) = 1$. It is thus a perfect trial-level surrogate that exactly recovers the average treatment effect. However, its within-subject contrast $\theta_1(\Delta - 2U^j)$ has the sign of $-U^j$, so it selects the worse treatment for every N-of-1 subject. This failure is not specific to $f_{\mathrm{pop}}(s)$: in \Cref{ex:running}, we show that the surrogate index \citep{athey2025index} can correctly order treatments by their average effect and still misrank them for an entire subgroup of N-of-1 subjects.

\textbf{(ii) Individual-level surrogacy $\not \Rightarrow$ population-level surrogacy.} The map $f_{\mathrm{het}}(s) := s_2$ has the within-subject contrast $2U^j$ and thus zero regret for every subject, but its trial-level effect vanishes in every trial, so that $R^2_{\mathrm{trial}}(f_{\mathrm{het}}) = 0$. Similarly, $-f_{\mathrm{pop}}$ has zero individual-level regret, but predicts the wrong sign of the average treatment effect in every trial, i.e., it exhibits the surrogate paradox \citep{chen2007criteria,vanderweele2013surrogate}. 
\end{example}

%% file: sections/evaluating_surrogates.tex
In the previous section, we introduced the individual-level regret $r^j(f)$ as a
measure of individual-level surrogacy, and argued why a perfect individual-level surrogate
map should correctly rank treatments on an individual level.  However, the  regret $r^j(f)$ is defined through the subject-level potential outcomes $\mu^j(a)$, which are not observable in an N-of-1 experiment: the long-term outcome is often realized at most once per subject, cannot be observed within the experiment's short time scale, and need not be well defined for a subject exposed to several treatments in sequence. We therefore replace the labels $\mu^j(a)$ by \emph{pseudo-outcomes} imputed from the population observational study, and give conditions under which the resulting \emph{pseudo-regret} coincides with the true individual-level regret. For simplicity, we take covariates $X^j$ to be constant within a subject. In \Cref{sec:extension-to-x-random}, we relax this to covariates with a fixed part $\Xjfix$ and a within-subject varying part $\Xjrand$. Thus, our results cover within-subject non-randomized studies.

\subsection{Identifiability of individual-level regret}\label{sec:pseudo-regret}
\vspace{-5pt}
Given N-of-1 subject $j$ with covariates $X^j$ and surrogate responses $\{S^j(a)\}_{a \in \calA^j}$ to treatments $\calA^j$, we analyze under which conditions the subject's individual-level regret can be identified from their own intermediate data and the population observational study $\P^{\pop}(A,X,S,Y)$ (cf. \Cref{sec:setting}) containing different subjects for whom we observe long-term outcomes, but no repeated experiments.

To enable estimation of the N-of-1 subject's long-term outcomes from the observational study, we require that similar intermediate responses have been observed in the population study: 
\begin{assumption}[Support inclusion]\label{asm:support-inclusion}
It holds that $\big(a, X^j, S^j(a)\big) \in \supp \P^{\pop}_{A,X,S}$ $\P^j$-a.s.\ for
every $a \in \calA^j$.
\end{assumption}
Denoting the set of treatments covered by the observational study as $\calA^{\pop} \coloneqq \supp \P^{\pop}_A$, 
we note that \Cref{asm:support-inclusion} requires $\calA^j \subseteq \calA^{\pop}$. This allows us to define, with the outcome regression $m^{\pop}(a,x,s) \coloneqq \EX^{\pop}[\,Y \mid A = a,\, X = x,\, S = s\,]$, the study-based \emph{pseudo-outcomes} of subject $j$ as
\begin{equation}\label{eq:pseudo-outcomes}
    \tilde{\mu}^j(a) \coloneqq \EX^{j}\big[\, m^{\pop}\big(a, X^j, S^j(a)\big) \,\big],
    \qquad a \in \calA^j,
\end{equation}
i.e., the outcome regression averaged over the subject's own surrogate responses to treatment $a$.
Substituting them for $\mu^j$ in \Cref{def:individual-regret} yields the regret $\tilde{r}^j(f; \calB) \coloneqq \max_{a \in \calB} \tilde{\mu}^j(a)
        - \min_{a' \in \pi_f(j; \calB)} \tilde{\mu}^j(a')$  of $f$ on any subset of treatments $\calB \subseteq \calA^j$,
and the resulting total \emph{individual-level pseudo-regret} of subject $j$ 
\begin{equation}\label{eq:pseudo-regret}
    \tilde{r}^j(f) \coloneqq \binom{|\calA^j|}{2}^{-1}
        \sum_{\{a,a'\} \subseteq \calA^j,a\neq a'} \tilde{r}^j\big(f; \{a,a'\}\big).
\end{equation}
Analogously to \Cref{sec:regret-definition} we can define the average pseudo-regret over an $N$-of-1 population. We require one more assumption to enable identifiability of the true individual-level regret:
\begin{assumption}[Recoverability and stability of the latent type]\label{asm:invertibility}
For every $j \in \calJ$, the latent type $U^j$ is constant $\P^j$-a.s. Further, the latent type is recoverable from the treatment, covariates and surrogate response: there is a measurable map $\varphi$ such that $\varphi\big(a, x, g_0(a,x,u,e)\big) = u$ for all $a \in \calA^{\pop}$ and all $(x,u,e)$.
\end{assumption}
Intuitively, observing a subject's covariates, treatment, and surrogate response recovers their latent type $U^j$. \Cref{asm:invertibility} does not imply unconfoundedness, nor that $U^j$ is recoverable from $(X,S,Y)$ alone: for example, knowing which intervention produced an observed change in fitness is more informative than the change alone. We are now ready to state our identifiability result:

\begin{theorem}[Identifiability of individual-level regret]
\label{thm:regret-identifiability}
Let the N-of-1 subject $j$ 
and the observational population study $\P^{\pop}(A,X,S,Y)$ satisfy
\Cref{asm:support-inclusion,asm:invertibility}. Then the potential outcome means of subject $j$ are identified by the pseudo-outcomes \eqref{eq:pseudo-outcomes},
\begin{equation}\label{eq:label-identifiability}
    \mu^j(a) \;=\; \tilde{\mu}^j(a) \quad \text{for all } a \in \calA^j, \qquad \text{ and hence } \quad r^j(f) = \tilde{r}^j(f). 
\end{equation}
\end{theorem}
We prove \Cref{thm:regret-identifiability} in  \Cref{sec:deferred-proofs}. Without surrogate noise, $S^j(a)$ is constant and \eqref{eq:pseudo-outcomes} reduces to $m^{\pop}(a, X^j, S^j(a))$. With noise, the average in \eqref{eq:pseudo-outcomes} is necessary, since ranking by single responses can favor a bad treatment in a good period over a good treatment in a bad one. For simplicity, the estimation results and extensions below are stated for noiseless surrogates. In \Cref{sec:algorithm}, we provide a way to estimate individual-level pseudo-regret from finite-sample data via \Cref{alg:evaluation-pipeline}. In \Cref{sec:consistency-proof}, we show that our estimator is consistent and study its finite-sample properties. If \Cref{asm:invertibility} is violated, comparisons between surrogate maps remain valid up to a term controlled by the within-subject variation of the pseudo-outcome bias, as we show in \Cref{sec:map-comparisons-under-violation}. 

\subsection{Generalization to new treatments}\label{sec:generalization}
\Cref{sec:pseudo-regret} demonstrates how any surrogate map can be evaluated on a set of already observed treatments $\calA^{\pop}$. For such treatments, the pseudo-outcomes \eqref{eq:pseudo-outcomes} already correctly rank a subject's treatments, and no surrogate map is needed. However, a surrogate map is only useful if, after evaluation, it can be deployed on new subjects and, importantly, new treatments (such as a novel exercise routine or new advertising campaign) for which no population data has been collected. In practice, individual-level treatments can almost always be assumed novel, since, for instance, the chance that a new subject replicates exactly one of observed exercise routines is negligible. Even within a well-defined family of medications, the treatments of practical interest are precisely new doses with no outcome data. Thus, it is reasonable to consider a new set of treatments $\calA^{\tst}$ with $\calA^{\tst} \cap \calA^{\pop} = \emptyset$.

First, observe that no evaluation procedure can generalize to an \emph{arbitrary} new treatment:
a treatment that bypasses the surrogate vector and only acts on $Y$ directly can incur unbounded regret. We therefore restrict our attention to treatments with no direct effect: 
\begin{assumption}[Full mediation]\label{asm:no-direct-effect} Let $m(a,s,x,u) \coloneqq \EX_{\epsilon_Y} [f_0(a,s,x,u,\epsilon_Y)]$. 
There is a measurable function $\bar m \colon \calS \times \calX \times \calU \to \R$ such that
$m(a,\cdot) = \bar m(\cdot)$ for every $a \in \calA^{\pop} \cup \calA^{\tst}$. Equivalently, this corresponds to removing the direct edge $A\to Y$ in \Cref{fig:dgp}.
\end{assumption}
\Cref{asm:no-direct-effect} is weaker than the classical no-direct-effect assumption for scalar surrogate endpoints \citep{prentice1989surrogate}: it requires mediation through the full surrogate space, not through any candidate map $f(S,X)$. As more intermediate measurements are collected, \Cref{asm:no-direct-effect} becomes more plausible. Note that this also makes it more likely that $S$ and $Y$ are confounded, making the Prentice-style assumption of full mediation and ignorability (e.g. in \cite{athey2025index}) less plausible than just full mediation as in our work.

We work with two populations of N-of-1 subjects. On the \emph{evaluation-time population} $\calJ^{\evall}$ we can estimate a map's individual-level regret, whereas the \emph{test-time population} $\calJ^{\tst}$ is exposed to new treatments $\calA^{\tst}$ not covered by $\P^{\pop}$, so regret cannot be computed there. We ask when low pseudo-regret on $\calJ^{\evall}$ implies low true regret on $\calJ^{\tst}$. For simplicity, we consider noiseless surrogates, $S = g_0(A, X, U)$, in the remainder of this section. We prove the general version of our results  for noisy surrogates in \Cref{sec:proof-generalization}. Under \Cref{asm:no-direct-effect}, a treatment enters the regret only through its surrogate response: for any treatment pair $(a,a')$,
$$r^j(f;\{a,a'\}) = \rho_f\big(X^j,\, U^j,\, S^j(a),\, S^j(a')\big),$$
where $\rho_f$ is a fixed function that does \emph{not} depend on the treatments. A map's regret on an N-of-1 population $\calJ$ is therefore governed by its \emph{surrogate contrast law} $\Q$ on $\calX \times \calU \times \calS \times \calS$, the law of $(X^j, U^j, S^j(a), S^j(a'))$ when a subject $j \in \calJ$ and a pair of its treatments are drawn uniformly. We write $\Q^{\evall}$ and $\Q^{\tst}$ for the contrast laws of the two populations, $\tilde R^{\evall}(f)$ for the average pseudo-regret on $\calJ^{\evall}$, and $R^{\tst}(f)$ for the average regret on $\calJ^{\tst}$.

\begin{theorem}[Generalization to new treatments]\label{thm:generalization-new-treatments}
Let $f$ be a valid surrogate map. Assume that
\Cref{asm:support-inclusion,asm:invertibility} hold for every evaluation subject $j \in \calJ^{\evall}$, \Cref{asm:no-direct-effect} holds, $U^j$ is $\P^j$-a.s.\ constant for every $j \in \calJ^{\tst}$, and $\Q^{\tst} \ll \Q^{\evall}$. Then perfect evaluation-time pseudo-regret implies perfect test-time regret, i.e., $\tilde R^{\evall}(f) = 0 \Longrightarrow R^{\tst}(f) = 0$.
If moreover the density $q \coloneqq d\Q^{\tst}/d\Q^{\evall}$ is bounded by some $0 \leq B < \infty$, then
\begin{equation}\label{eq:generalization-bound}
    R^{\tst}(f) \;\leq\; B \cdot \tilde R^{\evall}(f).
\end{equation}
\end{theorem}
We prove \Cref{thm:generalization-new-treatments} in \Cref{sec:proof-generalization} as a special case of \Cref{thm:generalization-noise}, which allows for surrogate noise. The condition $\Q^{\mathrm{tst}} \ll \Q^{\mathrm{eval}}$ is treatment-independent: it requires the pairs of surrogate responses observed at evaluation to be sufficiently diverse, and leaves the causal mechanism $g_0(a, \cdot)$ of a new treatment $a \in \calA^{\mathrm{tst}}$ unconstrained. Since $\Q$ involves the latent type, the condition cannot be verified from data directly. With surrogate noise, the same statement holds with the contrast law defined on pairs of surrogate response distributions instead of pairs of surrogate responses. If the noise is additive, this reduces again to the condition above on the noise-free responses (\Cref{cor:generalization-special}).

%% file: appendix/learning_surrogate_maps.tex
In \Cref{sec:setting,sec:eval}, we take a surrogate map as given and concentrate on the evaluation question. In this section, we discuss the next step: how would one \emph{learn} a good individual-level surrogate map? 
Throughout this section, we impose \Cref{asm:no-direct-effect} (full mediation): by the same argument as in  \Cref{sec:generalization}, if we allow arbitrary direct effect of new treatments, no map $f(S,X)$ can be guaranteed to rank even a single pair of new treatments correctly. For simplicity, as in \Cref{sec:eval}, we assume that the subjects' covariates $X^j$ are $\P^j$-a.s. constant. Generalization to within-subject varying covariates proceeds similarly to \Cref{sec:extension-to-x-random}. Unless stated otherwise, in this section, we do not require the latent type $U^j$ to be constant within a subject and do not impose \Cref{asm:invertibility}.
 
\subsection{Learning with N-of-1 data: empirical regret minimization}\label{app:learning-nof1}
The simplest setting for learning an individual-level surrogate map is given if we have access to \emph{both} a sample $\mathcal{D}^{\pop}$ from the observational study and a collection $\mathcal{J}^{\mathrm{tr}}$ of N-of-1 subjects with repeated surrogate measurements. Then we can directly compute and minimize the corresponding training-time pseudo-regret:
\begin{equation}\label{eq:erm}
    \hat f \in \argmin_{f} \widehat{R}_{\mathcal{J}^{\mathrm{tr}}}(f).
\end{equation}
 Instead of directly minimizing the regret \eqref{eq:erm} or the corresponding ranking error \eqref{eq:ranking-error}, in practice, we could replace the $0$-$1$ loss by, e.g., a pairwise logistic loss on $f(S^j(a), X^j) - f(S^j(a'), X^j)$ (finite-sample properties of such ranking losses are studied in, e.g., \cite{clemencon2008ranking}). We refer to \eqref{eq:erm} as the \emph{regret-minimizing map}.
However, computing the regret-minimizing map requires N-of-1 data \emph{at training time}, which is arguably not satisfied in most applications: More commonly, one aims to obtain a surrogate map \emph{before} starting any N-of-1 experiments, to be able to give individualized recommendations as the subjects receive treatments. Hence, we devote the rest of this section to the more realistic scenario in which only data from an observational study is available to learn a surrogate map.

\subsection{Learning with only observational data}\label{app:learning-obs}
 
Assume now that at learning time we only have access to $\mathcal{D}^{\pop}$, a sample from the observational study $\Pobs(A, X, S, Y)$. We hence want to learn a surrogate map before observing any N-of-1 subjects. The most common such map, which has been extensively studied in the literature and applied in practice, is the so-called \emph{surrogate index} \citep{athey2025index,kallus2025role,chen2023semiparametric},
\begin{equation}\label{eq:index}
    \fSI(s, x) := \Eobs\big[Y \mid S = s, X = x\big],
\end{equation}
given by the conditional expectation of the long-term outcome given the covariates and the surrogate measurements. Further, define the  \emph{causal surrogate map}
\begin{equation}\label{eq:causal}
    \fC(s, x) := \Eobs\big[Y \mid X = x, \mathrm{do}(S = s)\big],
\end{equation}
given by the interventional mean of the outcome resulting from a hard intervention on $S$ in $\mathcal{C}^{\pop}$.

We now consider the following toy example which satisfies \Cref{asm:invertibility,asm:no-direct-effect}:
\begin{example}[Running example]\label{ex:running}
Consider an observational study $\mathcal{C}^{\pop}$, in which a  treatment $A \in \{1, 2\}$ is given (e.g., two doses of a drug), and subjects have a latent type $U \in \{1, 2\}$ (e.g., degree of responsiveness). Let $A$ and $U$ be independent Bernoulli, and 
\begin{equation}\label{eq:running-scm}
    S := A \cdot U, \qquad Y := (1 - \kappa U)\, S - c\, U + \epsilon_Y,
\end{equation}
with parameters $\kappa \ge 0$ and $c \ge 0$. Consider an N-of-1 subject $j$ with latent type $u_j \in \{1, 2\}$ and a set of doses $\mathcal{A}^j \subset (0, \infty)$, with surrogate responses $S^j(a) = a\, u_j$. We thus have $S^j(2) - S^j(1) = u_j$. In words, strong responders ($u_j = 2$) show twice as strong surrogate response to the treatment compared to weak responders ($u_j = 1$).  
Note that the surrogate response $S=1$ can only be observed in a weak responder with $A=1$, and the response $S=4$ can only be observed in a strong responder given $A=2$. However, the response $S=2$ could arise from $(A, U) = (2, 1)$ and from $(A, U) = (1, 2)$ with equal probability, and thus carries no information about the latent type. Hence $\Eobs[U \mid S = s] = 1,\, \tfrac32,\, 2$ for $s = 1, 2, 4$, and $\Eobs[U] = \tfrac32$. We explicitly compute both maps and obtain
\begin{align}\label{eq:running-maps}
\fSI(s) &= s - \kappa\, s\, \Eobs[U \mid s] - c\, \Eobs[U \mid s]; \\
     \fC(s) &= \big(1 - \tfrac32\kappa\big) s - \tfrac32 c. \nonumber
\end{align}
We further compute the true outcome contrasts within each type: 
\begin{equation}\label{eq:running-contrasts}
    \mu^j(2) - \mu^j(1) = (1 - \kappa u_j)\, u_j =
    \begin{cases} 1 - \kappa, & u_j = 1, \\ 2(1 - 2\kappa), & u_j = 2. \end{cases}
\end{equation}
\end{example}
\paragraph{The surrogate index can fail at the individual level while  valid at the population level.} Consider an instantiation of \Cref{ex:running} with $\kappa = 0$, i.e. no surrogate-type interactions. By \eqref{eq:running-contrasts}, the higher dose of the treatment is better for both latent types. The causal map $\fC(s) = s - \tfrac32 c$ ranks the pair of treatments correctly within both latent types. Thus, it has zero regret for every N-of-1 subject. In contrast, the surrogate index in \eqref{eq:running-maps} gives
\begin{equation*}
    \fSI(2) - \fSI(1) = 1 - \tfrac{c}{2}, \qquad \fSI(4) - \fSI(2) = 2 - \tfrac{c}{2}.
\end{equation*}
For  $2 < c < 4$, the index misranks the treatments for every low responder: $r^j(\fSI) = 1$ for $u_j = 1$.
 
This failure of the surrogate index only becomes apparent on the individual level: in fact, it can still correctly estimate the sign of the average treatment effect. If the two doses are randomized in an experiment on subjects drawn from $\mathcal{C}^{\mathrm{obs}}$, the true average treatment effect is $\Eobs[Y(2) - Y(1)] = \Eobs[U] = \tfrac32 > 0$, while the surrogate index estimates 
\begin{equation*}
    \Eobs\big[\fSI(S(2)) - \fSI(S(1))\big]
    = \tfrac32 - \tfrac{c}{2},
\end{equation*}
which has the correct sign if $c < 3$. For $c \in (2, 3)$, the surrogate index therefore orders the two doses correctly by their average effect, and is in this sense a valid population-level surrogate, yet misranks the treatments for every N-of-1 low responder subject. Importantly, this does not contradict the fact that $\fSI$ is the best predictor of $Y$ from $(S,X)$, but it illustrates once more that the goal of correctly ranking treatments on an individual level does not correspond to, and can go against predictiveness of a surrogate map, as empirically demonstrated in \Cref{fig:cindex_vs_regret} in our case study \Cref{sec:ahms}.

\subsection{Optimality of the causal map under additive confounding}\label{sec:learning-causal}
\Cref{ex:running} suggests that in a range of settings, removing the influence of confounding from the surrogate map might improve individual-level surrogacy. In the following assumption, we effectively characterize such settings:
\begin{assumption}[Additive confounding]\label{asm:additive}
In the outcome structural equation, $S$ and $U$ are separable. In other words, there exist measurable functions $h$ and $k$ such that
\begin{equation*}
    Y = h(S,X,\epsilon_Y) + k(X,U,\epsilon_Y).
\end{equation*}
\end{assumption}
Intuitively, \Cref{asm:additive} restricts heterogeneity of the treatment effect to the level of surrogate responses: subjects with different latent types might have different surrogate responses to the same treatment, but once these responses are observed, the remaining heterogeneity of the long-term outcome is exogenous.
 
\begin{theorem}[Optimality of the causal map under additive confounding]\label{thm:causal}
Let \Cref{asm:no-direct-effect} and \Cref{asm:additive} hold. 
Then, for every N-of-1 subject $j$ with a finite treatment set $\mathcal{A}^j$, the causal map has zero individual-level regret:
\begin{align*}
    r^j(\fC) =0.
\end{align*}
\end{theorem}
We prove \Cref{thm:causal} in \Cref{app:proof-of-causal-thm}. Note that optimality of the causal map requires neither stability nor recoverability of the latent type $U^j$ (\Cref{asm:invertibility}). Further, the guarantee is uniform over treatments and N-of-1 subjects: it applies to (fully mediated) treatments that never appear in the observational study.
\begin{remark}[Learning the causal map]
Since \Cref{asm:no-direct-effect} is equivalent to exclusion restriction in instrumental variable literature, it makes the treatments valid instruments for the causal effect of $S$ on $Y$ \citep{angrist1996identification}. Under \Cref{asm:additive}, estimating the causal map is equivalent to solving a set of nonparametric instrumental-variable equations. Under further structural assumptions, one can use two-stage least squares, nonparametric or neural IV estimators \citep{newey2003instrumental,hartford2017deep}, control-function estimators \citep{newey1999nonparametric,imbens2009identification},  anchor regression \citep{rothenhausler2021anchor}, and proximal methods \citep{tchetgen2024introduction}. In \Cref{sec:ahms}, we evaluate a survival version of the control-function map as a causal surrogate map. 
\end{remark}
\subsection{Beyond additive confounding}\label{sec:learning-interaction}
A natural question is whether the causal surrogate map is also optimal in case when the confounding is not additive, i.e., one allows for interactions between $S$ and $U$ in the outcome structural equation. However, it quickly becomes apparent that if the latent type influences the long-term outcome beyond the surrogate responses, the within-subject ordering of two surrogate values may itself depend on the latent type, and thus, no fixed function of $(S,X)$ can be optimal for all subjects. 
The following proposition illustrates that generally, observational data are not sufficient to determine the best surrogate map:
\begin{proposition}[Observational data do not determine the best map]\label{prop:insufficient}
Let $\Pobs$ be given by Example~\ref{ex:running} with $c = 0$ and $\kappa \in (\tfrac12, 1)$. There exist two N-of-1 populations $\mathcal{J}_1$ and $\mathcal{J}_2$, both generated by the mechanisms of Example~\ref{ex:running} and satisfying \Cref{asm:no-direct-effect}, and a constant $c_0 > 0$, such that
\begin{equation*}
    \inf_f R_{\mathcal{J}_1}(f) = \inf_f R_{\mathcal{J}_2}(f) = 0
    \qquad\text{but}\qquad
    \max\big\{R_{\mathcal{J}_1}(f),\, R_{\mathcal{J}_2}(f)\big\} \ge c_0 \quad \text{for every surrogate map } f .
\end{equation*}
In particular, any map $\hat f = \Phi(\mathcal{D}^{\mathrm{obs}})$ that only depends on the observational data alone and does not have knowledge of the N-of-1 population has worst-case excess regret at least $c_0$.
\end{proposition}
We prove \Cref{prop:insufficient} in \Cref{app:proof-of-insufficient}. Thus, although under additive confounding, a single surrogate map (learnable from observational data) is optimal for \emph{any} population of N-of-1 subjects, in the general case, no such surrogate map exists. 

%% file: sections/syn-experiments.tex
\begin{figure}[t]
  \centering
  \begin{subfigure}[b]{0.34\linewidth}
    \centering
    \includegraphics[width=\linewidth]{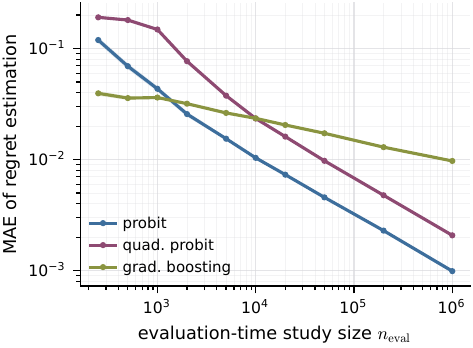}
    \caption{Regret estimation error vs.\ $n$}
    \label{fig:synth-n}
  \end{subfigure}%
  \hfill
  \begin{subfigure}[b]{0.64\linewidth}
    \centering
    \includegraphics[width=\linewidth]{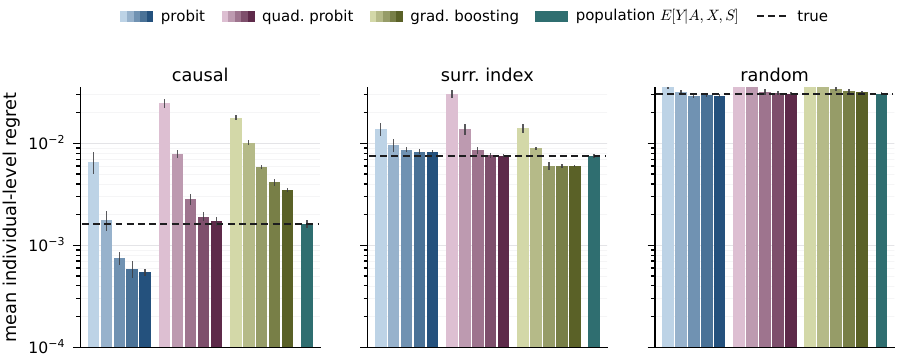}
    \caption{True vs.\ estimated regret for three surrogate maps}
    \label{fig:synth-maps}
  \end{subfigure}
  \caption{
  (a) Regret estimation error (evaluated at the surrogate index $\fSI$) as a function of the observational study size $n_{\evall}$ (log-log). 
  (b) Estimated and true individual-level regret of the surrogate index $\fSI(s,x)$, the causal map $\fC(s,x)$ and the random map at $n_{\evall}$ growing from $5$k (lightest shade) to $1$M samples (darkest shade), for three different outcome models. Population pseudo-regret is shown in teal. Dashed lines show the true
  individual-level regret of each map.}
  \label{fig:synth}
\end{figure}

We validate our framework on a synthetic data-generating process (DGP)
modeling the online-experimentation setting of \Cref{ex:e-commerce-experimentation}. 
Because the DGP is known in closed form, we can compute true individual-level regret, allowing us to investigate the validity of our pseudo-regret as an estimand, its finite-sample behavior, and its behavior under misspecification.

\textbf{Data-generating process.} We consider a nonlinear structural causal model of the treatments $A$, covariates $X$, surrogates $S \in \R^6$, and binary outcomes $Y \in \{0,1\}$ outlined in \Cref{sec:details-synthetic}. 
The shared structural parameters of the SCM are drawn once independently and shared by every subject and every split. We independently sample two disjoint treatment sets: the training-time treatments 
$\calA^{\mathrm{tr}}$ and evaluation-time treatments $\calA^{\mathrm{eval}}$. 

\textbf{Evaluation.} We sample the following datasets: $D^{\tr} = \{(A_i,X_i, S_i,Y_i)\}_{i=1}^{n_{\tr}}$ containing observational data with treatments in $\calA^{\mathrm{tr}}$, used to learn surrogate maps (cf.~\Cref{sec:learning-surrogate-maps}); $D^{\pop} = \{(A_i,X_i, S_i,Y_i)\}_{i=1}^{n_{\evall}}$, containing observational data with treatments in $\calA^{\evall}$, used to learn the outcome regression function at evaluation time; and a collection $\{D^j \}_{j \in \calJ^{\evall}}$ of $N_{\evall}$ N-of-1 evaluation subjects exposed to evaluation treatments $\calA^{\evall}$ on which we compute the individual-level pseudo-regret. We evaluate the following surrogate maps: the \emph{surrogate index} $\fSI(s,x) \coloneqq \P^{\tr}(Y=1 \mid S=s, X=x)$ \citep{athey2025index}, 
the causal surrogate map $\fC(s,x) \coloneqq \P^{\tr}(Y=1 \mid \mathrm{do}(S=s), X=x)$ (cf. \Cref{sec:learning-causal}), and a fixed
random linear functional of $(S, X)$ as a reference. For the outcome model, we consider three different estimators: pooled probit regression with treatment-specific coefficients for $(S, X)$ and pooled coefficients for $S \otimes X$; a more expressive quadratic probit regression, to which we add treatment-specific coefficients for $S \otimes X$ and $S \otimes S$; and
\emph{gradient boosting} as a nonparametric comparison.

In \Cref{fig:synth-n}, we consider the instantiation of the synthetic DGP \eqref{eq:synth-dgp} with additive confounding (cf.~\Cref{sec:learning-causal}), in which case the probit regression estimator is correctly specified. We report the mean absolute error of regret estimation $\mathrm{MAE} = \tfrac{1}{|\calJ_{\evall}|}\sum_j |r^j(f) - \hat r^j(f)|$ induced by the three outcome models, where $f$ is taken to be the surrogate index, and we vary $n_{\evall}$. The estimation error vanishes as $n_{\mathrm{eval}}$ grows, at a rate inherited from the outcome model, confirming that the pseudo-regret is a consistent estimator of the true individual-level regret (\Cref{cor:consistency}).

In \Cref{fig:synth-maps}, we consider a more general version of our synthetic DGP \eqref{eq:synth-dgp} with non-additive confounding, in which case the causal map incurs non-zero regret (cf.~\Cref{sec:learning-interaction}), and show the estimated pseudo-regret as well as the true regret of three surrogate maps ($\fSI$, $\fC$ and the random map) at different sample sizes $n_{\evall}$ and for different outcome models. 
The regret values are \emph{recovered correctly} by the correctly specified quadratic outcome model as the sample size grows. The maps are \emph{ranked correctly} by the probit models (including misspecified pooled probit) at all considered sample sizes. 
In \Cref{sec:details-synthetic}, we outline additional ablation studies: we investigate individual-level regret estimation under violation of \Cref{asm:invertibility} (recoverability), effects of non-additive confounding, goodness of ranking of surrogate maps at a growing sample size, and more.

%% file: sections/real-experiments.tex
\begin{figure}[t]
\centering
\begin{subfigure}[t]{0.49\textwidth}
\centering
\includegraphics[width=\linewidth]{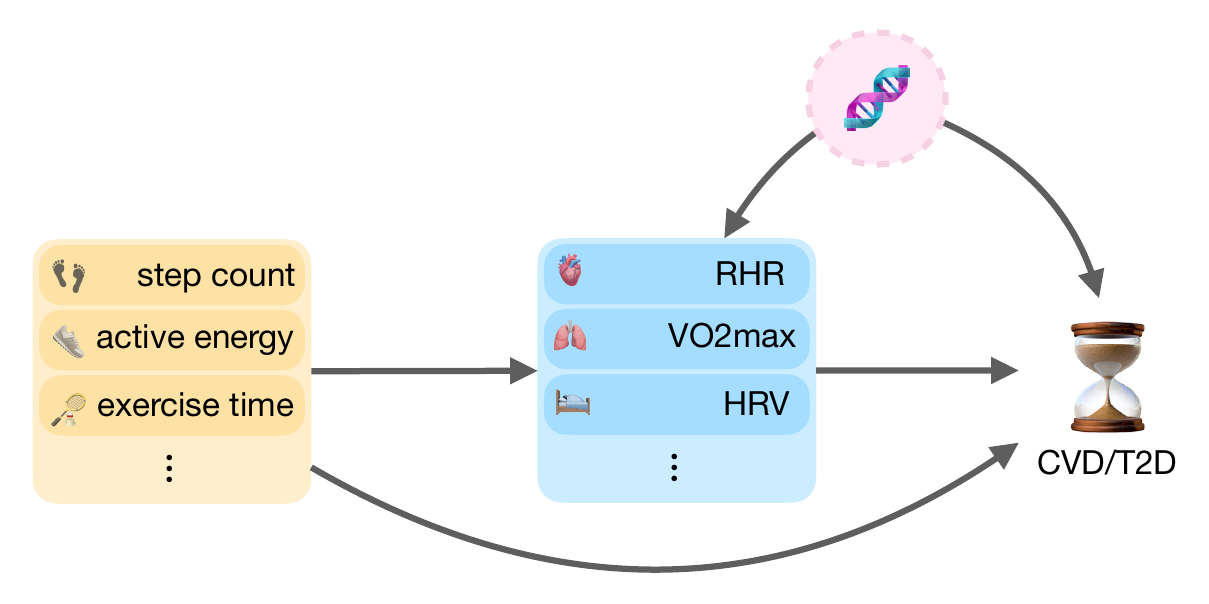}
\caption{Causal structure of the study}
\label{fig:ahms-causal}
\end{subfigure}
\begin{subfigure}[t]{0.49\textwidth}
\centering
\includegraphics[width=\linewidth]{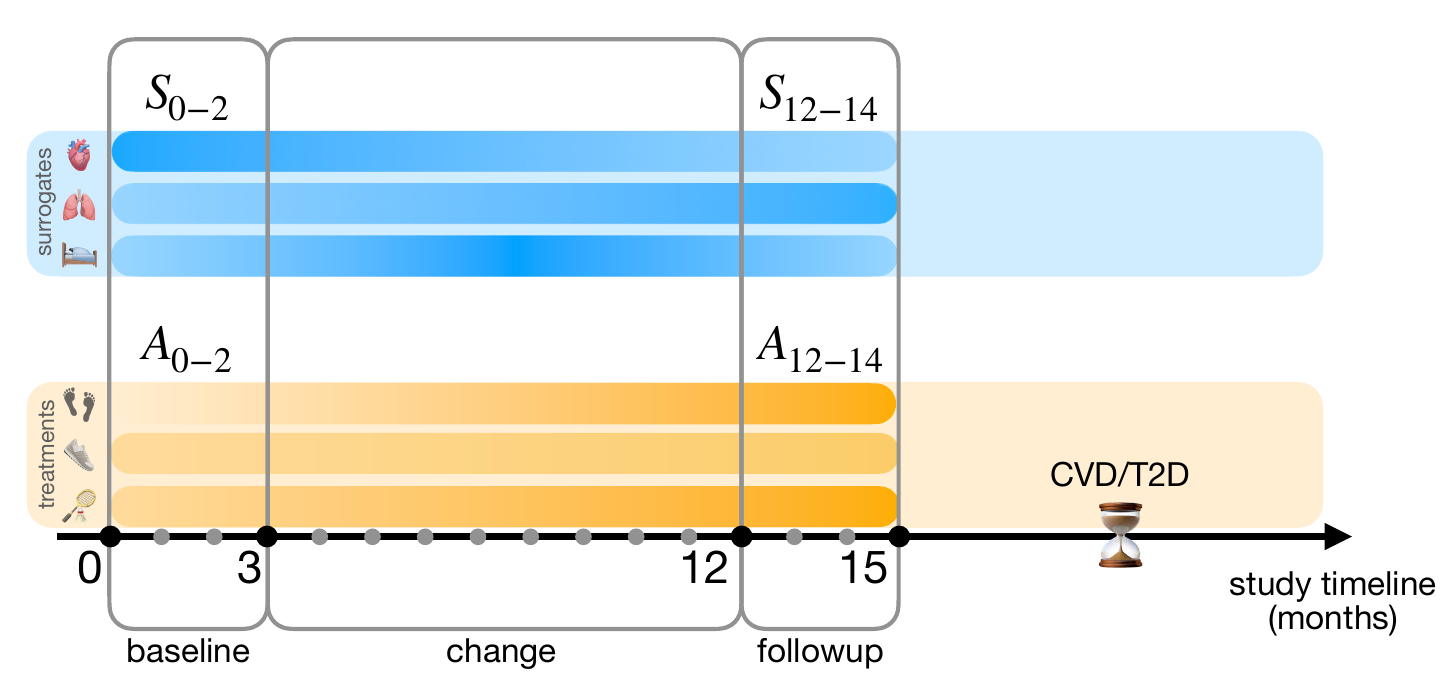}
\caption{Temporal structure of the study}
\label{fig:ahms-temporal}
\end{subfigure}
\caption{(a) Mapping of the AHMS study onto the causal setting in \Cref{sec:setting}. (b) Illustration of a $15$-month within-subject change window. The treatment label is the change in an activity metric, the surrogate vector is the change in wearable markers, the outcome is time-to-onset of cardiometabolic disease (cardiovascular disease or/and diabetes mellitus type 2).}
\label{fig:ahms-illustration}
\end{figure}
We illustrate our framework using real-world wearable and health data from the Apple Heart and Movement Study, a large-scale longitudinal cohort of U.S. adults with continuous wearable measurements and survey data recorded over up to 5 years  \citep{macrae2021apple,truslow2024understanding}. We ask: can we evaluate which combinations of wearable biomarkers are good individual-level surrogates for the effect of lifestyle interventions on cardiometabolic health? 

Since AHMS is a single observational study, we first map it onto our causal framework in \Cref{sec:setting}: we segment each participant's time series data into \emph{change windows} (cf. \Cref{app:ahms-windows} for details). Each change window contains a baseline, change and followup period (illustrated in \Cref{fig:ahms-temporal}). As treatment labels for each window, we consider discretized within-window changes in one of the six daily activity metrics (step count, walking/running distance, exercise time, stand time, active energy burned, flights climbed). As the surrogate vector, we consider standardized within-window change in six wearable biomarkers (resting heart rate, heart rate variability, VO\textsubscript{2}max, walking heart rate, six-minute walk distance, walking speed) and, additionally, $256$-dimensional embeddings of a photoplethysmogram (PPG) foundation model \citep{large-scale-training2024}. Both the activity metrics and the wearable biomarkers are fixed in advance, and we perform no  outcome-based feature selection. Our outcome of interest is the time until first onset of a cardiometabolic event: a composite of coronary and peripheral artery disease, myocardial infarction, coronary revascularization, heart failure, stroke, and type-2 diabetes. We combine these outcomes since their incidence is consistently associated with physical activity and lifestyle \citep{mortalitymen2011,Kyu2016}. We describe our cohort filtering in \Cref{app:ahms-cohort} and provide more details on the treatments, surrogates and outcomes in \Cref{app:ahms-windows}.

A central difference from a true N-of-1 trial is that behavior changes in AHMS are not randomized: participants have activity patterns based on motivation, health status and more. We partially mitigate this confounding by our change-from-baseline design and use of change windows. Additionally, we adjust for subject-level covariates such as baseline age, socioeconomic status etc. (\Cref{app:ahms-windows}), and within-subject varying covariates such as calendar time, season and time since enrollment (\Cref{sec:extension-to-x-random}), which accounts for aging and seasonal effects. We assume the residual confounding to be captured in some latent type $U^j$ as in \Cref{sec:setting} (e.g., physiology or genetics). This excludes unobserved confounders that vary within a participant over time,
such as an injury, acute illness or life event that changes both activity and
cardiometabolic risk within a window. Such confounding cannot be ruled out in
observational data, and we view the case study as a proof of concept under the
stated assumptions. The resulting causal structure of the AHMS study is depicted in \Cref{fig:ahms-causal}.

\paragraph{Candidate surrogate maps.} We fit multiple surrogate maps on a separate observational cohort $D^{\tr} = \{(A_i,S_i,X_i,Y_i)\}_{i=1}^{n_{\tr}}$. We fit the maps on the surrogate space comprised of within-window wearable biomarker changes, as described above. First, we note that wearable biomarkers (metrics) can be evaluated on their own as a univariate surrogate map $f(S,X) = S_k$. This allows us to evaluate, e.g., the change in VO\textsubscript{2}max (mL/kg/min) as an individual-level surrogate map.

Additionally to the fixed metrics, we learn and evaluate the following surrogate maps: 1) The unadjusted Cox model, which uses only $S$; 2) the adjusted Cox model, which takes in $S$ and adjustment covariates (age, sex, socioeconomic status, baseline health status and more); 3) a two-stage control function version of the Cox model, which attempts to correct endogeneity of the surrogate space by using $A$ as instruments \citep{newey1999nonparametric}. We fit versions of 1), 2) and 3) on the full surrogate space, only the subset of wearable biomarkers (metrics), and only on the subset of PPG embeddings. Additional details on the definition and fitting of the surrogate maps are given in \Cref{app:ahms-maps}.

\subsection{Evaluation procedure and results}
\label{sec:pseudo-outcome}
\begin{figure}[t]
  \centering
  \begin{subfigure}{\linewidth}
    \centering
    \includegraphics[width=0.9\linewidth]{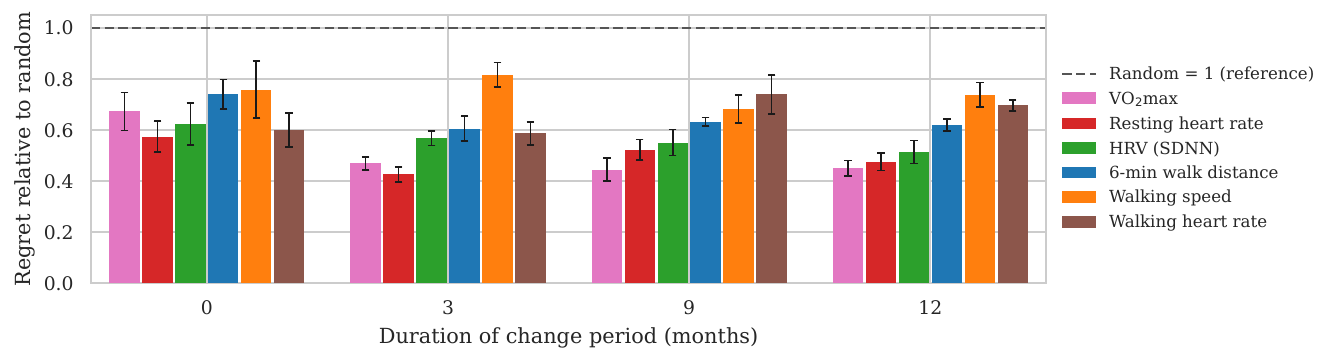}
    \caption{Fixed wearable biomarkers, regret relative to the random map.}
    \label{fig:fixed_surrogates}
  \end{subfigure}

  \vspace{0.5em}

  \begin{subfigure}{\linewidth}
    \centering
    \includegraphics[width=0.9\linewidth]{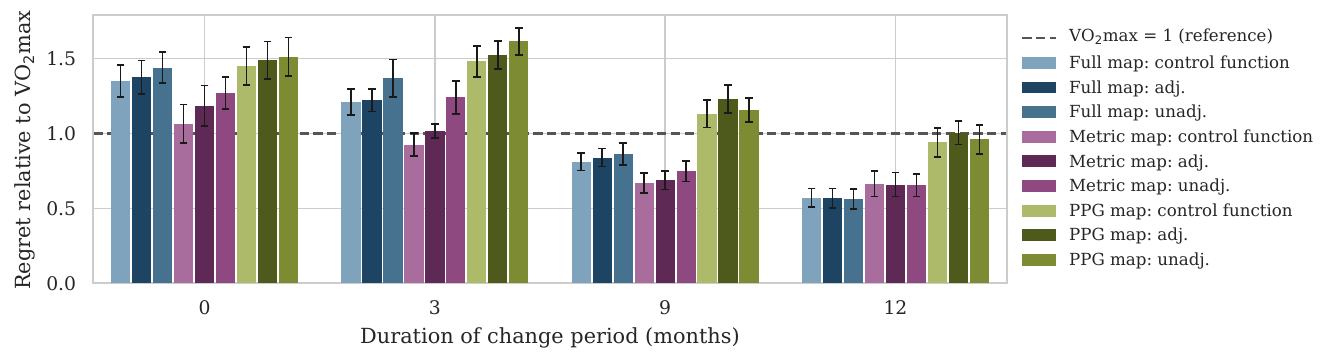}
    \caption{Learned surrogate maps, regret relative to VO\textsubscript{2}max.}
    \label{fig:regret-ppg}
  \end{subfigure}
  \caption{Average individual-level regret as a function of the change period duration. (a) Fixed wearable biomarkers as surrogate maps, relative to the random map (values below 1 indicate lower regret than chance). (b) Learned surrogate maps, relative to VO\textsubscript{2}max (values below 1 indicate lower regret than VO\textsubscript{2}max). Metric-based maps attain the lowest regret across most change windows, and especially for shorter windows,  control function maps yield lower regret  than adjusted and non-adjusted maps. The bars are means over 20 cross-fitting folds, error bars are 95\% confidence intervals. }
  \label{fig:ahms-regret}
\end{figure}
On a disjoint part of the study $D^{\pop} = \{(A_i,S_i,X_i,Y_i)\}_{i=1}^{n_{\evall}}$ we fit an L2-penalized Cox model for the composite cardiometabolic outcome using as input $A,X,S$ as in \Cref{alg:evaluation-pipeline}. We take as the pseudo-label $\hat \mu^j(a)$ the negative linear predictor term of the Cox model, since its treatment ranking is identical to survival probability at any time point (\Cref{app:ahms-eval}). Finally, on a disjoint collection of subjects $\calJ^{\evall}$ with data $D^j =\{(X^j_i, A^j_i, S^j_i)\}_{i=1}^{n_j}$ from multiple change windows, we compute the individual-level pseudo-regret via imputing $\hat \mu^j(a)$ as in \Cref{alg:evaluation-pipeline} and average over the $N$-of-1 subjects. For the final evaluation, we perform cross-fitting with $K=20$ folds, where in each fold we use 45\% of data as $D^{\tr}$, 45\% of data as $D^{\pop}$ and the remaining 10\% of data as $\{ D^j \}_{j \in \calJ^{\evall}}$. Full details are given in \Cref{app:ahms-eval}.

\paragraph{Ranking of fixed biomarkers as individual-level surrogates.}
In \Cref{fig:fixed_surrogates}, we compare the six wearable biomarkers as individual-level surrogates across change windows of different durations. We divide the regret values by the regret of the random map (\Cref{app:ahms-maps}), so that a relative regret of $1.0$ corresponds to random guessing. All biomarkers perform better than chance. VO\textsubscript{2}max and resting heart rate achieve the lowest regret for change periods of three months and longer, and the surrogacy of VO\textsubscript{2}max improves as the change period duration increases.
\paragraph{Evaluation of biomarker- and PPG-based surrogate maps.} 
In \Cref{fig:regret-ppg}, we report the average individual-level regret
  of the learned surrogate maps relative to the regret of the reference surrogate VO\textsubscript{2}max, as we vary
  the duration of the change period. First, we observe that surrogate maps fit on wearable metrics only have the
  lowest regret across change periods of 0, 3 and 9 months, and are among the best for the 12 month period. Adjustment for baseline covariates (adjusted Cox model) and
  endogeneity (control-function method) yield consistent improvements over the unadjusted surrogate index map, and these improvements are especially prominent for shorter change periods. Moreover, the control-function map mostly attains the lowest regret, in line with our theoretical results  (cf.~\Cref{sec:learning-causal}). We observe that augmenting the surrogate space with PPG foundation model embeddings mostly does not improve performance. PPG-only maps consistently yield higher
  regret than full-space and metric-only maps. 
The relative improvements over the fixed
  surrogate (VO\textsubscript{2}max) grow larger as the change period increases. 

\begin{figure}[t]
\floatbox[{\capbeside\thisfloatsetup{capbesideposition={right,top},capbesidewidth=7cm}}]{figure}[\FBwidth]
{\caption{Held-out C-index versus individual-level regret for three surrogate maps with different surrogate input space at the 9-month change period. The result suggests that predictive performance is not indicative of       
  individual-level treatment ranking ability.
}\label{fig:cindex_vs_regret}}
{\includegraphics[width=0.4\textwidth]{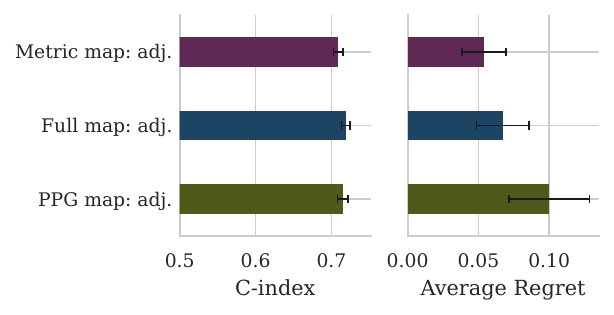}}
\end{figure}

\vspace{-10pt}
\paragraph{Surrogate map predictive performance vs. individual-level regret.}
A natural question is whether a surrogate map's predictive accuracy for the long-term outcome is a reliable proxy for its individual-level treatment-ranking ability. If so, one could simply select maps by standard predictive metrics. \Cref{fig:cindex_vs_regret} shows that this is not the case. We compare three adjusted-Cox surrogate maps differing only in their surrogate input space (metrics only, full space, PPG only) along two axes: their held-out performance as measured by the concordance index (C-index) \citep{Harrell1982}, and their individual-level regret. In \Cref{fig:cindex_vs_regret}, the three maps attain similar C-indices, with the metrics-only map the  lowest. At the same time, the metrics-only map achieves the lowest regret. This confirms our central premise that population-level predictiveness is a statistical property of the surrogate-outcome joint distribution, whereas individual-level surrogacy measures correctness of within-participant ordering of counterfactual outcomes, and the two goals can oppose each other. Our findings thus underscore why a dedicated evaluation framework for individual-level surrogacy is necessary.

%% file: sections/related_work.tex
Our work draws on and contributes to several lines of research: the statistical and causal evaluation of surrogate endpoints, the more recent line of learning of surrogate maps from multi-dimensional intermediate measurements, the N-of-1 experimental design, and surrogates for individualized decisions.
\paragraph{Population-level surrogacy criteria.}
The first formal criterion is due to \citet{prentice1989surrogate}, and requires the primary outcome to be conditionally independent of treatment given the surrogate in a population. \citet{freedman1992statistical} quantify the degree of surrogacy through the proportion of the treatment effect explained by the surrogate. Both criteria refer to the average effect in a single trial and are known to be prone to the so-called \emph{surrogate paradox} \citep{chen2007criteria,vanderweele2013surrogate}.
The meta-analytic framework \citep{buyse2000validation} instead aims to measure correlation between trial-level average treatment effects on the surrogate and on the outcome across multiple randomized trials. This framework is often regarded as the gold standard for surrogate endpoint evaluation \citep{stijven2025evaluation,bujkiewicz2026methods}. 

There exist multiple causal surrogacy frameworks, often formulated as conditions on the underlying causal graph of $(A,X,S,Y)$ or/and the corresponding potential outcomes: principal surrogacy \citep{frangakis2002principal,gilbert2008evaluating}, strong surrogacy \citep{lauritzen2004discussion}, and consistent surrogacy \citep{chen2007criteria,vanderweele2013surrogate}. Although principal surrogacy, similarly to our work, operates on tuples $(S(a),S(a'))$ of surrogate potential outcomes, it mostly relies on their imputation to evaluate (population-level) surrogacy, and requires ignorability. We refer the reader to 
\citet{joffe2009related} for a comparison between these frameworks and their connection to mediation analysis \citep{robins1992identifiability,pearl2022direct}. \citet{pearl2011transportabilityext} provide a definition of surrogacy based on transportability between trials. All of the listed criteria are defined with respect to treatment effects in a population.
As we illustrate in \Cref{sec:pop-vs-ind}, surrogacy at the population level does not imply surrogacy at the individual level.

\paragraph{Surrogates for individualized decisions.}
A recent line of work attempts to characterize surrogates from an individual-level perspective. \citet{xu2025evaluating} propose to evaluate surrogates by the regret of the individualized treatment rules (ITRs) learned from them. Despite a similar terminology, both the problem and the notion of regret in \citet{xu2025evaluating} differ from ours. In \citet{xu2025evaluating}, an ITR is understood as an assignment of a binary treatment from pre-treatment covariates. The surrogate is then used to estimate the conditional average treatment effect (CATE) $\EX[Y(1) - Y(0) \mid X=x]$  via the surrogate CATE $\EX[S(1) - S(0) \mid X=x]$. The regret is the loss in population value relative to the ITR based on the outcome CATE. 
In contrast, in the N-of-1 setting, the decision is made after an individual's own surrogate responses to several treatments have been observed. The regret of a surrogate map is measured against the individual's counterfactual outcome means $\mu^j(a)$ within its own structural causal model which might depend on unobserved characteristics. \citet{gao2024role} use surrogates to construct more efficient conformal prediction intervals for individual treatment effects.  \citet{yang2024targeting} impute long-term outcomes with a surrogate index and
learn a targeting policy on the imputed outcomes. They show that the conditions
for valid effect estimation with imputed outcomes can be relaxed when the goal is policy optimization. This is close in spirit to our notion of regret. However, their policy assigns one of a \emph{fixed set of treatments} from pre-treatment covariates and is evaluated by its value in the population under statistical surrogacy, whereas we rank \emph{new} treatments within a subject from their observed surrogate responses, in the presence of latent confounding. 
In total, the listed works, similarly to the broad literature on ITRs  \citep{kosorok2019precision}, consider rules that assign known treatments based on pre-treatment covariates and are evaluated on a population level. 

Our pseudo-outcomes \eqref{eq:pseudo-outcomes} may resemble a CATE in which the surrogates are treated as additional covariates. However, the two differ substantially. Importantly, the surrogate $S$ is a post-treatment variable, and treating it as an additional covariate mixes units with $S=s$ under two different treatments. Thus, CATE-like treatment of the surrogate 
compares different individuals and removes individualization of the treatment effect. Our pseudo-regret instead uses the contrast
$\mathbb{E}^{\mathrm{obs}}[Y \mid A=a, X=X^j, S=S^j(a)] - \mathbb{E}^{\mathrm{obs}}[Y \mid A=a', X=X^j, S=S^j(a')]$,
which evaluates each treatment at the subject's own potential surrogate response. Conditioning on both potential surrogate
responses is possible only because they are observed in the N-of-1 design. In a typical observational study with one treatment per subject, these are cross-world quantities.
\paragraph{Learning surrogate maps from multiple intermediate measurements.}
The surrogate index \citep{athey2025index} aims to predict the long-term outcome from a vector of intermediate measurements and identifies average treatment effects under Prentice surrogacy conditions and transportability between experimental and observational samples.
\citet{kallus2025role} characterize the efficiency gains from surrogates when the outcome is partially observed. \citet{chen2023semiparametric} develop semiparametric estimators of long-term treatment effects.
Related approaches estimate an optimal surrogate from a randomized trial \citep{price2018estimation}, learn plug-in surrogate maps by minimizing the error of the induced CATE \citep{margueritte2026learning}, or combine the surrogate index with the meta-analytic framework \citep{stijven2025evaluation}. When surrogates and outcome are confounded, statistical surrogacy fails even if the surrogates fully mediate the treatment effect. \citet{imbens2025long} address such confounding by exploiting the sequential structure of short-term outcomes.  \citet{bibaut2023long,bibaut2024nonparametric,vanderlaan2025nonparametric} use historical experiments as instruments to learn a bridge function as a confounding-robust surrogate index for the average effect of new treatments. In contrast to this line of work, we target within-individual treatment rankings, and not estimation of average or conditional treatment effects. Our proposed evaluation criterion \eqref{eq:individual-regret} is invariant to monotone transformations of the surrogate map, does not require accurate estimation of effects, and thus is a complementary metric of surrogacy. 
\paragraph{N-of-1 trial design.}
The N-of-1 trial design \citep{guyatt1990n,lillie2011n,schork2015personalized} alternates treatments within a single individual and is the gold standard for individual-level treatment selection. Statistical methods for analyzing N-of-1 trials include mixed-effect models \citep{zucker1997combining,duan2013single,araujo2016understanding}. Recent work adapts the N-of-1 design to digital health interventions \citep{klasnja2015microrandomized}.  \citet{daza2018causal} formalizes N-of-1 observational studies of self-tracked time series. 
Most N-of-1 analyses assume that the outcome of interest is measured repeatedly within the individual. In contrast, our framework is most interesting in the setting in which the outcome can be observed at most once or is very costly to measure.

%% file: sections/discussion.tex
In this work, we formalize individual-level surrogacy in the N-of-1 experimentation setting through the individual-level regret of a surrogate map-induced treatment policy, and establish conditions under which it is identifiable and can be computed from observational data. We thus address a gap in the existing notions of surrogacy, which target estimation of population-level treatment effects. 

Our setting generalizes Prentice-style statistical surrogacy assumptions and allows for unobserved confounding between surrogates and outcome. Our identifiability result relies on recoverability of the latent type, which is untestable and
might be violated in practice. We study such violations empirically
(\Cref{sec:synthetic-invertibility}), show that comparisons between surrogate maps are unaffected by certain kinds of bias, and propose a sensitivity analysis (\Cref{sec:map-comparisons-under-violation}). An interesting direction for future work is partial identification: under additional structure, such as a discrete latent type, one could relax the point-identifiability of the latent type to concrete identified sets, resulting in partial identification of the individual-level regret.

On the example of longitudinal wearable health data, we show how our framework allows us to rank surrogate maps and fixed biomarkers as individual-level surrogates for effects of lifestyle interventions. Since the study is observational, unobserved time-varying confounding may
remain. Validating the resulting rankings would require interventional $N$-of-1
data with long-term follow-up, which presents an exciting direction for experimental physiology. 

Finally, we note that our proposed evaluation extends beyond the biomedical setting, and can be applied to any context in which a decision-maker must select among
actions for a single unit using intermediate measurements while the primary outcome remains unobserved.

%% file: appendix/details_on_regret.tex
\paragraph{Pairwise definition of regret.} Instead of computing individual-level regret \eqref{eq:individual-regret} over all pairs of treatments in $\calA^j$, we could have just computed it over full treatment set $\calA^j$, which recovers the classical notion of regret as the cost of not selecting an individual-level best treatment. Here, we show that the pairwise definition is stricter, and thus also controls the classical individual-level regret. However, the converse fails as soon as $|\calA^j| \geq 3$. 
\begin{lemma}\label{lem:order-equiv}
Let $f$ be a valid surrogate map and $j \in \calJ$. The following are equivalent:
\begin{enumerate}[label=(\roman*)]
    \item $\succeq^j_f \,\subseteq\, \succeq^j$, i.e. $f$ recovers the treatment  ranking of subject $j$;
    \item $r^j(f) = 0$;
    \item $\pi_f(j; \calB) \subseteq \argmax_{a \in \calB} \mu^j(a)$ for any treatment subset $\calB \subseteq \calA^j$.
\end{enumerate}
Finally, $r^j\big(f; \calA^j\big) \leq \binom{|\calA^j|}{2} \, r^j(f)$.
\end{lemma}

\begin{proof}
(i) $\Rightarrow$ (iii) follows by definition of the ordering. (iii) $\Rightarrow$ (ii) follows by application to all pairs of treatments.
(ii) $\Rightarrow$ (i): if $a \succeq^j_f a'$ then $a \in \pi_f(j;\{a,a'\})$, and
$r^j(f;\{a,a'\}) = 0$ implies $\mu^j(a) = \max\{\mu^j(a), \mu^j(a')\}$, and thus $a \succeq^j a'$.

For the bound, define the worst surrogate-selected treatment $a^\dagger \in \argmin_{a \in \pi_f(j;\calA^j)} \mu^j(a)$ and the ground-truth best treatment 
$a^\star \in \argmax_{a \in \calA^j} \mu^j(a)$. Observe that 
$r^j(f; \{a^\star, a^\dagger\}) \geq \mu^j(a^\star) - \mu^j(a^\dagger) = r^j(f;\calA^j)$. The claim follows.
\end{proof}

We conclude that if the pairwise regret of a surrogate map is zero, its  ``classical'' regret will be zero as well. 

We choose the pairwise version of regret for multiple reasons: first, the classical regret  $r^j(f;\calA^j)$ is a function of the whole set of treatments: in particular, if the set contains one clearly best treatment and multiple inferior, but similar other treatments, the regret of many maps will be zero. However, if we then expose the subject to only the inferior treatments and ask the surrogate map to rank them, the result could be completely wrong even though the regret of the map on the same subject and full $\calA^j$ is zero. As an example (cf. \Cref{sec:ahms}), a subject could try marathon running and two mild walking routines. It might be clear via many maps that marathon running is better for the subject's endurance, however, ultimately, the subject might want to stick to walking for other reasons, which necessitates correctly ranking the walking routines as well. 

Second, as we show in \Cref{sec:generalization}, the pairwise definition of regret allows us to generalize evaluation results to new N-of-1 trials containing previously unseen treatments under the \emph{mild diversity condition} on the distribution of surrogate response pairs $(S^j(a), S^j(a'))$: if instead we used the classical definition, we would have to impose the diversity condition on the distribution of arbitrarily large tuples of surrogate responses, which could be much harder to satisfy in a small evaluation-time population of N-of-1 subjects. 

\paragraph{Choice of outcome labels.} We comment on the choice of labels  $\mu^j(a)$ in \eqref{eq:individual-regret}. One
could instead use other seemingly more informative labels $L^j(a)$, such as the realized outcome $Y^j(a)$ or $\EX^j[Y^j(a) \mid S^j(a), X^j, U^j]$, and define the ``more refined'' regret 
$r^j_L(f;\calB) \coloneqq \EX^j\big[\max_{a \in \calB} L^j(a)\big]
- \min_{a' \in \pi_f(j;\calB)} \EX^j\big[L^j(a')\big]$. However, for any such more refined label with  
$\EX^j[L^j(a)] = \mu^j(a)$, the tower property gives
\[
    r^j_L(f; \calB) = r^j(f; \calB) + c^j(\calB),
    \qquad
    c^j(\calB) \coloneqq \EX^j\Big[\max_{a \in \calB} L^j(a)\Big]
        - \max_{a \in \calB} \mu^j(a) \;\geq\; 0 ,
\]
where the offset $c^j(\calB)$ does not depend on the surrogate map $f$. 
In particular, although the regrets are not equal, they \emph{rank all surrogate maps equally}. Thus, importantly, a minimizer of
\eqref{eq:individual-regret-B} also minimizes the regret based on oracle realized subject-level outcomes $Y^j(a)$.

\paragraph{Treatment ranking error.}
Besides the regret, we could also consider the \emph{treatment ranking error} of a map $f$, i.e. the total fraction of misranked treatment pairs. For a surrogate map $f$ and a subject $j \in \calJ$, we define the treatment ranking error and its population average as
\begin{equation}\label{eq:ranking-error}
    \ell^j(f) \coloneqq \binom{|\calA^j|}{2}^{-1} \sum_{\{a,a'\} \subseteq \calA^j, a \neq a'} \ind \bigl\{ r^j(f;\{a,a'\}) > 0 \bigr\} \in [0,1],
    \qquad
    L_{\calJ}(f) \coloneqq \frac{1}{|\calJ|} \sum_{j \in \calJ} \ell^j(f),
\end{equation}
and analogously, the pseudo-ranking error $\tilde\ell^j(f)$. The ranking error is thus the 0-1 counterpart of the regret, and by \Cref{lem:order-equiv}, $\ell^j(f) = 0$ if and only if $r^j(f) = 0$. Unlike the regret, $\ell^j(f)$ depends on the outcome means only through their ranking, and is therefore invariant under strictly increasing transformations of $\mu^j$, such as a change of the outcome scale. A random ranking of every pair has expected ranking error $1/2$.

%% file: appendix/consistency_of_regret.tex
\subsubsection{Empirical evaluation pipeline}\label{sec:algorithm}
We now describe the concrete empirical procedure \Cref{alg:evaluation-pipeline} to evaluate surrogate maps via individual-level pseudo-regret based on our identifiability result \Cref{thm:regret-identifiability}. We consider access to a sample $D^{\pop} = \{(A_i, X_i, S_i, Y_i) \}^{n_{\pop}}_{i=1}$ from the observational study, drawn i.i.d.\ from $\P^{\pop}$. This dataset contains one treatment and one long-term outcome per subject. Further, we consider access to a collection of evaluation N-of-1 subjects $\calJ^{\evall}$, where for each N-of-1 subject, we observe a sequence of exposures followed by intermediate measurements only,
\begin{align*}
    D^j = \{(A^j_i, X^j_i, S^j_i) \}_{i=1}^{n_j}, \quad \calA^j =\{A^j_1,...,A^j_{n_j}\},
\end{align*}
where $S^j_i = S^j(A^j_i)$ by consistency. We assume $| \calA^j | \geq 2$. For simplicity, we assume that all treatments in $\calA^j$ are distinct. 

The empirical procedure for estimating individual-level regret and treatment ranking error \eqref{eq:ranking-error} of a surrogate map $f$ on a population of N-of-1 subjects $\calJ^{\evall}$ is described in \Cref{alg:evaluation-pipeline}. In \Cref{sec:consistency-proof}, we show that empirical individual-level pseudo-regret is a consistent estimator of the true regret (combined with \Cref{thm:regret-identifiability}) and provide the corresponding error bound which holds uniformly over all surrogate maps $f$. 
Note that this assumes that the surrogate map $f$ is learned on a separate sample independent from the evaluation sample, as we do in \Cref{sec:syn_exp} and \Cref{sec:ahms}. We empirically validate the finite-sample behavior of our evaluation pipeline for different conditional mean estimators in \Cref{sec:syn_exp}.
\begin{algorithm}[h]
\DontPrintSemicolon
\KwIn{Sample $D^{\pop}$ from the observational study; collection $\{D^j\}_{j \in \calJ^{\evall}}$ of N-of-1 samples; surrogate map $f$}
\KwOut{Estimated average individual-level pseudo-regret $\widehat R(f)$ and ranking error
      $\widehat \calL(f)$}
Fit the outcome model $\widehat m(a,x,s)$ of $\EX^{\pop}[\,Y \mid A=a, X=x, S=s\,]$ on
$D^{\pop}$\;
\For{$j \in \calJ^{\evall}$}{
  \For{$A^j_i \in \calA^j$}{
     impute the pseudo-outcome
     $\widehat \mu^j(A^j_i) \gets \widehat m\big(A^j_i, X^j_i, S^j_i\big)$\;
     compute the surrogate value
     $\widehat v^j_f(A^j_i) \gets f\big(S^j_i, X^j_i\big)$\;
  }
  \For{each pair $\{a,a'\} \subseteq \calA^j$}{
     $\widehat\pi^j \gets \argmax_{b \in \{a,a'\}} \widehat v^j_f(b)$\;
     $\widehat r^j_{aa'} \gets \max_{b \in \{a,a'\}} \widehat \mu^j(b)
        \;-\; \min_{b \in \widehat\pi^j} \widehat \mu^j(b)$\;
  }
  $\widehat r^j(f) \gets \binom{|\calA^j|}{2}^{-1} \sum_{\{a,a'\}} \widehat r^j_{aa'}$,
  \quad
  $\widehat \ell^{\,j}(f) \gets \binom{|\calA^j|}{2}^{-1} \sum_{\{a,a'\}}
      \ind\big\{\widehat r^j_{aa'} > 0\big\}$\;
}
\Return{$\widehat R(f) \gets \dfrac{1}{|\calJ^{\evall}|}\displaystyle\sum_{j \in \calJ^{\evall}}
\widehat r^j(f)$, \quad
$\widehat \calL(f) \gets \dfrac{1}{|\calJ^{\evall}|}\displaystyle\sum_{j \in \calJ^{\evall}}
\widehat \ell^{\,j}(f)$}
\caption{Empirical individual-level pseudo-regret via outcome imputation}
\label{alg:evaluation-pipeline}
\end{algorithm}

\subsubsection{Consistency of the estimator}\label{sec:consistency-proof}

We show that the empirical pseudo-regret computed in \Cref{alg:evaluation-pipeline} consistently estimates the individual-level regret, and bound its error by the error of the outcome model. We fix an N-of-1 subject $j$ with constant covariates $X^j$ (as in \Cref{sec:eval}) for which \Cref{asm:support-inclusion,asm:invertibility} hold. We write $m^{\mathrm{obs}}(a,x,s) := \mathbb{E}^{\mathrm{obs}}[Y \mid A=a, X=x, S=s]$ for the population-level outcome regression function, and $\widehat m$ for its empirical estimate learned on the sample $D^{\mathrm{obs}}$ from the observational study. For every treatment $a \in \calA^j$, we denote by
\begin{equation*}
\widehat \mu^j(a) := \widehat m\big(a, X^j, S^j(a)\big), \qquad e^j(a) := \widehat \mu^j(a) - \tilde \mu^j(a)
\end{equation*}
the empirical imputed pseudo-outcomes and their errors, where $\tilde\mu^j(a) = m^{\mathrm{obs}}(a, X^j, S^j(a))$ is the population-level pseudo-outcome \eqref{eq:pseudo-outcomes}. Since the surrogates are noiseless, $S^j(a)$ is constant, and the surrogate induced score $\mathbb{E}^j[f(S^j(a), X^j)] = f(S^j(a),X^j)$ does not depend on $\hat m$, and thus, the estimation error of individual-level pseudo-regret can be attributed to imputed outcome labels only.

\begin{proposition}[Plug-in error bound]
\label{prop:plugin-bound}
Denote by $\calP^j$ the set of distinct pairs in $\calA^j$. For every outcome model $\widehat m$ and every surrogate map $f$,
\begin{align}
\big|\widehat r^{\,j}(f) - r^j(f)\big| &\le \frac{1}{|\mathcal{P}^j|}\sum_{\{a,a'\} \in \mathcal{P}^j} \big|e^j(a) - e^j(a')\big| \le 2\max_{a \in \mathcal{A}^j} \big|e^j(a)\big|.
\end{align}
\end{proposition}
\begin{proof}
Fix a pair of treatments $\{a,a'\} \in \mathcal{P}^j$ and consider the surrogate-induced policy $\pi := \pi_f(j;\{a,a'\})$. The regret of the pair equals either $[ \tilde \mu^j (a) - \tilde \mu^j (a') ]_{+}$, $[ -\tilde \mu^j (a) + \tilde \mu^j (a') ]_{+}$ or $| - \tilde \mu^j (a) + \tilde \mu^j (a') |$ depending on the value of $\pi$, and can be thus written as a function $\phi_f(\Delta_{a,a'})$ with $\Delta_{a,a'} =  \tilde \mu^j (a) - \tilde \mu^j (a')$. Similarly, the empirical pseudo-regret can be written as $\phi_f(\hat \Delta_{a,a'})$, where $\hat \Delta_{a,a'} = \hat \mu^j (a) - \hat \mu^j (a')$. As we see, $\phi_f$ is 1-Lipschitz, and thus 
\begin{align*}
  |  \hat r^j(f; \{a,a'\}) - \tilde r^j(f; \{a,a'\}) | &= | \phi_f(\hat \Delta_{a,a'})-\phi_f(\Delta_{a,a'})| = \\
  | \phi_f(\Delta_{a,a'} + e^j(a) - e^j(a'))-\phi_f(\Delta_{a,a'})| &\leq |e^j(a) - e^j(a')|.
\end{align*}
Via \Cref{thm:regret-identifiability}, we have $\tilde r^j = r^j$, and the claim follows. 
\end{proof}
 
\begin{corollary}[Consistency]
\label{cor:consistency}
Denote by $\widehat m_n$ the regression function fitted on $D^{\pop}$ with $| D^{\pop} | = n$. If $\widehat m_n(a, X^j, S^j(a)) \xrightarrow{p}  m^{\mathrm{obs}}(a, X^j, S^j(a))$ for all $a \in \mathcal{A}^j$, then $\sup_f |\widehat r^{\,j}(f) - r^j(f)| \xrightarrow{p} 0$.
\end{corollary}
 
The corollary follows directly from \Cref{prop:plugin-bound} by continuous mapping theorem.

We note that both the error bound and the consistency result hold uniformly over surrogate maps. Further, empirical regret inherits the convergence rate of the corresponding regression function, as illustrated in \Cref{fig:synth-n}. 

\subsubsection{Surrogate map comparisons under violation of \Cref{asm:invertibility}}\label{sec:map-comparisons-under-violation}

Theorem 1 identifies the labels $\mu^j(a)$ under Assumption 2. Without it, the
pseudo-outcome \eqref{eq:pseudo-outcomes} is still well defined under \Cref{asm:support-inclusion}, but conditioning on
$(A,X,S)$ is no longer sufficient to recover the latent type. 
With $m$ as in \Cref{sec:proof-of-thm-1}, the outcome regression satisfies
\[
m^{\mathrm{obs}}(a,x,s) = \mathbb{E}^{\mathrm{obs}}\big[\, m(a,s,x,U) \mid A=a,\, X=x,\, S=s \,\big],
\]
so that the pseudo-outcome $\tilde\mu^j(a) = \EX^j\big[ m^{\mathrm{obs}}\big(a, X^j, S^j(a)\big) \big]$ averages over all latent types compatible with the subject's responses, and
not only the subject's own type $U^j$.
 We denote the resulting bias by
$b^j(a) := \tilde\mu^j(a) - \mu^j(a)$. We show that comparisons between surrogate
maps are less affected by this bias than the regret of a single map.

For simplicity, we consider surrogate maps without ties, i.e., for $a \neq a'$ the surrogate values of $a$ and $a'$ differ, and write $c^j_f(a,a')$ for the treatment that $f$ selects from $\{a,a'\}$.

\begin{lemma}[Linearity of comparisons in the labels]
For surrogate maps $f, g$, every subject $j$ and every pair
$\{a,a'\} \subseteq \mathcal{A}^j$,
\[
r^j(f;\{a,a'\}) - r^j(g;\{a,a'\}) = \mu^j\big(c^j_g(a,a')\big) - \mu^j\big(c^j_f(a,a')\big),
\]
which vanishes whenever $f$ and $g$ select the same treatment. The same identity
holds for the pseudo-regret with $\tilde\mu^j$ in place of $\mu^j$.
\end{lemma}

\begin{proof}
By (2), $r^j(f;\{a,a'\}) = \max\{\mu^j(a),\mu^j(a')\} - \mu^j(c^j_f(a,a'))$, and the
maximum does not depend on the map. The policy $\pi_f$ depends on the surrogate values only, so the same argument applies to $\tilde r^j$.
\end{proof}

Let $D^j(f,g)$ be the fraction of pairs $\{a,a'\} \subseteq \mathcal{A}^j$ on which
$f$ and $g$ select different treatments, and
$D_{\mathcal{J}}(f,g) := |\mathcal{J}|^{-1}\sum_{j\in\mathcal{J}} D^j(f,g)$.

\begin{proposition}[Sensitivity of map comparisons]\label{prop:sensitivity}
Assume that $|b^j(a) - b^j(a')| \le \Gamma$ for all $j \in \mathcal{J}$ and
$a,a' \in \mathcal{A}^j$. Then, for surrogate maps $f,g$ without ties,
\[
\Big| \big[\tilde R_{\mathcal{J}}(f) - \tilde R_{\mathcal{J}}(g)\big]
    - \big[R_{\mathcal{J}}(f) - R_{\mathcal{J}}(g)\big] \Big|
\;\le\; \Gamma \cdot D_{\mathcal{J}}(f,g).
\]
In particular, if $|\tilde R_{\mathcal{J}}(f) - \tilde R_{\mathcal{J}}(g)| >
\Gamma\, D_{\mathcal{J}}(f,g)$, the pseudo-regret orders $f$ and $g$ correctly.
\end{proposition}

\begin{proof}
By the lemma, a pair contributes to either difference only if $f$ and $g$
disagree on it, and then the two contributions differ by
$b^j(c^j_g) - b^j(c^j_f)$, which is at most $\Gamma$ in absolute value. Averaging
over pairs and subjects gives the claim.
\end{proof}

\Cref{prop:sensitivity} has multiple implications. First, if the pseudo-label bias is constant within a subject ($\Gamma = 0$), the map comparisons \emph{remain valid} even under violations of latent type recoverability. Thus, only bias that differs across a subject's own treatments corrupts the surrogate map comparisons. Further, the upper bound on the regret and pseudo-regret discrepancy scales with the disagreement $D_{\mathcal{J}}(f,g)$, which is computable from surrogate data alone, and improves on the bound $2\Gamma$ obtained by treating each map separately as in \Cref{prop:plugin-bound}. Finally, each map comparison can be assigned a breakdown value 
\[
\Gamma^\star(f,g) := \frac{|\tilde R_{\mathcal{J}}(f) - \tilde R_{\mathcal{J}}(g)|}{D_{\mathcal{J}}(f,g)},
\]
the smallest within-subject variation of the bias, on the scale of the outcome
label, that could reverse the comparison. This is in the spirit of classical
sensitivity analysis for unobserved confounding.

%% file: appendix/extension_to_x_random.tex
\providecommand{\Xf}{\Xfix}
\providecommand{\Xr}{\Xrand}
\providecommand{\xf}{\Xfix}
\providecommand{\xr}{\Xrand}
\providecommand{\Sadj}{S^{\mathrm{adj}}}
\providecommand{\indep}{\mathrel{\perp\!\!\!\perp}}

In \Cref{sec:setting} and \Cref{sec:eval}, for simplicity of presentation, we have assumed that the covariates $X^j$ of an N-of-1 subject are constant. Examples of such covariates may include  biological sex, baseline health status, socioeconomic status, education, approximate age bracket etc. In practice, some of the observed covariates can change between exposures within the same subject. Such covariates could be, e.g., calendar time, season, current age, current health, length of current employment, current income and more. 

In this section, we explore generalization of our surrogate map evaluation to a setting which includes such within-subject varying covariates. In particular, this generalization allows us to relax our N-of-1 setting to a \emph{within-subject observational study}. In practice, this means that  we can observe subjects over time (as they perform self-assigned treatments, influenced by their changing environment) and treat them as N-of-1 study subjects in our framework.   

We write $X=(\Xf,\Xr)$, where $\Xf$ (fixed covariates) are constant within a subject (e.g., baseline age, sex, baseline health status) and the \emph{context} $\Xr$ (random covariates) may vary within the subject-specific distribution. We generally allow $\Xr$ to affect the treatment, the surrogates and the long-term outcome, resulting in edges $\Xr \to A$, $\Xr \to S$ and $\Xr \to Y$. The fixed covariates, as before, are allowed to affect $A,S,Y$ as well. Throughout this section, we consider noiseless surrogates. We discuss implications for noisy surrogates at the end of \Cref{sec:regret-id-additional-asm}. 
 
\subsubsection{Generalized setting}\label{sec:setting-x-random}
The structural equations $\calC^{\pop}$ of the population observational study read 
\begin{align*}
  &\Xf\sim \P_{\Xf},\qquad U\sim \P_{U\mid\Xf},\qquad \Xr\sim \P^{\pop}_{\Xr\mid\Xf,U},\\
  &A:=\pi_0(\Xf,\Xr,\epsilon_A),\qquad S:=g_0(A,\Xf,\Xr,U),\qquad Y:=f_0(A,S,\Xf,\Xr,U,\epsilon_Y),
\end{align*}
with $\epsilon_A$ and $\epsilon_Y$ exogenous noise variables independent of each other and of $(\Xf,U,\Xr)$. 

For any N-of-1 subject $j$, the fixed covariates $\Xjfix$ and the latent type $U^j$ are constant. The structural equations $\calC^j$ then read: 
\begin{equation}\label{eq:subject-specific-scm-random}
  \Xjrand\sim \P^j_{\Xr},\qquad A^j:=\pi_0(\Xjfix,\Xjrand,\epsilon_{A}),\qquad S^j:=g_0(A^j,\Xjfix,\Xjrand,U^j).
\end{equation}
Our generalized subject-specific SCM \eqref{eq:subject-specific-scm-random} allows for context covariates $\Xjrand$ such as current age, season or current health status. The latent type $U^j$ of a subject may depend on the fixed covariates, but is, in total, fixed. We note, however, that \eqref{eq:subject-specific-scm-random} still allows a latent \emph{state} that varies with the context, $\tilde U:=\psi(\Xf,\Xr,U)$, which becomes apparent when one substitutes it into $g_0$ and $f_0$.
 
For any treatment $a\in\mathcal A^j$ and a context $\xr$, we can define context-specific potential outcomes and the context-specific outcome label 
\begin{gather*}
  S^j(a;\xr):=g_0(a,\Xjfix,\xr,U^j),\qquad
  Y^j(a;\xr):=f_0\big(a,S^j(a;\xr),\Xjfix,\xr,U^j,\epsilon_Y\big),\\
  \mu^j(a;\xr):=\EX\big[Y^j(a;\xr)\big].
\end{gather*}
In particular, the outcome labels $\mu^j(a)$ in \Cref{sec:eval} can be written as averages over all possible contexts: 
\begin{equation}\label{eq:ctx-target}
  \mu^j(a)=\EX^j\big[Y^j(a)\big]=\int\mu^j(a;\xr)\,d \P^j_{\Xr}.
\end{equation}
The main difficulty of the generalization is that we are still interested in correctly ranking the expected outcomes $\mu^j(a)$, and not the context-dependent outcomes $\mu^j(a;\xr)$. To see this, imagine an N-of-1 subject who tries two exercise routines $a$ and $a'$, one at a younger age and lower weight, and another at an older age and higher weight. If we, instead, proceed to rank $\mu^j(a;\xr)$, we might rate an inferior treatment in a \emph{favorable} context higher than a preferred treatment in a disadvantageous  context. If we recommend treatment $a$ to a subject, they might repeat it in a completely different context, losing its perceived advantage. Thus, our objective is to perform \emph{context-independent} within-subject ranking of treatments, which presents a technical difficulty, since we normally only observe one context per treatment. 

\subsubsection{Regret identifiability under additional assumptions}\label{sec:regret-id-additional-asm}

We impose \Cref{asm:support-inclusion,asm:invertibility} with $X^j=(\Xf^j,\Xr^j)$. We impose the following additional assumptions:
\begin{assumption}[Shared conditional distribution for the context covariates]\label{asm:ctx-shared}
Under $\P^{\pop}$, $\Xr\indep U\mid\Xf$. Further, write $\kappa(\cdot\mid\xf):=\P^{\pop}_{\Xr\mid\Xf=x_{\mathrm{fix}}}$ for the conditional distribution of the context covariates given the fixed covariates in the population study.
For every N-of-1 subject $j$, $\P^j_{\Xr}=\kappa(\cdot\mid \Xjfix)$.
\end{assumption}
 
\Cref{asm:ctx-shared} states that, given the subject-level fixed covariates, the context covariates reveal no additional information about the subject's latent type. As described in \Cref{sec:setting-x-random}, our setting still allows for a within-subject varying latent state which changes with $\Xr$.  Further, \Cref{asm:ctx-shared} states that the distribution of context covariates given the fixed covariates is shared across all subjects. Examples of covariates satisfying this assumption include weather ($\Xr$) given location ($\Xf$), current age ($\Xr$) given baseline age ($\Xf$), or time/season ($\Xr$) given date of enrollment in the study ($\Xf$).
 
\begin{assumption}[Positivity]\label{asm:ctx-pos}
For every N-of-1 subject $j$ and every treatment $a\in\mathcal A^j$, $\supp\kappa(\cdot\mid \Xjfix)\subseteq\supp \P^{\pop}_{\Xr\mid A=a,\Xf=\Xjfix}$.
\end{assumption}
\Cref{asm:ctx-pos} is a standard positivity assumption that requires that, in the population study, every treatment has a non-zero-probability of being performed in every context.

\begin{assumption}[Additive shift by context covariates]\label{asm:ctx-sep}
There are measurable functions $g^\circ$ and $h$ such that 
\begin{equation*}
  g_0(a,\xf,\xr,u)=g^\circ(a,\xf,u)+h(\xf,\xr).
\end{equation*}
\end{assumption}
 Thus, we require that the effect of the treatment on the surrogate vector is separable from the drift introduced by the context covariates $\Xr$. 
 \Cref{asm:ctx-sep} allows us to compute the surrogate response in a different context using the surrogate response from the observed context via $S^j(a;\xr')=S^j(a;\xr)-h(\Xjfix,\xr)+h(\Xjfix,\xr')$. Other structural assumptions on $g_0$ which allow for identification of outcomes in counterfactual contexts could be used instead of \Cref{asm:ctx-sep}, such as transport via quantile functions in \citet{athey2006identification}. 
 
Below, we present a generalization of \Cref{thm:regret-identifiability} to the setting of within-subject varying context:
 
\begin{theorem}[Identifiability of individual-level regret]\label{thm:ctx}
Let $j$ be an N-of-1 subject for which  \Cref{asm:support-inclusion,asm:invertibility,asm:ctx-shared,asm:ctx-pos,asm:ctx-sep} hold. Then, for all $a \in \calA^j$ and all $\xr \in \supp \kappa (\cdot \mid \xf^j)$, the counterfactual surrogate responses $S^{j}(a;\xr)$ are identified, and the outcome labels $\mu^j(a)$ are identified via 
  \begin{equation}\label{eq:ctx-formula}
    \mu^j(a)=\int\EX^{\pop}\big[\,Y\,\big|\,A=a,\ \Xf=\Xjfix,\ \Xr, S = S^j(a;\xr) \big] d \kappa(\xr\mid \Xjfix).
  \end{equation}
\end{theorem}

\Cref{thm:ctx} gives rise to the generalization of the surrogate map evaluation pipeline in \Cref{sec:algorithm}: first, we regress the surrogate response to obtain the decomposition $S=g^\circ(A,\Xf,U)+h(\Xf,\Xr)$. This allows us to impute the context-counterfactual surrogate $S^j(a; \xr') =  S^j(a; \xr) - h(\xf^j,\xr) + h(\xf^j,\xr')$. Second, as before, we regress the outcome on the treatment, fixed and varying covariates, and the surrogate. Finally, we average the resulting regression function over the context variable distribution of subject $j$. 
 For a constant context, \eqref{eq:ctx-formula} reduces to the pseudo-outcome \eqref{eq:pseudo-outcomes}.

\begin{proof}
We show that for every possible context $\xr$ of subject $j$, i.e., every context $\xr$ in the support of $\kappa(\cdot\mid \Xjfix)$, the context-dependent outcome mean $\mu^j(a;\xr)$ equals the population regression of $Y$ evaluated at the subject's counterfactual surrogate response $S^j(a;\xr)$, and that this surrogate response is identified. Averaging over contexts then gives the claim. Write $m(a,s,\xf,\xr,u):=\mathbb E[f_0(a,s,\xf,\xr,u,\epsilon_Y)]$, so that
\begin{equation*}
  \mu^j(a;\xr)=m\big(a,S^j(a;\xr),\Xjfix,\xr,U^j\big).
\end{equation*}
 
Let $(a,\Xjfix,\xr,s)$ lie in the support of $(A,\Xf,\Xr,S)$ under $\P^{\pop}$. On the event $\{A=a,\Xf=\Xjfix,\Xr=\xr,S=s\}$, the latent type $U$ of a population-study participant satisfies $g_0(a,\Xjfix,\xr,U)=s$, so by \Cref{asm:invertibility}, we have $U=u_s:=g_0(a,\Xjfix,\xr,\cdot)^{-1}(s)$ and $Y=f_0(a,s,\Xjfix,\xr,u_s,\epsilon_Y)$. Since $\epsilon_Y$ is exogenous, the conditional distribution of $Y$ given this event is the distribution of $f_0(a,s,\Xjfix,\xr,u_s,\epsilon_Y)$, and the mean is $m(a,s,\Xjfix,\xr,u_s)$. For $s=S^j(a;\xr)=g_0(a,\Xjfix,\xr,U^j)$, \Cref{asm:invertibility} gives $u_s=U^j$. Thus, the conditional distribution of $Y$ given the event equals the distribution of $Y^j(a;\xr)$, and its mean is $\mu^j(a;\xr)$.
 
Let $\xr^a$ be the context in which subject $j$ received treatment $a$, and let $\xr'$ be any context in the support of $\kappa(\cdot\mid \Xjfix)$. By \Cref{asm:ctx-sep},
\begin{align}\label{eq:difference-in-counterfactuals}
  S^j(a;\xr')-S^j(a;\xr^a)&=g_0\big(a,\Xjfix,\xr',U^j\big)-g_0\big(a,\Xjfix,\xr^a,U^j\big)\\&=h\big(\Xjfix,\xr'\big)-h\big(\Xjfix,\xr^a\big).
\end{align}
In the population study, $A=\pi_0(\Xf,\Xr,\epsilon_A)$ with $\epsilon_A$ exogenous, so by \Cref{asm:ctx-shared}, we have  $U\indep(A,\Xr)\mid\Xf$. In other words, among participants with treatment $a$ and covariates $\xf$, the latent types have the same distribution in every context. Thus, we have 
\begin{equation*}
  \mathbb E^{\pop}[S\mid A=a,\Xf=\xf,\Xr=\xr]=G(a,\xf)+h(\xf,\xr),
\end{equation*}
where $G(a,\xf):=\mathbb E^{\pop}[g^\circ(a,\xf,U)\mid\Xf=\xf]$ does not depend on the context, and both sides are defined for every $\xr$ in the support of $\kappa(\cdot\mid\xf)$ by \Cref{asm:ctx-pos}. The difference of the conditional means at $\xr'$ and $\xr^a$, with $\xf=\Xjfix$, is therefore the right-hand side of \eqref{eq:difference-in-counterfactuals}, so $S^j(a;\xr')$ is identified.
 
By \Cref{asm:support-inclusion}, the observed in-context surrogate response $(a,\Xjfix,\xr^a,S^j(a;\xr^a))$ lies in the support of $(A,\Xf,\Xr,S)$, so $U^j$ lies in the support of $U$ given $(A,\Xf)=(a,\Xjfix)$. This conditional distribution is the same in every context, and treatment $a$ occurs in context $\xr'$ by \Cref{asm:ctx-pos}. Hence $(a,\Xjfix,\xr',S^j(a;\xr'))$ also lies in the support of $(A,\Xf,\Xr,S)$.
 
Hence, at $\big(a,\Xjfix,\xr',S^j(a;\xr')\big)$ for every $\xr'$ in the support of $\kappa(\cdot\mid \Xjfix)$, we have 
\begin{equation}\label{eq:context-mean-is-identified}
  \mu^j(a;\xr')=\mathbb E^{\pop}\big[Y\mid A=a,\Xf=\Xjfix,\Xr=\xr',S=S^j(a;\xr')\big],
\end{equation}
where $S^j(a;\xr')$ is identified. Finally, since $\Xr$ is a pretreatment variable and by \Cref{asm:ctx-shared}, we have 
\begin{equation*}
  \mu^j(a)=\int\mu^j(a;\xr)\,d \P^j_{\Xr}(\xr)=\int\mu^j(a;\xr)\,d \kappa(\xr\mid \Xjfix),
\end{equation*}
which together with \eqref{eq:context-mean-is-identified} gives the claim.
\end{proof}
Throughout the section, we have assumed that the surrogate responses are noiseless. The results extend to surrogate noise that enters the context-free part of the surrogate mechanism, i.e., if \Cref{asm:ctx-sep} holds in the form $g_0(a,\xf,\xr,u,e) = g^\circ(a,\xf,u,e) + h(\xf,\xr)$. In this case, the adjusted surrogate response $S^j(a;\xr) - h(\Xjfix,\xr)$ is a random variable whose distribution does not depend on the context, and $h$ remains identified as in the proof of \Cref{thm:ctx}. The identification formula \eqref{eq:ctx-formula} then holds with an additional expectation over the subject's response distribution in each context, and in the linear case of \Cref{sec:regret-identifiability-linear}, the adjusted surrogate response is replaced by its mean. As in \Cref{sec:consistency-regret}, estimation requires repeated exposures to the same treatment, which may be observed in different contexts.

\subsubsection{Simplified regret identifiability in the linear case}\label{sec:regret-identifiability-linear}

In general, generalized individual-level regret computation as given by \Cref{thm:ctx} requires averaging the imputed outcome over the  distribution of context covariates $\Xr$. In this section, we show that if the outcome model is linear in the surrogate and additive in the context variables, this computation can be simplified: the individual-level regret can be instead obtained by \emph{adjusting}  the surrogate w.r.t. the context variables, and then plugging in the adjusted value into the outcome model, dropping all terms that involve the context variables. 

\begin{assumption}[Linear outcome model]\label{asm:ctx-linear}
There are measurable functions $\alpha$ and $\omega$ and a vector $\theta$ such that
\begin{equation*}
  Y = f_0(A,S,\Xf,\Xr,U,\epsilon_Y) = \alpha(A,\Xf,U) + \theta^\top S + \omega(\Xf,\Xr) + \epsilon_Y, \qquad \E[\epsilon_Y]=0.
\end{equation*}
\end{assumption}
 
The treatment and the fixed covariates may enter $\alpha$ arbitrarily, and the context may affect the outcome, both through $\omega$ and through the surrogate shift. Denote by $S^{\mathrm{adj},j}(a) = S^j(a) - h(\Xjfix,\Xr^a)$ the surrogate potential outcome of the subject $j$ from which the additive influence of the context variables $\Xr^a$ has been removed. We call $S^{\mathrm{adj},j}(a)$ the \emph{adjusted} surrogate response. We have the following corollary in the linear case:

\begin{corollary}[Regret identifiability in the linear case]\label{cor:ctx-linear}
Let the assumptions of \Cref{thm:ctx} and \Cref{asm:ctx-linear} hold. For an N-of-1 subject $j$, define
\begin{equation}\label{eq:ctx-linear-label}
  \bar\mu^j(a):=\alpha(a,\Xjfix,U^j)+\theta^\top S^{\mathrm{adj},j}(a),\qquad a\in\calA^j.
\end{equation}
Then, for all $a\in\calA^j$,
\begin{equation*}
  \mu^j(a)=\bar\mu^j(a)+c^j,\quad \text{where}\quad c^j:=\int\big[\theta^\top h(\Xjfix,\xr)+\omega(\Xjfix,\xr)\big]\,d\P^j_{\Xr}(\xr).
\end{equation*}
Further, $\bar\mu^j$ is identified up to a treatment-independent constant from a single context: for any reference context $\xr^0\in\supp\kappa(\cdot\mid\Xjfix)$,
\begin{equation}\label{eq:ctx-linear-ident}
  \E^{\pop}\big[Y \mid A=a,\ \Xf=\Xjfix,\ \Xr=\xr^0,\ S=S^{\mathrm{adj},j}(a)+h(\Xjfix,\xr^0)\big] = \bar\mu^j(a) + d^j,
\end{equation}
where $d^j:=\theta^\top h(\Xjfix,\xr^0)+\omega(\Xjfix,\xr^0)$. Since $c^j$ and $d^j$ do not depend on the treatment, and the individual-level regret $r^j(f)$ and ranking error $\ell^j(f)$ (\Cref{eq:ranking-error}) are invariant to treatment-independent shifts, both are identified by the left-hand side of \eqref{eq:ctx-linear-ident}, without averaging over contexts. 
\end{corollary}

\begin{proof}
Fix $a\in\calA^j$ and write $s^{\mathrm{adj}}:=S^{\mathrm{adj},j}(a)$. By consistency, $S^j(a)=S^j(a;\Xr^a)$, so \Cref{asm:ctx-sep} gives $s^{\mathrm{adj}}=g^\circ(a,\Xjfix,U^j)$ and $S^j(a;\xr)=s^{\mathrm{adj}}+h(\Xjfix,\xr)$ for every context $\xr$. By \Cref{asm:ctx-linear},
\begin{equation*}
  Y^j(a;\xr)=\alpha(a,\Xjfix,U^j)+\theta^\top s^{\mathrm{adj}}+\theta^\top h(\Xjfix,\xr)+\omega(\Xjfix,\xr)+\epsilon_Y,
\end{equation*}
so $\mu^j(a;\xr)=\bar\mu^j(a)+\theta^\top h(\Xjfix,\xr)+\omega(\Xjfix,\xr)$, and integrating over $\P^j_{\Xr}$ gives $\mu^j(a)=\bar\mu^j(a)+c^j$.

For \eqref{eq:ctx-linear-ident}, let $s^0:=s^{\mathrm{adj}}+h(\Xjfix,\xr^0)=S^j(a;\xr^0)$. As shown in the proof of \Cref{thm:ctx}, $(a,\Xjfix,\xr^0,s^0)$ lies in the support of $(A,\Xf,\Xr,S)$ under $\P^{\pop}$, and on the event $\{A=a,\Xf=\Xjfix,\Xr=\xr^0,S=s^0\}$ the latent type of a population participant equals $U^j$ by \Cref{asm:invertibility}. Since $\epsilon_Y$ is exogenous with mean zero, \Cref{asm:ctx-linear} gives
\begin{equation*}
  \E^{\pop}\big[Y\mid A=a,\Xf=\Xjfix,\Xr=\xr^0,S=s^0\big]=\alpha(a,\Xjfix,U^j)+\theta^\top s^0+\omega(\Xjfix,\xr^0)=\bar\mu^j(a)+d^j.
\end{equation*}
By the same argument, $h$ is identified up to an additive function of $\xf$. Finally, $c^j$ and $d^j$ do not depend on $a$, and $r^j(f)$ and $\ell^j(f)$ are invariant under within-subject constant shifts of the outcome means, which proves the claim.
\end{proof}

 We note that in the linear setting, a similar simplification applies to the policy $\pi_f$ induced by a surrogate map $f$. If a surrogate map $f$ is applied to the adjusted surrogate, i.e., it assigns $(s,\xf,\xr)\mapsto f(s-h(\xf,\xr),\xf)$, the surrogate value $\mathbb E^j[f(S^j(a),X^j)]$ equals $f(S^{\mathrm{adj},j}(a),\Xjfix)$ and the averaging over $\Xr$ can be skipped.  In the special case that $f$ is linear in $s$, i.e., $f(s,x)=\gamma^\top s+\phi(x)$, the surrogate value $\mathbb E^j[f(S^j(a),X^j)]$ equals $\gamma^\top S^{\mathrm{adj},j}(a)$ plus a treatment-independent term. Here, $f$ induces the same policy as $\gamma^\top S^{\mathrm{adj},j}(a)$, and again no averaging is needed.  
 
Finally, we note that since $\theta^\top s+\omega(\xf,\xr)=\theta^\top\{s-h(\xf,\xr)\}+\tilde\omega(\xf,\xr)$, \Cref{asm:ctx-linear} also holds with $S$ replaced by $\Sadj$. The outcome model can therefore be equivalently fitted on the adjusted surrogate values directly.

\subsubsection{Application to the case study in \Cref{sec:ahms} and the Cox model}
\label{app:ctx-cox}
 
In our real-world case study in \Cref{sec:ahms}, we consider a time-to-event outcome and model it by a Cox model. We measure the outcome labels on the negative log-hazard scale (\Cref{sec:ahms}). We note that although we have formulated \Cref{sec:regret-identifiability-linear} in the case of a partially linear outcome structural equation, the same result applies to any functional of the distribution of $Y$ which is linear in $S$, since \Cref{thm:ctx} shows equality of the full distribution. In particular, we assume partially linear structure of the following transformation of $Y$, where $\Lambda_0$ is a cumulative baseline hazard:
\begin{equation*}
  \log\Lambda_0(Y):=-\eta+\epsilon_Y,\qquad \eta:=\theta^\top S+\rho(A,\Xf,U)+\omega(\Xf,\Xr).
\end{equation*}
Equivalently, given its parents, the time-to-event outcome $Y$ has hazard $\lambda_0(t)\exp\{\eta\}$ linear in $S$. By \Cref{asm:invertibility,asm:ctx-sep}, the map $g^\circ(a,\xf,\cdot)$ is invertible, so that the latent type is a function $u=\varphi^\circ\big(a,\xf,s-h(\xf,\xr)\big)$ of the treatment, the fixed covariates and the adjusted surrogate. Writing $\eta_1(a,\xf,s') := \theta^\top s' + \rho\big(a,\xf,\varphi^\circ(a,\xf,s')\big)$, the conditional hazard of $Y$ given $(A,\Xf,\Xr,S)=(a,\xf,\xr,s)$ in the population study is $\lambda_0(t)\exp\{\eta^{\pop}(a,\xf,\xr,s)\}$ with
\begin{equation*}
  \eta^{\pop}(a,\xf,\xr,s) := \eta_1\big(a,\xf,s-h(\xf,\xr)\big)+\theta^\top h(\xf,\xr)+\omega(\xf,\xr),
\end{equation*}
which is a Cox model in the observed surrogate and the context covariates. It is identified from right-censored outcomes if censoring is independent of $Y$ given $A$, $\Xf$, $\Xr$ and $S$. We define the target as the negative log relative hazard averaged over contexts,
\begin{equation*}
  \mu^j(a):=-\int\big[\theta^\top S^j(a;\xr)+\rho(a,\Xjfix,U^j)+\omega(\Xjfix,\xr)\big]\,d \P^j_{\Xr}(\xr).
\end{equation*}
An analogous computation to the proof of \Cref{cor:ctx-linear} gives $\mu^j(a)=-\eta_1\big(a,\Xjfix,S^{\mathrm{adj},j}(a)\big)-c^j$, and, for any reference context $\xr^0 \in \supp \kappa(\cdot \mid \Xjfix)$,
\begin{equation*}
  \eta^{\pop}\big(a,\Xjfix,\xr^0,\,S^{\mathrm{adj},j}(a)+h(\Xjfix,\xr^0)\big) = \eta_1\big(a,\Xjfix,S^{\mathrm{adj},j}(a)\big) + d^j,
\end{equation*}
where $c^j$ and $d^j$ do not depend on the treatment. Hence the individual-level regret on the negative log-hazard scale is identified by evaluating the population log-hazard at the adjusted surrogate response in a fixed reference context, i.e., by the pseudo-outcome $-\eta_1(a,\Xjfix,S^{\mathrm{adj},j}(a))$, without averaging over the context variables.

In the case study \Cref{sec:ahms}, we consider context variables season (encoded as $\sin (2 \pi \text{month}/12)$), calendar (absolute time in months) and tenure (time in months since $j$ enrolled in the study). We outline our practical adjustment pipeline for the linear survival setting below:
\begin{enumerate}
  \item[(1)] Regress $S$ on $A$, $\Xf$ and $\Xr$, and set $\Sadj:=S-\hat B \Xr$. 
  \item[(2)] Fit a Cox model with linear predictor $\beta_A+\beta_S^\top S+\beta_{f}^\top\Xf + \beta_{\mathrm{r}}^\top \Xr$ on the observed surrogate $S$.
  \item[(3)] Impute pseudo-outcomes $-(\hat\beta_{A^j_i}+\hat\beta_S^\top S^{\mathrm{adj},j}_i)$, i.e., evaluate the fitted linear predictor at the adjusted surrogate and ignore the terms that do not involve the treatment.
\end{enumerate}
By \Cref{cor:ctx-linear}, the resulting pseudo-regret is therefore the individual-level regret on the negative log-hazard scale. All surrogate maps, including the single biomarkers, are evaluated on $\Sadj$.

%% file: appendix/synthetic_details.tex
Below, we present additional details for the synthetic experiments in \Cref{sec:syn_exp}, including the data-generating process and supplementary ablation studies.

\subsubsection{Data-generating process}
\label{sec:synthetic-dgp}

We generate synthetic data for learning and evaluating surrogate maps from the
following subject-level structural causal model on treatments $A$, covariates $X$, latent type
$U$, surrogates $S$ and outcome $Y$:
\begin{equation}
\label{eq:synth-dgp}
\begin{aligned}
U^j      &= \mu_0 + \Lambda X^j + \sigma_U\, \xi^j,
          & \xi^j &\sim \calN(0, I_d),\\
A^j_i    &\sim \mathrm{Cat}\bigl(\mathrm{softmax}_a\, \tau\, w_a^\top X^j\bigr),\\
S^j_i    &= M_{A^j_i}\bigl(U^j + \sigma_S\, \eps^j_i\bigr) + B X^j,
          & \eps^j_i &\sim \calN(0, I_d),\\
\eta^j_i &= \underbrace{(\theta + \Theta X^j)^\top S^j_i}_{\text{via surrogate}}
          + \underbrace{\gamma^\top U^j}_{\text{additive confounding}}
          + \underbrace{\kappa\, (S^j_i)^\top \Omega\, U^j}_{\text{interactive confounding}}
          + \lambda^\top X^j,\\
Y^j_i    &\sim \mathrm{Bernoulli}\bigl(\Phi(\eta^j_i / \sigma_Y)\bigr),
\end{aligned}
\end{equation}
where $\Phi$ denotes the standard normal CDF. The latent type $U^j$ is drawn once per subject; $\eps^j_i$ however is redrawn at each measurement. Treatment assignment depends on the covariates $X^j$.
 We set $d = \dim U = \dim S = 6$ and $m = 4$ for covariates (modelled as age, sex, region, education). For each categorical treatment $a$, an $a$-specific surrogate response function is sampled via 
\begin{equation*}
  M_a = \exp(\rho\, \Delta_a), \qquad
  \Delta_a = \tfrac{1}{2}(G_a - G_a^\top)\big/\|\tfrac{1}{2}(G_a - G_a^\top)\|_F,
  \qquad G_a \sim \calN(0, I_{d\times d}),
\end{equation*}
so that every $M_a$ is orthogonal. $\rho$ is the rotation magnitude and controls how close all $M_a$ remain to identity. If $\rho$ is very small, surrogate responses to all treatments are relatively similar. Large $\rho$ allows for arbitrary directions of surrogate responses. We produce disjoint treatment sets $\calA^{\mathrm{tr}}$ ($8$ treatments) and $\calA^{\mathrm{eval}}$ ($6$ treatments), so that during evaluation subjects are exposed to treatments never seen during training. The remaining structural parameters are
drawn once and shared by every subject and every run: $\mu_0 = \mu\, u$ and
$\theta = \alpha\, u'$ with $u, u'$ uniform on the unit sphere of $\R^d$;
$\gamma = \gamma_0\, u''$ as well; $\Lambda, B \in \R^{d \times m}$ and
$\lambda \in \R^m$ with i.i.d.\ $\calN(0, \cdot^2/m)$ entries;
$\Theta \in \R^{d\times m}$ with i.i.d.\ $\calN(0, 1/(dm))$ entries;
$\Omega \in \R^{d \times d}$ with i.i.d.\ $\calN(0, 1/d^2)$ entries; and propensity
weights $w_a \in \R^m$ with i.i.d.\ $\calN(0, 1/m)$ entries. Unless specified otherwise, we use the following default values:

\begin{center}
\begin{tabular}{llll}
$d = 6$ & $\rho = 1$ & $\sigma_U = 1$ & $\sigma_Y = 1$ \\
$\| \mu_0 \| = 0.2$ & $\alpha = \|\theta\| = 1$ & $\gamma_0 = \|\gamma\| = 1$ & $\tau = 1$ \\
$\|\Lambda\| \text{-scale} = 0$ & $B\text{-scale} = 0.4$ &
$\Theta\text{-scale} = 0.2$ & $\lambda\text{-scale} = 0.3$ \\
$\sigma_S = 0$ & $\kappa = 0$ & & \\
\end{tabular}
\end{center}

In particular, at default values of parameters, \eqref{eq:synth-dgp} satisfies \Cref{asm:invertibility}. We comment on three coefficients of \eqref{eq:synth-dgp}: $\|\gamma\|$ is the strength of additive confounding; $\kappa$ controls the strength of interactive confounding, i.e. the magnitude of the $S \times U$ interaction. Increasing $\kappa$ from zero thus violates \Cref{asm:additive} and makes the causal surrogate map an imperfect individual-level surrogate. Further, $\sigma_S \neq 0$ violates the stability and invertibility of the latent type in \Cref{asm:invertibility}, biasing the pseudo-regret away from the true regret. 

For the DGP \eqref{eq:synth-dgp} all conditional expectations are available in
closed form. We can therefore report both finite-sample and
population-level pseudo-regret.

\subsubsection{Evaluation setup}\label{sec:synthetic-sampling}
For each subject $j$, we draw covariates $X^j \in \R^4$ to mimic real subject-level covariates: age in decade bins from approximate ACS 2022
marginals over $18$-$80$, sex ($\mathrm{Ber}(0.5)$), region ($\mathrm{Ber}(0.5)$), and educational
attainment (six levels with approximate ACS 2022 probabilities
$(0.02, 0.05, 0.28, 0.37, 0.20, 0.08)$). Covariates are standardized before entering \eqref{eq:synth-dgp}.

For learning and evaluating surrogate maps, we sample three datasets with treatments in either $\calA^{\tr}$ or $\calA^{\evall}$:
\begin{center}
\begin{tabular}{llccl}
\toprule
dataset & role & subjects & samples/subj. & treatments \\
\midrule
$D^{\tr}$ & learn the surrogate maps & $n_{\tr} = 20\,000$ & $1$, with $Y$ & $\calA^{\tr}$ \\
$D^{\pop}$ & learn pseudo-label & $n_{\evall} = 10\,000$ & $1$, with $Y$ & $\calA^{\evall}$ \\
$\{D^j\}_{j \in \calJ^{\evall}}$ & the N-of-1 subjects scored & $N_{\evall} = 5\,000$ & $2$--$3$, w.o. $Y$ & $\calA^{\evall}$ \\
\bottomrule
\end{tabular}
\end{center}
For N-of-1 subjects, we draw treatments without replacement. Sample sizes in the table represent default sample sizes that we use unless we conduct a sample size experiment. Each reported quantity is a mean over independent resamples of the three datasets with the structural parameters of \eqref{eq:synth-dgp} held fixed. We average over $5$ runs by default. Bands and error bars are $95\%$ CIs across runs. 

We consider the following pseudo-outcome models: a pooled probit with treatment-specific coefficients for $S$, $X$ and pooled coefficients for $X \otimes S$, which is correctly specified for additive confounding, i.e., when $\kappa = 0$ in \eqref{eq:synth-dgp}; a quadratic probit model, which additionally has treatment-specific coefficients for $X \otimes S$ and the quadratic term $S \otimes S$, which is correctly specified even when $\kappa \neq 0$, and finally, a gradient boosting model.

Every figure reports one of the following, in each case averaged over the N-of-1
subjects $\calJ^{\evall}$ and then over runs:
\begin{itemize}
    \item  the mean absolute error (MAE) of regret
estimation $\tfrac{1}{|\calJ^{\evall}|}\sum_j \bigl|r^j(f) - \hat r^j(f)\bigr|$,
which compares the true individual-level regret \eqref{eq:individual-regret} against the empirical pseudo-regret returned by \Cref{alg:evaluation-pipeline}; 
\item When our object of interest is correctness of the ranking of \emph{surrogate maps} by the pseudo-regret, we compare the true ordering of a family of candidate maps $f_1, \dots, f_K$ by $R_{\calJ^{\evall}}(f_k)$ against the estimated ordering by
$\hat R(f_k)$ via 
\begin{itemize}
\item  the \emph{map selection regret}
  $R_{\calJ^{\evall}}\bigl(f_{\hat k}\bigr) - \min_k R_{\calJ^{\evall}}(f_k)$
  with $\hat k = \argmin_k \hat R(f_k)$, i.e. the cost of selecting the best surrogate map via pseudo-regret instead of the true regret;
\item $\P(\text{full map ranking correct})$, the probability over runs that
no pair of maps is misranked by the pseudo-regret;
\item $\P(\text{best map selected})$, the probability over runs that
  $\argmin_k \hat R(f_k)$ selects the truly best surrogate map.
\end{itemize}
\end{itemize}

\subsubsection{Additional finite-sample experiments}
\label{sec:synthetic-finite-sample}

\begin{figure}[t]
  \centering
  \begin{subfigure}[b]{0.49\linewidth}
    \centering
    \includegraphics[width=\linewidth]{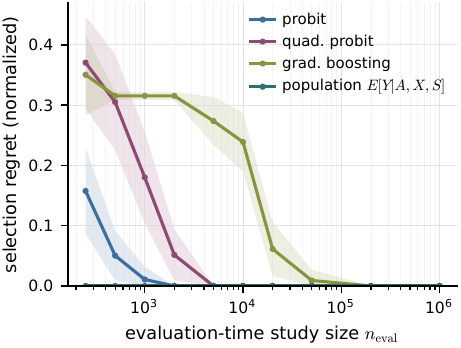}
    \caption{Regret of surrogate map selection}
    \label{fig:rank-selection}
  \end{subfigure}
  \hfill
  \begin{subfigure}[b]{0.49\linewidth}
    \centering
    \includegraphics[width=\linewidth]{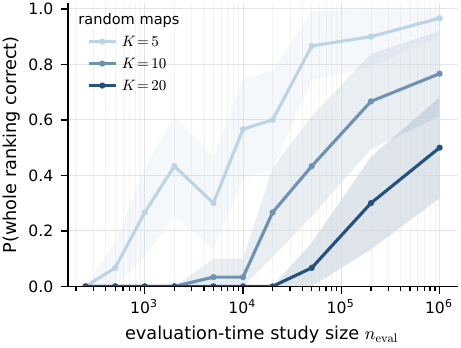}
    \caption{Probability of correct surrogate map ranking}
    \label{fig:rank-exact}
  \end{subfigure}
  \caption{\textbf{Ranking a family of candidate surrogate maps.}
  \textbf{(a)} Map selection regret, normalized by the spread of the candidate surrogate maps' true
  regrets, as a function of the evaluation-study size $n_{\evall}$ for
  $K = 20$ candidate maps. \textbf{(b)} Probability that the estimated pseudo-regret correctly orders the whole collection of $K$ surrogate maps, for $K = 5, 10, 20$ 
  (pooled probit). Bands are $95\%$ CIs over $30$ runs.}
  \label{fig:ranking}
\end{figure}
In \Cref{sec:syn_exp}, we empirically validate how accurately the pseudo-regret recovers the true individual-level regret of a \emph{fixed} surrogate map as a function of the size $n_{\evall}$ of the observational study. In practice, we might be more concerned with the question: does choosing the surrogate map with the lowest pseudo-regret actually result in the best surrogate map? In other words, does pseudo-regret allow us to rank surrogate maps correctly? In \Cref{fig:synth-maps}, we observe that although pseudo-regret itself might be biased as $n_{\evall}$ grows, e.g., when the outcome model is misspecified, the three surrogate maps are almost always ranked  correctly. In this section, we aim to study this phenomenon more concretely.

We draw a family of $K$ candidate maps uniformly with unit norm in the
$(S, X, X \otimes S)$ coefficients. 
\Cref{fig:rank-selection} reports the map selection regret for $K=20$, normalized by the maximum and minimum regret of the maps. All three outcome models eventually identify the best surrogate map, and do so faster than they reasonably approximate regret: for instance, pooled probit selects the best map without error starting at $n_{\evall} = 2000$. In contrast, its MAE of regret estimation is
still roughly $2.5\%$ of the available regret. In \Cref{fig:rank-exact}, we show the probability of correctly ranking the full collection of surrogate maps as a function of the sample size $n_{\evall}$ and the number $K$ of candidate surrogate maps. We observe that this is a substantially harder problem. In particular, we conclude that selecting the best surrogate maps out of a collection of surrogate maps requires a smaller evaluation dataset than correctly ranking the full candidate collection.

\subsubsection{Learning surrogate maps}\label{sec:synth-exp-learning}
In \Cref{sec:syn_exp}, we evaluate fixed surrogate maps. In particular, we take analytical expressions of the surrogate index $\EX[Y \mid S=s,X=x]$ and the causal surrogate map $\EX[Y \mid \doo(S=s), X=x]$ (cf. also \Cref{sec:learning-surrogate-maps}) to isolate effects of empirical evaluation. In this section, we study aspects of finite-sample behavior of learning these maps. Below, we outline learning details for each map:
\paragraph{Surrogate index.} We fit pooled probit of $Y$ with features $(S,\, X,\, X \otimes S)$ with a ridge penalty to estimate $\fSI(s,x) = \P^{\tr}(Y = 1 \mid S=s, X=x)$
directly.

\paragraph{Control function \citep{newey1999nonparametric}.} Note that \eqref{eq:synth-dgp} satisfies \Cref{asm:no-direct-effect}, and thus the treatments are valid instruments for $S$. We estimate $\fC$ by two-stage residual inclusion. In the first stage we regress $S$ on $A, A \otimes X$, and compute the residual $v = S - \widehat{\E}[S \mid A, X]$. In the second stage, we perform 
a probit regression of $Y$ on $(S,\, X,\, X \otimes S,\, A \otimes v)$, and take the coefficients of the first three blocks as the control function surrogate map. 

\paragraph{Two-stage least squares with a linear probability model.} We fit a linear-probability two-stage least squares estimator with
endogenous variables $(S,\, X \otimes S)$ and instruments $(A, A \otimes X)$. We note that this map is misspecified by construction, and cannot correctly estimate the causal surrogate map in the setting of \eqref{eq:synth-dgp}. 

\begin{figure}[t]
  \centering
  \includegraphics[width=0.5\linewidth]{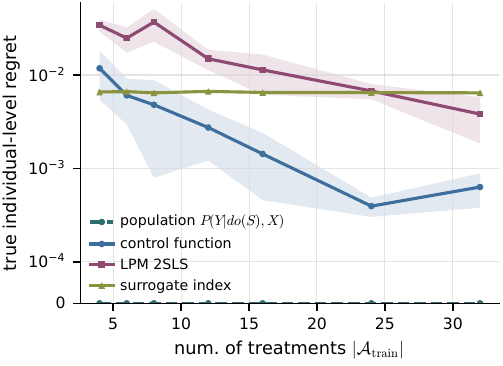}
  \caption{\textbf{Learning surrogate maps at an increasing number of training-time treatments.} True
  individual-level regret of each learned map against the number of training
  treatments $|\calA^{\tr}|$, with $20'000$ samples per treatment. The population causal map has zero regret (cf. \Cref{thm:causal}). Bands are $95\%$ CIs over $5$ runs.}
  \label{fig:learning}
\end{figure}

In \Cref{fig:learning}, we plot the true individual-level regret of the three maps as we increase the number of treatments available at training time.  

\subsubsection{Ablation: violation of invertibility}
\label{sec:synthetic-invertibility}

\begin{figure}[t]
  \centering
  \includegraphics[width=0.9\linewidth]{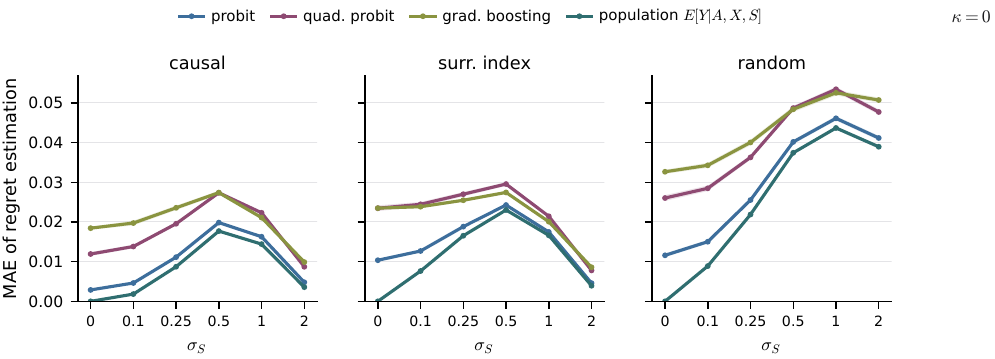}\\[2pt]
  \includegraphics[width=0.9\linewidth]{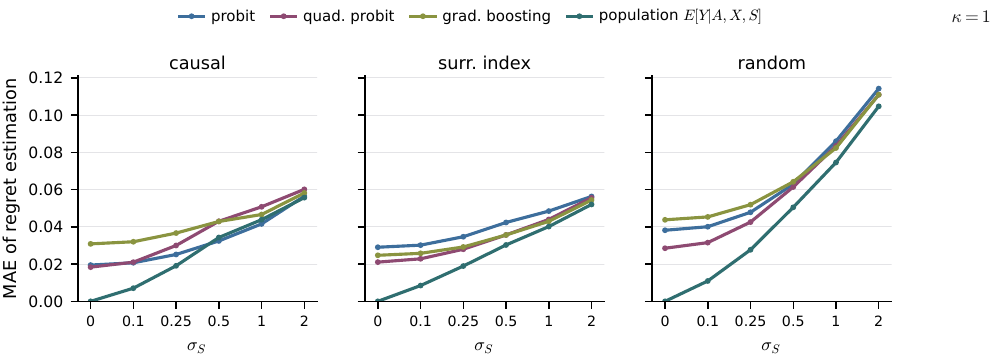}
  \caption{\textbf{Error of regret estimation under violation of
  \Cref{asm:invertibility}.} We increase $\sigma_S$ in \eqref{eq:synth-dgp} from
  $0$ to $2$, so that a progressively noisier copy of the latent type drives the
  surrogate. Top: additive confounding ($\kappa = 0$). Bottom: non-zero
  surrogate--type interaction ($\kappa = 1$). The population pseudo-label (teal)
  is the estimand's own error, free of any finite-sample component;
  $n_{\evall} = 10\,000$, $30$ runs.}
  \label{fig:synth-invertibility}
\end{figure}

We study violations of \Cref{asm:invertibility} by injecting within-subject random noise into the latent type via $S^j_i = M_{A^j_i}\bigl(U^j + \sigma_S
\eps^j_i\bigr) + B X^j$, where the noise $\eps^j_i \sim \calN(0, I_d)$ is drawn separately for each within-subject measurement. We  increase $\sigma_S$ from $0$. At $\sigma_S = 0$ the type is
recovered exactly; for non-zero $\sigma_S$, we can only recover a noisy version $U^j + \sigma_S \eps^j_i$. Invertibility therefore fails as soon as $\eps_S$ has non-zero variance. In \Cref{fig:synth-invertibility}, we show how the error of the population-level pseudo-regret increases with the noise level. 
In the top panel ($\kappa = 0$, additive confounding) the relationship is non-monotonic, as there are two opposite effects of the injected noise: $\eps_S$
harms recovery of the latent type, biasing the pseudo-outcome, but it also adds exogenous treatment-invariant signal to $S$, which debiases the pseudo-outcome across treatments. In the bottom panel ($\kappa = 1$), the latent type influences how the
surrogate affects the outcome, and the relationship is monotone: as invertibility breaks, the error of regret
estimation grows. Additionally, in the top panel, the pooled probit  regression is correctly specified and attains the lowest MAE ($0.010$ at $\sigma_S = 0$). However, in the bottom panel, the quadratic model is  correctly specified and has the lowest MAE ($0.021$).

%% file: appendix/ahms_details.tex
\providecommand{\tbd}{\textcolor{red}{XX}}
\subsubsection{Study and cohort}\label{app:ahms-cohort}

\paragraph{The Apple Heart and Movement Study.}
We use data collected under informed consent from participants in the Apple Heart and Movement Study (AHMS) \citep{macrae2021apple, truslow2024understanding}, 
a large-scale longitudinal cohort study sponsored by Apple Inc. in partnership with the American Heart Association and Brigham and Women's Hospital.
AHMS enrolls U.S. residents aged 18 or older who use an Apple Watch paired with an iPhone. Participants enroll and provide informed consent through the Apple Research app \citep{truslow2024understanding}, control which data types they share, and may withdraw at any time. At the time of our analysis, the study included over 278{,}000 participants with up to five years of longitudinal data.
 
The data comprise wearable-derived metrics from the Apple Watch and iPhone, including heart rate, heart-rate variability, VO$_2$max, step count, workouts and walking metrics, together with photoplethysmography (PPG) and electrocardiogram (ECG) signals; demographics and medical history from onboarding surveys; and longitudinal outcome information from periodic health surveys and, where available, linked clinical health records.
 
\paragraph{Cohort filtering.}
Starting from all AHMS participants, we apply the following criteria: 
(i) age between 18 and 85 years at enrollment; (ii) BMI between 15 and 50~kg/m$^2$; (iii) non-null records of all fixed covariates $\Xf$; (iv) no prevalent cardiovascular disease or diabetes at enrollment; (v) at least one valid change window. A valid change window (cf. \Cref{fig:ahms-temporal}) consists of a baseline period ($3$ months), a change period (varied in our experiments) and a followup period ($3$ months), such that 
(a) at least one of the activity metrics (cf. \Cref{app:ahms-windows}) has measurements in both the baseline and the followup period, and
(b) every surrogate metric (cf. \Cref{app:ahms-windows}) has measurements in both the baseline and the follow-up period. Participants with at least two disjoint valid change windows whose treatment labels differ are eligible as \emph{N-of-1 participants} in our evaluation, cf. \Cref{app:ahms-eval}. We discard all participants whose first cardiometabolic event occurs before or during either of the change windows.

  \begin{table}[h]
  \centering
  \small
  \caption{\textbf{Baseline characteristics} of the eligible cohort and of the eligible $N$-of-1 participants, measured at enrollment. %
  Mean (SD) for continuous variables, \% for categorical variables.}
  \label{tab:ahms-baseline}
  \begin{tabular}{lrr}
  \toprule
   & Eligible cohort & N-of-1 \\
   & ($n=31065$) & ($n=14637$) \\
  \midrule
  \multicolumn{3}{l}{\emph{Demographics}} \\
  Age, years & 42.8 (13.4) & 43.9 (13.3) \\
  Female, \% & 33.8 & 30.5 \\
  BMI, kg/m$^2$ & 27.6 (5.4) & 27.5 (5.2) \\
  Race/ethnicity, \% & & \\
  \quad White & 78.7 & 79.9 \\
  \quad Black & 3.1 & 3.0 \\
  \quad Asian & 4.6 & 4.5 \\
  \quad Hispanic & 5.6 & 5.1 \\
  \quad Other & 8.0 & 7.5 \\
  Socioeconomic index, \% & & \\
  \quad Low & 53.9 & 57.0 \\
  \quad Medium & 21.8 & 21.0 \\
  \quad High & 24.2 & 21.9 \\
  \quad Unknown & 0.1 & 0.1 \\
  \multicolumn{3}{l}{\emph{Medical history}} \\
  Hypertension, \% & 19.6 & 20.1 \\
  Hypercholesterolaemia, \% & 24.9 & 26.1 \\
  Smoking (current / former / never), \% & 4.3 / 24.8 / 71.0 & 3.8 / 25.2 / 71.0 \\
  \multicolumn{3}{l}{\emph{Baseline activity}} \\
  Daily step count & 7301.3 (2960.5) & 7426.1 (2982.3) \\
  Active energy burned, kcal/day & 606.4 (226.3) & 625.3 (227.9) \\
  Exercise time, min/day & 37.3 (26.3) & 38.2 (26.5) \\
  Stand time, min/day & 118.6 (43.8) & 120.0 (43.2) \\
  Walking/running distance, km/day & 5.6 (2.4) & 5.7 (2.4) \\
  Flights climbed, per day & 8.5 (7.6) & 8.9 (8.1) \\
  \multicolumn{3}{l}{\emph{Baseline wearable biomarkers}} \\
  Resting heart rate, bpm & 62.4 (8.2) & 61.8 (8.1) \\
  VO$_2$max, mL/kg/min & 33.6 (7.7) & 34.1 (7.6) \\
  HRV (SDNN), ms & 42.2 (15.1) & 41.9 (14.7) \\
  Six-minute-walk distance, m & 481.7 (33.8) & 483.6 (32.0) \\
  Walking heart rate, bpm & 98.9 (11.1) & 98.2 (10.9) \\
  Walking speed, m/s & 1.2 (0.1) & 1.2 (0.1) \\
  \bottomrule
  \end{tabular}
  \end{table}

\subsubsection{Change windows, treatments, surrogates and outcome}\label{app:ahms-windows}

\paragraph{Change windows.}
For the change window computation, we index time in months since a participant's enrollment. As introduced above and illustrated in \Cref{fig:ahms-temporal}, a  change window starting at month $m$ consists of a three-month baseline period $\mathcal{B} = [m, m+3)$, a change period $\mathcal{C} = [m+3, m+3+L)$ of $L$ months, and a three-month follow-up period $\mathcal{F} = [m+3+L, m+6+L)$.
Unless stated otherwise, we use $L = 9$, i.e., change windows of 15 months total duration, as depicted in \Cref{fig:ahms-temporal}. 
In \Cref{fig:ahms-regret}, we vary $L \in \{0, 3, 9, 12\}$. 
For a metric $Z$ and a period $\mathcal{P}$, we write $\bar Z_{\mathcal{P}}$ for the average of the daily values of $Z$ over the days in $\mathcal{P}$ with available measurements. We note that in a valid change window, daily recordings might be missing in the whole change period. We only require presence of recordings in the baseline and followup windows. For participants with long recordings, we select as many disjoint windows as possible by greedy search starting at enrollment month. 

\paragraph{Fixed covariates.} As fixed covariates for each subject, we include age, biological sex, BMI, race/ethnicity (binned), socioeconomic index, medical history, smoking status as well as the baselines of all activity and surrogate metrics.
 
\paragraph{Treatments.}
We consider the six activity metrics: step count, active energy burned, exercise time, stand time, walking/running distance and flights climbed. These are the daily activity summaries recorded by the wearable device. They
describe behavior that a participant can change, which makes them natural
treatment labels, and were fixed prior to the analysis. 
For a change window and every activity metric $Z$ that is valid in it, we compute the within-window change $\Delta Z := \bar Z_{\mathcal{F}} - \bar Z_{\mathcal{B}}$ and discretize it using the lower and upper quartiles $q^Z_{0.25}$ and $q^Z_{0.75}$ of $\Delta Z$ across all valid windows of the full eligible cohort. We set $a=1$ if $\Delta Z \ge q^Z_{0.75} $, $a=-1$ if $\Delta Z \le q^Z_{0.25}$ and $a= 0$ otherwise (corresponding to no meaningful change over time). Since we consider six activity metrics, this results in up to $18$ distinct labels. This way, most change windows could receive more than one treatment label. In each fold of the experiment (see below) we randomly assign each window one of the valid treatment labels.
\Cref{tab:ahms-treatments} reports the values of the quartile thresholds.
 
  \begin{table}[h]
  \centering
  \small
  \caption{\textbf{Treatments.} Activity metrics and the quartile thresholds of their within-window change.}
  \label{tab:ahms-treatments}
  \begin{tabular}{llrr}
  \toprule
   & & \multicolumn{2}{c}{Thresholds} \\
  \cmidrule(lr){3-4}
  Activity metric & Unit & $q_{0.25}$ & $q_{0.75}$ \\
  \midrule
  Step count & steps/day & $-1178.9$ & $770.4$ \\
  Active energy burned & kcal/day & $-98.1$ & $46.7$ \\
  Exercise time & min/day & $-7.5$ & $8.6$ \\
  Stand time & min/day & $-17.7$ & $13.8$ \\
  Walking/running distance & km/day & $-0.99$ & $0.55$ \\
  Flights climbed & flights/day & $-1.58$ & $1.24$ \\
  \bottomrule
  \end{tabular}
  \end{table}

\paragraph{N-of-1 subjects.}
For a participant $j$ with multiple change windows, the treatment set $\mathcal{A}^j$ consists of the labels assigned to their valid windows.
We only consider windows whose assigned labels differ, including pairs of labels defined through different activity metrics (e.g., \emph{steps$+1$} vs.\ \emph{exercise time $+1$}); pairs of windows with identical labels are discarded.
The individual-level pseudo-regret of $j$ is the average over these pairs, as in \eqref{eq:individual-regret}. Since treatment labels are drawn per fold, the set of treatment pairs of a participant can vary across folds.
 
\paragraph{Surrogates.}
The surrogate space consists of the within-window changes $\bar S_{\mathcal{F}} - \bar S_{\mathcal{B}}$ of the six common wearable biomarkers (resting heart rate/RHR, heart rate variability/HRV, VO2max, Six-minute-walk distance, walking heart rate, walking speed) \citep{macrae2021apple}. These are the biomarkers routinely derived by the device. The set was fixed
prior to the analysis, without any selection based on the outcome. We additionally extend the surrogate space by within-window changes in embeddings of a PPG foundation model (below). We adjust the surrogate variables for 3 within-subject varying covariates (current month, $\sin(2 \pi \cdot \text{month}/12)$, months since enrollment) as described in \Cref{app:ctx-cox}. This allows adjustment for seasonal and aging effects. The adjusted surrogates are used to impute the pseudo-outcomes and as input of the surrogate maps, whereas the pseudo-outcome model itself is fitted on the unadjusted surrogates. Further, we equalize the scale of the surrogates by z-scoring the change vectors using the cohort-wide mean and standard deviation of the unadjusted changes, applied to both the unadjusted and the adjusted surrogates. Whenever we use wearable markers on their own as a surrogate map, we optionally flip their sign (for RHR and walking heart rate), such that a higher surrogate value always corresponds to a presumed physiological improvement. 

\emph{PPG embeddings.} We use the embeddings of the PPG foundation model of \citet{large-scale-training2024}, 
which maps PPG segments to a $256$-dimensional embedding vector. For each period, we average the embeddings of all PPG segments recorded in it and take the difference between the follow-up and baseline averages. Additionally, we perform dimensionality reduction of the PPG change vectors via PCA and reduce dimensionality from $256$ to $20$. The PCA is unsupervised and does not use the outcome.
 
\paragraph{Outcome.}
As the long-term outcome, we consider time to the first onset of a \emph{cardiometabolic event}, defined as the earliest new diagnosis of any of the following: coronary artery disease, myocardial infarction, coronary revascularization, heart failure, stroke or transient ischemic attack, peripheral artery disease, Type-2 diabetes. Events are based on participants' responses to the periodic study surveys, supplemented by clinical health records (CHR) where available. Time is measured from the beginning of the change window. We use a composite outcome since first diagnoses are relatively rare in our dataset. We choose the outlined conditions since healthy lifestyle and physical activity is consistently associated with lower incidence of cardiometabolic disease \citep{Kyu2016,Pandey2015,Paluch2023,Master2022}. This makes the considered outcome a natural target for activity-based interventions. 
A participant is classified as having an event if any component occurs after the end of the change window, with the event time taken as the earliest component date; participants without an event are censored at their last date of active follow-up. We note that the Cox pseudo-outcome model in \Cref{app:ahms-eval} relies on random censoring given $(A, X, S)$.

\subsubsection{Evaluation protocol}\label{app:ahms-eval}

Following \Cref{sec:eval} and \Cref{sec:learning-surrogate-maps}, our pipeline uses three disjoint datasets with the following roles: a training-time study $D^{\mathrm{tr}}$ on which  surrogate maps are fit (cf. \Cref{app:ahms-maps}), an evaluation-time study $D^{\mathrm{obs}}$, on which we fit the pseudo-outcome model; and a set of N-of-1 participants $\mathcal{J}^{\mathrm{eval}}$ on which pseudo-regret is computed. For participants in $D^{\mathrm{tr}}$ and $D^{\mathrm{obs}}$, we only consider one change window, and thus only one treatment: the first valid window starting from enrollment month. For N-of-1 participants, we consider the maximal collection of valid windows. 
 
\paragraph{Pseudo-labels via survival analysis.}
Since the outcome in the AHMS case study is time-to-event, it is best approximated with a survival model \citep{survival2003}. We thus instantiate the outcome model of \Cref{alg:evaluation-pipeline} as an $L_2$-penalized Cox proportional-hazards model fitted on $D^{\mathrm{obs}}$, with linear predictor
\begin{equation}\label{eq:ahms-cox}
\eta(a, x, s) = \beta_a + \beta_S^\top s + \beta_X^\top x,
\end{equation}
where $s$ is the z-scored surrogate change and $x$ are the subject's covariates (both fixed and varying). The penalty is selected by 5-fold cross-validation of the partial likelihood within $D^{\mathrm{obs}}$.

For an N-of-1 participant $j$ and a treatment $a \in \mathcal{A}^j$, we impute the pseudo-label on the negative log-hazard scale by evaluating the fitted linear predictor at the context-adjusted surrogate $S^{\mathrm{adj},j}(a)$ (\Cref{app:ctx-cox}),
\begin{equation}\label{eq:ahms-pseudolabel}
\hat\mu^j(a) := -(\hat\beta_a + \hat\beta_S^\top S^{\mathrm{adj},j}(a)),
\end{equation}
while ignoring treatment-independent terms. Larger values of $\hat\mu^j(a)$ correspond to a lower hazard of a cardiometabolic event, and are thus ``healthier''.
Under proportional hazards, the survival probability $\exp\{-\Lambda_0(t)e^{\eta}\}$ is decreasing in $\eta$ at every horizon $t$, so ranking treatments by \eqref{eq:ahms-pseudolabel} is equivalent to ranking them by their survival probability at any fixed horizon; in particular, the ranking error does not depend on a choice of horizon.
The regret on a pair of treatments is then a log hazard ratio and thus allows us to interpret the scale of the regret: a pair regret of $0.05$ means that the window selected by the surrogate map has an approximately $5\%$ higher hazard than the better window of the pair.

To keep the $N$-of-1 participants disjoint from the data used to fit the pseudo-outcome model and to learn the surrogate maps, we use $K = 20$ rounds of cross-fitting.
We partition the full cohort into $K=20$ folds, and assign the first $9$ folds to map learning, the next $9$ folds to pseudo-outcome fitting, and the last $2$ folds to the $N$-of-1 participants. We then rotate the selection $20$ times. After the selection, each cohort is filtered according to its purpose: for  the learning datasets, only subjects with outcome data are retained. For the $N$-of-1 cohort, only subjects with data on multiple treatments are retained. All hyperparameters for learning maps and the pseudo-label are selected within their respective cohorts $D^{\mathrm{obs}}$ and $D^{\mathrm{tr}}$. As alluded in \Cref{app:ahms-windows}, in every fold, treatment labels for a window are redrawn, such that one subject can contribute one window with multiple treatment labels. 

\paragraph{Aggregation of results.}
In fold $k$, we compute for each $N$-of-1 participant the pseudo-regret and the ranking error averaged over all their window pairs, as in \Cref{alg:evaluation-pipeline}. We then average over the $N$-of-1 population $\mathcal{J}^{\mathrm{eval}}$ to obtain $\hat R(f)$ and $\hat L(f)$. For fixed biomarkers, we normalize their regrets by the regret of a random map before displaying the results. In the figures, we report the mean and $95\%$ CIs of $\hat R(f)$ across the $K=20$ cross-fitting folds. Regret relative to VO2max is computed in each fold as $\hat R(f) / \hat R(f_{\mathrm{VO_2max}})$ before averaging.

\subsubsection{Surrogate maps}\label{app:ahms-maps}
We fit all surrogate maps on $D^{\tr}$ using as input the context-adjusted, z-scored within-window surrogate change $S^{\mathrm{adj}}$ (Appendix~\ref{app:ahms-windows}) and, possibly, the fixed covariates $x_{\mathrm{fix}}$.

We consider three surrogate spaces: the six wearable biomarkers (metrics), the PPG embedding changes, and their union (full surrogate space). Learned maps are fit within the map-learning  $D^{\mathrm{tr}}$ of each cross-fitting round $k$ (Appendix~\ref{app:ahms-eval}), and the  hyperparameters are selected by 5-fold cross-validation within $D^{\mathrm{tr}}$.
Under our outcome model, the covariate terms cancel out in within-subject contrasts, and thus, the treatment ranking is fully specified by the $S$ and $A$ coefficients of the pseudo-outcome. We consider linear maps of form $f(S,X)$, and by the same argument, only their $S$ coefficients decide the maps' regret. 

First, we note that each of the biomarkers $S_i$ (RHR, HRV, VO2max, walking heart rate, 6min walk, walking speed) can be evaluated as a fixed surrogate map. For RHR and walking HR, lower values are preferred for health. We thus flip the sign of changes in RHR and walking HR before evaluating. 
 
As our main class of surrogate maps, we fit unadjusted and adjusted Cox models. For the unadjusted map, we fit an $L_2$-penalized Cox model for the outcome with linear predictor $\gamma^\top s$ on $D^{\mathrm{tr}}$ (we do not use the covariates and thus do not adjust for their introduced confounding). For the adjusted map, the fitted Cox model additionally includes the covariates, $\gamma^\top s + \phi^\top x_{\mathrm{fix}}$. This map removes the confounding from $S$ coefficients introduced by the observed confounders $x_{\mathrm{fix}}$ (age, baseline health etc.) In both cases, we take as the map value the negative log-hazard of the surrogates, $f(s, x_{\mathrm{fix}}) = -\hat\gamma^\top s$.
Depending on whether or not the covariates are observed at deployment, the two maps can be seen as survival versions of the surrogate index \eqref{eq:index}. If $x_{\mathrm{fix}}$ are observed at learning-time only (since study participants normally contribute more data than users at deployment), then the adjusted map can be seen as an approximation of the causal surrogate map (cf. \Cref{sec:learning-causal}). If $x_{\mathrm{fix}}$ are observed at both learning and deployment, the adjusted map corresponds to the surrogate index. 
 
Next, we fit the control-function map with the aim to estimate the causal surrogate map \eqref{eq:causal} even in presence of unobserved confounding. We use the treatment labels as instruments for the surrogate change. Under full mediation (Assumption~\ref{asm:no-direct-effect}), the treatments affect the outcome only through the surrogate, and we can apply  instrumental-variable methods (\Cref{sec:learning-causal}). We use a two-stage control function approach \citep{newey1999nonparametric, imbens2009identification}.
In the first stage, we regress $S$ on $A, x_{\mathrm{fix}}$ and compute the residual $\hat v$.
In the second stage, we fit an $L_2$-penalized Cox model with linear predictor $\gamma^\top s + \phi^\top x_{\mathrm{fix}} + \rho^\top \hat v$. The \emph{control-function surrogate map} is then $f(s) = -\hat\gamma^\top s$.

Finally, as a reference, we include the random map which randomly assigns the best score to one of two treatment windows with probability $1/2$. 

%% file: appendix/proofs.tex
\subsubsection{Proof of \Cref{thm:regret-identifiability}}\label{sec:proof-of-thm-1}
We fix the N-of-1 subject $j$ and write $x^j$ for its 
covariates and $u^j$ for its latent type. Write
\begin{equation*}
    m(a,s,x,u) := \EX_{\epsilon_Y}\!\left[f_0(a,s,x,u,\epsilon_Y)\right],
\end{equation*}
which is well defined by the  integrability assumption of \Cref{sec:setting}.

Since $X^j$ and $U^j$ are $\P^j$-a.s.\ constant, the potential surrogate outcome
$S^j(a) = g_0(a, x^j, u^j, \epsilon_S)$ is a function of the surrogate noise $\epsilon_S$ only for every $a \in \calA^j$, and consistency of the subject-level SCM $\calC^j$ gives $S^j_i = S^j(A^j_i)$. Since
$\epsilon_Y$ is exogenous and independent of $\epsilon_S$, we have 
\begin{equation}\label{eq:proof-thm1-subject}
    \mu^j(a) = \EX^j\!\left[Y^j(a)\right]
    = \EX^j\!\left[\EX_{\epsilon_Y}\!\left[f_0\!\left(a, S^j(a), x^j, u^j, \epsilon_Y\right)\right]\right]
    = \EX^j\!\left[m\!\left(a, S^j(a), x^j, u^j\right)\right], \qquad a \in \calA^j ,
\end{equation}
where the outer expectation is over $\epsilon_S$.

In the population study $\calC^{\pop}$ we have $S = g_0(A, X, U, \epsilon_S)$, so by recoverability of the latent type (\Cref{asm:invertibility}), it holds that 
\begin{equation}\label{eq:proof-thm1-latent}
    U = \varphi(A, X, S) \qquad \P^{\pop}\text{-a.s.},
\end{equation}
that is, the latent type is a function of $(A,X,S)$. Since $\epsilon_Y$ is independent of $(A, X, U, \epsilon_S)$, we thus obtain 
\begin{align*}
    m^{\pop}(A,X,S) = \EX^{\pop}\!\left[Y \mid A, X, S\right]
    &= \EX^{\pop}\!\left[f_0(A, S, X, U, \epsilon_Y) \mid A, X, S\right] \\
    &= \EX^{\pop}\!\left[f_0\!\left(A, S, X, \varphi(A,X,S), \epsilon_Y\right)
        \mid A, X, S\right] \\
     &= m\!\left(A, S, X, \varphi(A,X,S)\right)
\end{align*}
$\P^{\pop}$-a.s. By \Cref{asm:support-inclusion}, $\left(a, x^j, S^j(a)\right) \in \supp
\P^{\pop}_{A,X,S}$ $\P^j$-a.s.\ for every $a \in \calA^j$, so the pseudo-outcome
\eqref{eq:pseudo-outcomes} is well defined and
\begin{equation}\label{eq:proof-thm1-pop}
    m^{\pop}\!\left(a, x^j, S^j(a)\right)
    = m\!\left(a, S^j(a), x^j, \varphi\!\left(a, x^j, S^j(a)\right)\right)
    \qquad \P^j\text{-a.s.}, \quad a \in \calA^j .
\end{equation}

For the subject $j$, recoverability in \Cref{asm:invertibility} gives 
 $\varphi\!\left(a, x^j, S^j(a)\right) = u^j$ $\P^j$-a.s.\ for every
$a \in \calA^j$. Substituting into \eqref{eq:proof-thm1-pop}, taking the expectation over $\epsilon_S$ and using \eqref{eq:proof-thm1-subject}, we obtain 
\begin{equation*}
    \tilde\mu^j(a) = \EX^j\!\left[m^{\pop}\!\left(a, x^j, S^j(a)\right)\right]
    = \EX^j\!\left[m\!\left(a, S^j(a), x^j, u^j\right)\right] = \mu^j(a),
    \qquad a \in \calA^j,
\end{equation*}
and thus equality of outcome labels and pseudo-labels. Without surrogate noise, $S^j(a)$ is $\P^j$-a.s.\ constant and the expectations over $\epsilon_S$ can be dropped.

Finally, let $f$ be a valid surrogate map and $B \subseteq \calA^j$. The induced policy
$\pi_f(j;B)$ depends on the subject's surrogate values
$\EX^j[f(S^j(a), X^j)]$ only. Thus, we have $r^j(f;B) = \tilde r^j(f;B)$ for every $B \subseteq \calA^j$, and averaging over pairs $\{a,a'\} \subseteq \calA^j$ gives $r^j(f) = \tilde r^j(f)$. Similarly, we obtain equality of the ranking errors 
$\ell^j(f) = \tilde\ell^j(f)$.

\subsubsection{Proof of \Cref{thm:generalization-new-treatments} and extension to noisy surrogates}\label{sec:proof-generalization} %
We state and prove a version of \Cref{thm:generalization-new-treatments} that allows for surrogate noise, $S^j(a) = g_0(a, X^j, U^j, \epsilon_S)$. \Cref{thm:generalization-new-treatments} then follows as a special case. As in \Cref{sec:eval}, we assume that the covariates $X^j$ are constant within a subject, and we assume that the latent type $U^j$ is $\P^j$-a.s.\ constant for every subject in $\calJ^{\evall} \cup \calJ^{\tst}$.

Let $\calP(\calS)$ be the set of probability measures on $\calS$. For a subject $j$ and a treatment $a$, denote by $\nu^j_a \in \calP(\calS)$ the distribution of the surrogate response $S^j(a)$ under $\P^j$, i.e., the distribution of $g_0(a, X^j, U^j, \epsilon_S)$ over the surrogate noise. For an N-of-1 population $\calJ$, we define the \emph{response-law contrast law} $\bar\Q$ on $\calX \times \calU \times \calP(\calS) \times \calP(\calS)$ as the law of $(X^j, U^j, \nu^j_{A}, \nu^j_{A'})$ when a subject $j \in \calJ$ and a pair $\{A, A'\}$ of its treatments are drawn uniformly. We write $\bar\Q^{\evall}$ and $\bar\Q^{\tst}$ for the response-law contrast laws of $\calJ^{\evall}$ and $\calJ^{\tst}$.

\begin{theorem}[Generalization to new treatments with noisy surrogates]\label{thm:generalization-noise}
Let $f$ be a valid surrogate map. Assume that
\Cref{asm:support-inclusion,asm:invertibility} hold for every evaluation subject $j \in \calJ^{\evall}$, \Cref{asm:no-direct-effect} holds, and $\bar\Q^{\tst} \ll \bar\Q^{\evall}$. Then $\tilde R^{\evall}(f) = 0 \Longrightarrow R^{\tst}(f) = 0$.
If moreover the density $d\bar\Q^{\tst}/d\bar\Q^{\evall}$ is bounded by some $0 \leq B < \infty$, then
\begin{equation*}
    R^{\tst}(f) \;\leq\; B \cdot \tilde R^{\evall}(f).
\end{equation*}
\end{theorem}

\begin{proof}
Throughout, we define $\bar m$ as in \Cref{asm:no-direct-effect}.

\textbf{Step 1.} (Regret is a function of response distributions)
For $x \in \calX$, $u \in \calU$ and $\nu \in \calP(\calS)$, write
\begin{equation*}
    M(\nu, x, u) \coloneqq \int \bar m(s, x, u)\, \nu(\mathrm{d}s), \qquad F_f(\nu, x) \coloneqq \int f(s, x)\, \nu(\mathrm{d}s).
\end{equation*}
Fix a subject $j$ and a treatment $a \in \calA^j \subseteq \calA^{\pop}\cup\calA^{\tst}$. Since $X^j$ and $U^j$ are constant, \eqref{eq:proof-thm1-subject} and \Cref{asm:no-direct-effect} give
\begin{equation}\label{eq:mu-mediated}
    \mu^j(a) \;=\; \EX^j\big[\bar m\big(S^j(a), X^j, U^j\big)\big] \;=\; M\big(\nu^j_a, X^j, U^j\big),
    \qquad
    \EX^j\big[f\big(S^j(a), X^j\big)\big] \;=\; F_f\big(\nu^j_a, X^j\big).
\end{equation}
Thus, both the outcome label and the surrogate value of a treatment depend on the treatment only through the distribution of its surrogate response. Define
\begin{equation}\label{eq:rho-def}
    \rho_f(x,u,\nu,\nu') \coloneqq \max_{\lambda \in \{\nu,\nu'\}} M(\lambda,x,u) \;-\; \min_{\lambda \in \Pi_f(x;\nu,\nu')} M(\lambda,x,u),
    \qquad
    \Pi_f(x;\nu,\nu') \coloneqq \argmax_{\lambda \in \{\nu,\nu'\}} F_f(\lambda,x).
\end{equation}
In words, $\rho_f(x,u,\nu,\nu')$ is the regret of a subject with covariates $x$ and latent type $u$ who uses $f$ to choose between two treatments with response distributions $\nu$ and $\nu'$. It is non-negative and, importantly, does not depend on the treatments. Now fix a pair of treatments $\{a,a'\} \subseteq \calA^j$. By \eqref{eq:mu-mediated}, $\pi_f(j;\{a,a'\})$ contains exactly the treatments whose response distributions lie in $\Pi_f(X^j; \nu^j_a, \nu^j_{a'})$. The definition of the regret \eqref{eq:individual-regret-B} therefore gives
\begin{equation}\label{eq:kernel-identity}
    r^j\big(f;\{a,a'\}\big) = \rho_f\big(X^j, U^j, \nu^j_a, \nu^j_{a'}\big).
\end{equation}

\textbf{Step 2.} (Population regret of $f$ as an integral of $\rho_f$)
Consider a collection of N-of-1 subjects $\calJ$ and its response-law contrast law $\bar\Q$. Averaging \eqref{eq:kernel-identity} over the pairs of treatments of subject $j$ and then over the subjects $j \in \calJ$ gives $R_{\calJ}(f) = \EX_{\bar\Q}[\rho_f]$ by the definition of $\bar\Q$. Applied to the evaluation and test populations, this yields
\begin{equation}\label{eq:both-sides}
    R^{\evall}(f) = \EX_{\bar\Q^{\evall}}\big[\rho_f\big],
    \qquad
    R^{\tst}(f) = \EX_{\bar\Q^{\tst}}\big[\rho_f\big].
\end{equation}
Thus, the evaluation-time and test-time regret of $f$ are expectations of the same function $\rho_f$ under two different measures. The remaining steps are to relate the evaluation-time regret to its pseudo-regret via \Cref{thm:regret-identifiability} and to change measure.

\textbf{Step 3.} (From evaluation-time pseudo-regret to regret)
\Cref{asm:support-inclusion,asm:invertibility} hold for $\P^{\pop}$ and
every evaluation-time N-of-1 subject $j \in \calJ^{\evall}$, so \Cref{thm:regret-identifiability} gives
$\tilde r^j(f) = r^j(f)$. Averaging over the evaluation subjects and using \eqref{eq:both-sides}, we obtain
\begin{equation}\label{eq:pseudo-equals-true-eval}
    \tilde R^{\evall}(f) \;=\; R^{\evall}(f) \;=\; \EX_{\bar\Q^{\evall}}\big[\rho_f\big].
\end{equation}

\textbf{Step 4.} (Change of measure)
First, assume $\tilde R^{\evall}(f) = 0$. By \eqref{eq:pseudo-equals-true-eval} and non-negativity of $\rho_f$, we have $\rho_f = 0$ $\bar\Q^{\evall}$-a.s., and hence also $\bar\Q^{\tst}$-a.s.\ since $\bar\Q^{\tst} \ll \bar\Q^{\evall}$. Thus $R^{\tst}(f) = \EX_{\bar\Q^{\tst}}[\rho_f] = 0$.

Now assume that in addition, the density $d \bar\Q^{\tst} / d \bar\Q^{\evall}$ is bounded by $0 \leq B < \infty$. Then non-negativity of $\rho_f$ gives
\[
    R^{\tst}(f)
    \;=\; \int \rho_f \, \frac{\mathrm{d}\bar\Q^{\tst}}{\mathrm{d}\bar\Q^{\evall}}
          \, \mathrm{d}\bar\Q^{\evall}
    \;\leq\; B \int \rho_f \, \mathrm{d}\bar\Q^{\evall}
    \;=\; B \, R^{\evall}(f)
    \;=\; B \, \tilde R^{\evall}(f),
\]
which proves the claim.
\end{proof}
In general, absolute continuity of laws over pairs of response distributions is a stronger requirement than absolute continuity of laws over pairs of responses. In the following two cases, we can reduce the strong requirement to a condition on surrogate response pairs only.

\begin{corollary}[Noiseless and additive-noise surrogates]\label{cor:generalization-special}
Let the assumptions of \Cref{thm:generalization-noise} hold.
\begin{enumerate}
    \item[(i)] \emph{Noiseless surrogates.} If $S = g_0(A,X,U)$, the conclusions of \Cref{thm:generalization-noise} hold with $\bar\Q$ replaced by the surrogate contrast law $\Q$ of \Cref{sec:generalization}, i.e., the law of $(X^j, U^j, S^j(A), S^j(A'))$. We obtain \Cref{thm:generalization-new-treatments}.
    \item[(ii)] \emph{Additive-noise surrogates.} If $g_0(a,x,u,e) = \bar g_0(a,x,u) + e$, the conclusions of \Cref{thm:generalization-noise} hold with $\bar\Q$ replaced by the contrast law of the noise-free responses, i.e., the law of $\big(X^j, U^j, \bar g_0(A, X^j, U^j), \bar g_0(A', X^j, U^j)\big)$. In particular, the mechanism $\bar g_0(a,\cdot)$ of a new treatment remains unconstrained.
\end{enumerate}
\end{corollary}

\begin{proof}
In both cases, the response distribution is a measurable function of a finite-dimensional summary of the response: $\nu^j_a = \tau(z^j(a))$, with $z^j(a) = S^j(a)$ and $\tau(z) = \delta_z$ in case (i), and $z^j(a) = \bar g_0(a, X^j, U^j)$ and $\tau(z)$ the distribution of $z + \epsilon_S$ in case (ii). Let $\Q$ denote the law of $(X^j, U^j, z^j(A), z^j(A'))$ and $T(x,u,z,z') \coloneqq (x,u,\tau(z),\tau(z'))$, so that $\bar\Q$ is the image of $\Q$ under $T$ for both populations. If $\Q^{\tst} \ll \Q^{\evall}$, then for every measurable set $C$, $\bar\Q^{\evall}(C) = \Q^{\evall}(T^{-1}(C)) = 0$ implies $\bar\Q^{\tst}(C) = \Q^{\tst}(T^{-1}(C)) = 0$, so that $\bar\Q^{\tst} \ll \bar\Q^{\evall}$. Similarly, if $d\Q^{\tst}/d\Q^{\evall} \leq B$, then $\bar\Q^{\tst}(C) \leq B\, \bar\Q^{\evall}(C)$ for every measurable $C$, and thus $d\bar\Q^{\tst}/d\bar\Q^{\evall} \leq B$. The claims follow from \Cref{thm:generalization-noise}.
\end{proof}

\subsubsection{Proof of \Cref{thm:causal}}\label{app:proof-of-causal-thm}
Let $\bar h(s,x) = \Eobs_{\epsilon_Y} [h(s,x,\epsilon_Y)] $ and $\bar k(x) = \Eobs[k(x,U,\epsilon_Y) \mid X=x]$. Then $ \fC(s, x) = \bar h(s, x) + \bar k(x)$, which follows from the definition \eqref{eq:causal} of the causal map and \Cref{asm:additive}. Fix a subject $j$ with $X^j = x$. Let $\bar m$ be as in \Cref{asm:no-direct-effect}. We have for every treatment $a \in \calA^j$:
\begin{equation}\label{eq:mu-mbar}
    \mu^j(a) = \mathbb{E}^j\big[\bar m\big(S^j(a), X^j, U^j\big)\big].
\end{equation}
From \Cref{asm:additive}, we obtain 
\begin{align*}
    \mu^j(a) &= \mathbb{E}^j\big[h(S^j(a), x, \epsilon_Y)\big] + \mathbb{E}^j\big[k(x, U^j, \epsilon_Y)\big] \\
    &= \Eobs_{\epsilon_Y}[h(S^j(a), x, \epsilon_Y)] + c^j(x) = \EX^j[\fC(S^j(a),x)] + c^j(x),
\end{align*}
where $c^j(x)$ is an error term which does not depend on $a$. Hence, the causal map estimates $\mu^j(a)$ up to a treatment-independent offset, and thus   $r^j(\fC) = \ell^j(\fC) = 0$.
\subsubsection{Proof of \Cref{prop:insufficient}}\label{app:proof-of-insufficient}
In \Cref{ex:running} with $c = 0$, the outcome equation reads $Y = (1 - \kappa U)\, S + \epsilon_Y$, and an N-of-1 subject $j$ with latent type $u_j$ has surrogate responses $S^j(a) = a\, u_j$. Hence, for any two doses $a, a'$,
\begin{equation*}
    \mu^j(a) - \mu^j(a') \;=\; (1 - \kappa u_j)\, u_j\, (a - a') .
\end{equation*}
Since the outcome depends on the dose only through the surrogate response, \Cref{asm:no-direct-effect} holds for any set of doses.

Let $\calJ_1$ be a population of low responders ($u_j = 1$), each exposed to the doses $\calA^{\calJ_1} = \{1, 2\}$, and let $\calJ_2$ be a population of high responders ($u_j = 2$), each exposed to the doses $\calA^{\calJ_2} = \{\tfrac12, 1\}$. In both populations, the surrogate responses to the two treatments are $1$ and $2$. For low responders, the treatment with the larger surrogate response is better, with outcome gap $\mu^j(2) - \mu^j(1) = 1 - \kappa > 0$. For high responders, the treatment with the smaller surrogate response is better, with outcome gap $\mu^j(\tfrac12) - \mu^j(1) = 2\kappa - 1 > 0$. Every subject has a single pair of treatments and all subjects within a population are identical, so $R_{\calJ_i}(f)$ equals the regret of $f$ on that pair. In particular, $f(s) = s$ selects the better treatment for every subject in $\calJ_1$ and $f(s) = -s$ for every subject in $\calJ_2$, so that $\inf_f R_{\calJ_1}(f) = \inf_f R_{\calJ_2}(f) = 0$.

Now let $f$ be an arbitrary surrogate map. Since both populations produce the same pair of surrogate responses, the treatment selected by $f$ is determined by the comparison of $f(1)$ and $f(2)$ in both populations:
\begin{itemize}
    \item If $f(2) > f(1)$, then $f$ selects the larger surrogate response, so $R_{\calJ_1}(f) = 0$ and $R_{\calJ_2}(f) = 2\kappa - 1$.
    \item If $f(2) < f(1)$, then $f$ selects the smaller surrogate response, so $R_{\calJ_1}(f) = 1 - \kappa$ and $R_{\calJ_2}(f) = 0$.
    \item If $f(2) = f(1)$, then both treatments are selected, and by the definition of the regret, $R_{\calJ_1}(f) = 1 - \kappa$ and $R_{\calJ_2}(f) = 2\kappa - 1$.
\end{itemize}
In every case,
\begin{equation*}
    R_{\calJ_1}(f) + R_{\calJ_2}(f) \;\ge\; \min\{1 - \kappa,\, 2\kappa - 1\} \;=:\; 2 c_0 \;>\; 0 ,
\end{equation*}
and thus $\max\big\{R_{\calJ_1}(f),\, R_{\calJ_2}(f)\big\} \ge c_0$.

Finally, let $\hat f = \Phi(\mathcal{D}^{\mathrm{obs}})$ be any map learned from the observational data. The distribution of $\mathcal{D}^{\mathrm{obs}}$, and hence of $\hat f$, is the same regardless of whether $\hat f$ is deployed on $\calJ_1$ or on $\calJ_2$. The above inequality holds for every realization of $\hat f$, so taking the expectation over $\mathcal{D}^{\mathrm{obs}}$ gives $\mathbb{E}\big[R_{\calJ_1}(\hat f)\big] + \mathbb{E}\big[R_{\calJ_2}(\hat f)\big] \ge 2 c_0$, and the expected regret of $\hat f$ is at least $c_0$ on one of the two populations. Since the optimal regret is zero on both, this is also a lower bound on the worst-case excess regret.

%% file: main.bbl
\begin{thebibliography}{54}
\providecommand{\natexlab}[1]{#1}
\providecommand{\url}[1]{\texttt{#1}}
\expandafter\ifx\csname urlstyle\endcsname\relax
  \providecommand{\doi}[1]{doi: #1}\else
  \providecommand{\doi}{doi: \begingroup \urlstyle{rm}\Url}\fi

\bibitem[Guyatt et~al.(1990)Guyatt, Keller, Jaeschke, Rosenbloom, Adachi, and
  Newhouse]{guyatt1990n}
Gordon~H. Guyatt, Jana~L. Keller, Roman Jaeschke, David Rosenbloom, Jonathan~D.
  Adachi, and Michael~T. Newhouse.
\newblock The n-of-1 randomized controlled trial: Clinical usefulness. {O}ur
  three-year experience.
\newblock \emph{Annals of Internal Medicine}, 112\penalty0 (4):\penalty0
  293--299, 1990.

\bibitem[Lillie et~al.(2011)Lillie, Patay, Diamant, Issell, Topol, and
  Schork]{lillie2011n}
Elizabeth~O. Lillie, Bradley Patay, Joel Diamant, Brian Issell, Eric~J. Topol,
  and Nicholas~J. Schork.
\newblock The n-of-1 clinical trial: The ultimate strategy for individualizing
  medicine?
\newblock \emph{Personalized Medicine}, 8\penalty0 (2):\penalty0 161--173,
  2011.

\bibitem[Prentice(1989)]{prentice1989surrogate}
Ross~L. Prentice.
\newblock Surrogate endpoints in clinical trials: Definition and operational
  criteria.
\newblock \emph{Statistics in Medicine}, 8\penalty0 (4):\penalty0 431--440,
  1989.

\bibitem[Freedman et~al.(1992)Freedman, Graubard, and
  Schatzkin]{freedman1992statistical}
Laurence~S. Freedman, Barry~I. Graubard, and Arthur Schatzkin.
\newblock Statistical validation of intermediate endpoints for chronic
  diseases.
\newblock \emph{Statistics in Medicine}, 11\penalty0 (2):\penalty0 167--178,
  1992.

\bibitem[Buyse et~al.(2000)Buyse, Molenberghs, Burzykowski, Renard, and
  Geys]{buyse2000validation}
Marc Buyse, Geert Molenberghs, Tomasz Burzykowski, Didier Renard, and Helena
  Geys.
\newblock The validation of surrogate endpoints in meta-analyses of randomized
  experiments.
\newblock \emph{Biostatistics}, 1\penalty0 (1):\penalty0 49--67, 2000.

\bibitem[Bujkiewicz et~al.(2026)Bujkiewicz, Ciani, Heeg, Lee, Kusel, Thorlund,
  Pechlivanoglou, Stefani, Isaranuwatchai, Buyse, and
  Ouwens]{bujkiewicz2026methods}
Sylwia Bujkiewicz, Oriana Ciani, Bart Heeg, Dawn Lee, Jeanette~M. Kusel,
  Kristian Thorlund, Petros Pechlivanoglou, Stephen Stefani, Wanrudee
  Isaranuwatchai, Marc Buyse, and Mario Ouwens.
\newblock Methods for evaluation of surrogate endpoints for health technology
  assessment decision making: A good practices report of an {ISPOR Task Force}.
\newblock \emph{Value in Health}, 29\penalty0 (5):\penalty0 711--724, 2026.

\bibitem[Frangakis and Rubin(2002)]{frangakis2002principal}
Constantine~E. Frangakis and Donald~B. Rubin.
\newblock Principal stratification in causal inference.
\newblock \emph{Biometrics}, 58\penalty0 (1):\penalty0 21--29, 2002.

\bibitem[Gilbert and Hudgens(2008)]{gilbert2008evaluating}
Peter~B. Gilbert and Michael~G. Hudgens.
\newblock Evaluating candidate principal surrogate endpoints.
\newblock \emph{Biometrics}, 64\penalty0 (4):\penalty0 1146--1154, 2008.

\bibitem[Lauritzen(2004)]{lauritzen2004discussion}
Steffen~L. Lauritzen.
\newblock Discussion on causality.
\newblock \emph{Scandinavian Journal of Statistics}, 31\penalty0 (2):\penalty0
  189--193, 2004.

\bibitem[Pearl and Bareinboim(2011)]{pearl2011transportabilityext}
Judea Pearl and Elias Bareinboim.
\newblock Transportability across studies: A formal approach.
\newblock Technical Report R-372, University of California, Los Angeles, 2011.

\bibitem[Athey et~al.(2026)Athey, Chetty, Imbens, and Kang]{athey2025index}
Susan Athey, Raj Chetty, Guido~W. Imbens, and Hyunseung Kang.
\newblock The surrogate index: Combining short-term proxies to estimate
  long-term treatment effects more rapidly and precisely.
\newblock \emph{The Review of Economic Studies}, 93\penalty0 (4):\penalty0
  2284--2312, 2026.

\bibitem[Chen and Ritzwoller(2023)]{chen2023semiparametric}
Jiafeng Chen and David~M. Ritzwoller.
\newblock Semiparametric estimation of long-term treatment effects.
\newblock \emph{Journal of Econometrics}, 237\penalty0 (2):\penalty0 105545,
  2023.

\bibitem[Chen et~al.(2007)Chen, Geng, and Jia]{chen2007criteria}
Hua Chen, Zhi Geng, and Jinzhu Jia.
\newblock Criteria for surrogate end points.
\newblock \emph{Journal of the Royal Statistical Society Series B: Statistical
  Methodology}, 69\penalty0 (5):\penalty0 919--932, 2007.

\bibitem[VanderWeele(2013)]{vanderweele2013surrogate}
Tyler~J. VanderWeele.
\newblock Surrogate measures and consistent surrogates.
\newblock \emph{Biometrics}, 69\penalty0 (3):\penalty0 561--565, 2013.

\bibitem[Cl{\'e}men{\c{c}}on et~al.(2008)Cl{\'e}men{\c{c}}on, Lugosi, and
  Vayatis]{clemencon2008ranking}
St{\'e}phan Cl{\'e}men{\c{c}}on, G{\'a}bor Lugosi, and Nicolas Vayatis.
\newblock Ranking and empirical minimization of {U}-statistics.
\newblock \emph{The Annals of Statistics}, 36\penalty0 (2):\penalty0 844--874,
  2008.

\bibitem[Kallus and Mao(2025)]{kallus2025role}
Nathan Kallus and Xiaojie Mao.
\newblock On the role of surrogates in the efficient estimation of treatment
  effects with limited outcome data.
\newblock \emph{Journal of the Royal Statistical Society Series B: Statistical
  Methodology}, 87\penalty0 (2):\penalty0 480--509, 2025.

\bibitem[Angrist et~al.(1996)Angrist, Imbens, and
  Rubin]{angrist1996identification}
Joshua~D. Angrist, Guido~W. Imbens, and Donald~B. Rubin.
\newblock Identification of causal effects using instrumental variables.
\newblock \emph{Journal of the American Statistical Association}, 91\penalty0
  (434):\penalty0 444--455, 1996.

\bibitem[Newey and Powell(2003)]{newey2003instrumental}
Whitney~K. Newey and James~L. Powell.
\newblock Instrumental variable estimation of nonparametric models.
\newblock \emph{Econometrica}, 71\penalty0 (5):\penalty0 1565--1578, 2003.

\bibitem[Hartford et~al.(2017)Hartford, Lewis, Leyton-Brown, and
  Taddy]{hartford2017deep}
Jason Hartford, Greg Lewis, Kevin Leyton-Brown, and Matt Taddy.
\newblock Deep {IV}: A flexible approach for counterfactual prediction.
\newblock In \emph{Proceedings of the 34th International Conference on Machine
  Learning}, volume~70 of \emph{Proceedings of Machine Learning Research},
  pages 1414--1423, 2017.

\bibitem[Newey et~al.(1999)Newey, Powell, and Vella]{newey1999nonparametric}
Whitney~K. Newey, James~L. Powell, and Francis Vella.
\newblock Nonparametric estimation of triangular simultaneous equations models.
\newblock \emph{Econometrica}, 67\penalty0 (3):\penalty0 565--603, 1999.

\bibitem[Imbens and Newey(2009)]{imbens2009identification}
Guido~W. Imbens and Whitney~K. Newey.
\newblock Identification and estimation of triangular simultaneous equations
  models without additivity.
\newblock \emph{Econometrica}, 77\penalty0 (5):\penalty0 1481--1512, 2009.

\bibitem[Rothenh{\"a}usler et~al.(2021)Rothenh{\"a}usler, Meinshausen,
  B{\"u}hlmann, and Peters]{rothenhausler2021anchor}
Dominik Rothenh{\"a}usler, Nicolai Meinshausen, Peter B{\"u}hlmann, and Jonas
  Peters.
\newblock Anchor regression: Heterogeneous data meet causality.
\newblock \emph{Journal of the Royal Statistical Society Series B: Statistical
  Methodology}, 83\penalty0 (2):\penalty0 215--246, 2021.

\bibitem[Tchetgen~Tchetgen et~al.(2024)Tchetgen~Tchetgen, Ying, Cui, Shi, and
  Miao]{tchetgen2024introduction}
Eric~J. Tchetgen~Tchetgen, Andrew Ying, Yifan Cui, Xu~Shi, and Wang Miao.
\newblock An introduction to proximal causal inference.
\newblock \emph{Statistical Science}, 39\penalty0 (3):\penalty0 375--390, 2024.

\bibitem[MacRae(2021)]{macrae2021apple}
Calum~A. MacRae.
\newblock {Apple Heart \& Movement Study}.
\newblock ClinicalTrials.gov identifier NCT04198194, 2021.

\bibitem[Truslow et~al.(2024)Truslow, Spillane, Lin, Cyr, Ullal, Arnold, Huang,
  Rhodes, Block, Stark, et~al.]{truslow2024understanding}
James Truslow, Angela Spillane, Huiming Lin, Katherine Cyr, Adeeti Ullal, Edith
  Arnold, Ron Huang, Laura Rhodes, Jennifer Block, Jamie Stark, et~al.
\newblock Understanding activity and physiology at scale: The {Apple Heart \&
  Movement Study}.
\newblock \emph{npj Digital Medicine}, 7\penalty0 (1):\penalty0 242, 2024.

\bibitem[Abbaspourazad et~al.(2024)Abbaspourazad, Elachqar, Miller, Emrani,
  Nallasamy, and Shapiro]{large-scale-training2024}
Salar Abbaspourazad, Oussama Elachqar, Andrew~C. Miller, Saba Emrani,
  Udhyakumar Nallasamy, and Ian Shapiro.
\newblock Large-scale training of foundation models for wearable biosignals.
\newblock In \emph{International Conference on Learning Representations}, 2024.

\bibitem[Lee et~al.(2011)Lee, Sui, Artero, Lee, Church, McAuley, Stanford,
  Kohl, and Blair]{mortalitymen2011}
Duck-chul Lee, Xuemei Sui, Enrique~G. Artero, I-Min Lee, Timothy~S. Church,
  Paul~A. McAuley, Fatima~C. Stanford, Harold~W. Kohl, and Steven~N. Blair.
\newblock Long-term effects of changes in cardiorespiratory fitness and body
  mass index on all-cause and cardiovascular disease mortality in men.
\newblock \emph{Circulation}, 124\penalty0 (23):\penalty0 2483--2490, 2011.

\bibitem[Kyu et~al.(2016)Kyu, Bachman, Alexander, Mumford, Afshin, Estep,
  Veerman, Delwiche, Iannarone, Moyer, Cercy, Vos, Murray, and
  Forouzanfar]{Kyu2016}
Hmwe~H. Kyu, Victoria~F. Bachman, Lily~T. Alexander, John~Everett Mumford,
  Ashkan Afshin, Kara Estep, J.~Lennert Veerman, Kristen Delwiche, Marissa~L.
  Iannarone, Madeline~L. Moyer, Kelly Cercy, Theo Vos, Christopher J.~L.
  Murray, and Mohammad~H. Forouzanfar.
\newblock Physical activity and risk of breast cancer, colon cancer, diabetes,
  ischemic heart disease, and ischemic stroke events: Systematic review and
  dose-response meta-analysis for the {Global Burden of Disease Study} 2013.
\newblock \emph{BMJ}, 354:\penalty0 i3857, 2016.

\bibitem[Harrell et~al.(1982)Harrell, Califf, Pryor, Lee, and
  Rosati]{Harrell1982}
Frank~E. Harrell, Robert~M. Califf, David~B. Pryor, Kerry~L. Lee, and Robert~A.
  Rosati.
\newblock Evaluating the yield of medical tests.
\newblock \emph{JAMA}, 247\penalty0 (18):\penalty0 2543--2546, 1982.

\bibitem[Stijven and Gilbert(2025)]{stijven2025evaluation}
Florian Stijven and Peter~B. Gilbert.
\newblock Evaluation of surrogate endpoints based on meta-analysis with
  surrogate indices.
\newblock \emph{arXiv preprint arXiv:2509.01737}, 2025.

\bibitem[Joffe and Greene(2009)]{joffe2009related}
Marshall~M. Joffe and Tom Greene.
\newblock Related causal frameworks for surrogate outcomes.
\newblock \emph{Biometrics}, 65\penalty0 (2):\penalty0 530--538, 2009.

\bibitem[Robins and Greenland(1992)]{robins1992identifiability}
James~M. Robins and Sander Greenland.
\newblock Identifiability and exchangeability for direct and indirect effects.
\newblock \emph{Epidemiology}, 3\penalty0 (2):\penalty0 143--155, 1992.

\bibitem[Pearl(2022)]{pearl2022direct}
Judea Pearl.
\newblock Direct and indirect effects.
\newblock In Hector Geffner, Rina Dechter, and Joseph~Y. Halpern, editors,
  \emph{Probabilistic and Causal Inference: The Works of Judea Pearl}, pages
  373--392. Association for Computing Machinery, New York, NY, USA, 2022.

\bibitem[Xu et~al.(2025)Xu, Mao, Mei, and Liu]{xu2025evaluating}
Zeyu Xu, Xiaojie Mao, Hao Mei, and Yue Liu.
\newblock Evaluating surrogates in individualized treatment rules.
\newblock \emph{arXiv preprint arXiv:2512.00405}, 2025.

\bibitem[Gao et~al.(2024)Gao, Gilbert, and Han]{gao2024role}
Chenyin Gao, Peter~B. Gilbert, and Larry Han.
\newblock On the role of surrogates in conformal inference of individual causal
  effects.
\newblock \emph{arXiv preprint arXiv:2412.12365}, 2024.

\bibitem[Yang et~al.(2024)Yang, Eckles, Dhillon, and Aral]{yang2024targeting}
Jeremy Yang, Dean Eckles, Paramveer Dhillon, and Sinan Aral.
\newblock Targeting for long-term outcomes.
\newblock \emph{Management Science}, 70\penalty0 (6):\penalty0 3841--3855,
  2024.

\bibitem[Kosorok and Laber(2019)]{kosorok2019precision}
Michael~R. Kosorok and Eric~B. Laber.
\newblock Precision medicine.
\newblock \emph{Annual Review of Statistics and Its Application}, 6:\penalty0
  263--286, 2019.

\bibitem[Price et~al.(2018)Price, Gilbert, and van~der
  Laan]{price2018estimation}
Brenda~L. Price, Peter~B. Gilbert, and Mark~J. van~der Laan.
\newblock Estimation of the optimal surrogate based on a randomized trial.
\newblock \emph{Biometrics}, 74\penalty0 (4):\penalty0 1271--1281, 2018.

\bibitem[Margueritte et~al.(2026)Margueritte, Balc{\i}o{\u{g}}lu, Krijthe,
  Zachariah, and Johansson]{margueritte2026learning}
Alessandro-Umberto Margueritte, Ahmet~Zahid Balc{\i}o{\u{g}}lu, Jesse~H.
  Krijthe, Dave Zachariah, and Fredrik~D. Johansson.
\newblock Learning plug-in surrogate endpoints for randomized experiments.
\newblock In \emph{Proceedings of the 42nd Conference on Uncertainty in
  Artificial Intelligence}, volume 337 of \emph{Proceedings of Machine Learning
  Research}, pages 4272--4298, 2026.

\bibitem[Imbens et~al.(2025)Imbens, Kallus, Mao, and Wang]{imbens2025long}
Guido Imbens, Nathan Kallus, Xiaojie Mao, and Yuhao Wang.
\newblock Long-term causal inference under persistent confounding via data
  combination.
\newblock \emph{Journal of the Royal Statistical Society Series B: Statistical
  Methodology}, 87\penalty0 (2):\penalty0 362--388, 2025.

\bibitem[Bibaut et~al.(2023)Bibaut, Kallus, Ejdemyr, and Zhao]{bibaut2023long}
Aur{\'e}lien Bibaut, Nathan Kallus, Simon Ejdemyr, and Michael Zhao.
\newblock Long-term causal inference with imperfect surrogates using many weak
  experiments, proxies, and cross-fold moments.
\newblock \emph{arXiv preprint arXiv:2311.04657}, 2023.

\bibitem[Bibaut et~al.(2024)Bibaut, Kallus, and Lal]{bibaut2024nonparametric}
Aur{\'e}lien Bibaut, Nathan Kallus, and Apoorva Lal.
\newblock Nonparametric jackknife instrumental variable estimation and
  confounding robust surrogate indices.
\newblock \emph{arXiv preprint arXiv:2406.14140}, 2024.

\bibitem[van~der Laan et~al.(2025)van~der Laan, Kallus, and
  Bibaut]{vanderlaan2025nonparametric}
Lars van~der Laan, Nathan Kallus, and Aur{\'e}lien Bibaut.
\newblock Nonparametric instrumental variable inference with many weak
  instruments.
\newblock \emph{arXiv preprint arXiv:2505.07729}, 2025.

\bibitem[Schork(2015)]{schork2015personalized}
Nicholas~J. Schork.
\newblock Personalized medicine: Time for one-person trials.
\newblock \emph{Nature}, 520\penalty0 (7549):\penalty0 609--611, 2015.

\bibitem[Zucker et~al.(1997)Zucker, Schmid, McIntosh, D'Agostino, Selker, and
  Lau]{zucker1997combining}
Deborah~R. Zucker, Christopher~H. Schmid, Martin~W. McIntosh, Ralph~B.
  D'Agostino, Harry~P. Selker, and Joseph Lau.
\newblock Combining single patient ({N}-of-1) trials to estimate population
  treatment effects and to evaluate individual patient responses to treatment.
\newblock \emph{Journal of Clinical Epidemiology}, 50\penalty0 (4):\penalty0
  401--410, 1997.

\bibitem[Duan et~al.(2013)Duan, Kravitz, and Schmid]{duan2013single}
Naihua Duan, Richard~L. Kravitz, and Christopher~H. Schmid.
\newblock Single-patient (n-of-1) trials: A pragmatic clinical decision
  methodology for patient-centered comparative effectiveness research.
\newblock \emph{Journal of Clinical Epidemiology}, 66\penalty0 (8):\penalty0
  S21--S28, 2013.

\bibitem[Araujo et~al.(2016)Araujo, Julious, and Senn]{araujo2016understanding}
Artur Araujo, Steven Julious, and Stephen Senn.
\newblock Understanding variation in sets of {N}-of-1 trials.
\newblock \emph{PLOS ONE}, 11\penalty0 (12):\penalty0 e0167167, 2016.

\bibitem[Klasnja et~al.(2015)Klasnja, Hekler, Shiffman, Boruvka, Almirall,
  Tewari, and Murphy]{klasnja2015microrandomized}
Predrag Klasnja, Eric~B. Hekler, Saul Shiffman, Audrey Boruvka, Daniel
  Almirall, Ambuj Tewari, and Susan~A. Murphy.
\newblock Microrandomized trials: An experimental design for developing
  just-in-time adaptive interventions.
\newblock \emph{Health Psychology}, 34\penalty0 (Suppl):\penalty0 1220--1228,
  2015.

\bibitem[Daza(2018)]{daza2018causal}
Eric~J. Daza.
\newblock Causal analysis of self-tracked time series data using a
  counterfactual framework for {N}-of-1 trials.
\newblock \emph{Methods of Information in Medicine}, 57\penalty0
  (S01):\penalty0 e10--e21, 2018.

\bibitem[Athey and Imbens(2006)]{athey2006identification}
Susan Athey and Guido~W. Imbens.
\newblock Identification and inference in nonlinear difference-in-differences
  models.
\newblock \emph{Econometrica}, 74\penalty0 (2):\penalty0 431--497, 2006.

\bibitem[Pandey et~al.(2015)Pandey, Garg, Khunger, Darden, Ayers, Kumbhani,
  Mayo, de~Lemos, and Berry]{Pandey2015}
Ambarish Pandey, Sushil Garg, Monica Khunger, Douglas Darden, Colby Ayers,
  Dharam~J. Kumbhani, Helen~G. Mayo, James~A. de~Lemos, and Jarett~D. Berry.
\newblock Dose-response relationship between physical activity and risk of
  heart failure: A meta-analysis.
\newblock \emph{Circulation}, 132\penalty0 (19):\penalty0 1786--1794, 2015.

\bibitem[Paluch et~al.(2023)Paluch, Bajpai, Ballin, Bassett, Buford, Carnethon,
  Chernofsky, Dooley, Ekelund, Evenson, et~al.]{Paluch2023}
Amanda~E. Paluch, Shivangi Bajpai, Marcel Ballin, David~R. Bassett, Thomas~W.
  Buford, Mercedes~R. Carnethon, Ariel Chernofsky, Erin~E. Dooley, Ulf Ekelund,
  Kelly~R. Evenson, et~al.
\newblock Prospective association of daily steps with cardiovascular disease: A
  harmonized meta-analysis.
\newblock \emph{Circulation}, 147\penalty0 (2):\penalty0 122--131, 2023.

\bibitem[Master et~al.(2022)Master, Annis, Huang, Beckman, Ratsimbazafy,
  Marginean, Carroll, Natarajan, Harrell, Roden, Harris, and
  Brittain]{Master2022}
Hiral Master, Jeffrey Annis, Shi Huang, Joshua~A. Beckman, Francis
  Ratsimbazafy, Kayla Marginean, Robert Carroll, Karthik Natarajan, Frank~E.
  Harrell, Dan~M. Roden, Paul Harris, and Evan~L. Brittain.
\newblock Association of step counts over time with the risk of chronic disease
  in the {All of Us Research Program}.
\newblock \emph{Nature Medicine}, 28\penalty0 (11):\penalty0 2301--2308, 2022.

\bibitem[Clark et~al.(2003)Clark, Bradburn, Love, and Altman]{survival2003}
Taane~G. Clark, Michael~J. Bradburn, Sharon~B. Love, and Douglas~G. Altman.
\newblock Survival analysis part {I}: Basic concepts and first analyses.
\newblock \emph{British Journal of Cancer}, 89\penalty0 (2):\penalty0 232--238,
  2003.

\end{thebibliography}
